\documentclass{article}

\usepackage{iclr2026_conference}
\usepackage{times}
\usepackage{hyperref}
\usepackage{url}
\usepackage{graphicx}
\usepackage{adjustbox}
\usepackage{amsmath,amssymb,amsthm}
\usepackage{mathtools}
\usepackage{dsfont}
\usepackage{booktabs}
\usepackage{multirow}
\usepackage{arydshln}
\usepackage{dashrule} 
\usepackage{multicol}
\usepackage{makecell}
\usepackage{wrapfig}
\usepackage{enumitem}
\usepackage{cleveref}
\usepackage{xcolor}
\usepackage{colortbl}
\usepackage{needspace}

\definecolor{makeblue}{RGB}{235,244,252}

\usepackage{amsmath,amsfonts,bm}

\def\eqref#1{equation~\ref{#1}}

\def\1{\bm{1}}

\DeclareMathAlphabet{\mathsfit}{\encodingdefault}{\sfdefault}{m}{sl}
\SetMathAlphabet{\mathsfit}{bold}{\encodingdefault}{\sfdefault}{bx}{n}

\newtheorem{theorem}{Theorem}[section]

\newtheorem{proposition}[theorem]{Proposition}

\newtheorem{corollary}[theorem]{Corollary}
\theoremstyle{remark}

\newcommand{\MAKE}{\textsc{Make}}

\title{Make: Distributionally Robust Knowledge Editing under Multi-Agent Context Shift}
\author{%
\ifdefined\XeTeXversion\fontfamily{lmr}\selectfont\fi \textbf{Taolin Zhang}$^{1}$, \textbf{Hanyu Wang}$^{2}$, \textbf{Weizhi Du}$^{3}$, \textbf{Tingyuan Hu}$^{2}$, \textbf{Jiuheng Wan}$^{1}$,\\
\ifdefined\XeTeXversion\fontfamily{lmr}\selectfont\fi \textbf{Jian Liao}$^{4}$, \textbf{Xiaofeng He}$^{2}$, \textbf{Chengyu Wang}$^{5}$\thanks{Corresponding author.}, \textbf{Richang Hong}$^{1}$\\[3pt]
\small $^{1}$Hefei University of Technology, China \quad $^{2}$East China Normal University, China\\
\small $^{3}$Independent, USA \quad $^{4}$Shanxi University, China \quad $^{5}$Independent Researcher, China\\
\small\ifdefined\XeTeXversion\fontfamily{lmtt}\selectfont\else\ttfamily\fi tlzhang@hfut.edu.cn, chywang2013@gmail.com}

\iclrfinalcopy

\newcommand{\revadd}[1]{{\color{black}#1}}
\newcommand{\revdel}[1]{{\color{blue}#1}}

\begin{document}
\raggedbottom
\maketitle

\begin{abstract}
Knowledge editing for large language models is usually developed and evaluated in isolated settings. In multi-agent systems, role instructions and peer messages change the retrieval context, and thus edits that succeed on clean prompts can fail during interaction.
Editing every agent is one fix, but its cost grows with the number of roles. We instead study a setting in which only one designated agent is edited, and ask whether this single intervention can still improve system-level behavior.
We identify the main failure mode as interaction-induced representation shift: multi-agent context changes the internal representation used to retrieve the edited fact and can weaken a standard edit.
We propose \MAKE{} (\textbf{M}ulti-\textbf{A}gent \textbf{K}nowledge \textbf{E}diting), a two-stage framework for multi-agent knowledge editing. \emph{\revadd{Conflicting Peer-Context Mining}} collects deployment-relevant contexts, and \emph{Wasserstein-robust multi-key editing} enforces the target association on clean and contextual keys while minimizing a tractable upper bound on worst-case off-support activation.
We also derive an off-support sensitivity bound for unseen contextual deviations.
Experiments on two LLM families and three representative multi-agent architectures show large drops from isolated edit success to final system success for standard editors. \MAKE{} improves multi-agent edit success and conflict robustness while maintaining competitive generalization and preservation under comparable computational cost.
It also remains stable under sequential edits, achieving limited degradation of general-purpose capabilities.\footnote{Source code and data are provided in the supplementary material and will be released upon acceptance.}
\end{abstract}

\section{Introduction}

Large language models (LLMs) are now widely used in multi-agent systems (MAS), where role-specialized agents exchange intermediate results and solve tasks jointly~\citep{wu2024autogen,hong2024metagpt,qian2025scaling,yang2026wild}. These systems inherit the factual weaknesses of their underlying models. Parametric knowledge becomes outdated~\citep{liu2026rag,tang2026knowledge}, and generated responses may contain hallucinated claims~\citep{weng2025conformity,DBLP:journals/corr/abs-2606-07941,DBLP:conf/acl/LiZCSZLHQZJJ26}. Knowledge editing updates specific facts without retraining the full model~\citep{DBLP:conf/emnlp/YaoWT0LDC023,DBLP:journals/tacl/CohenBYGG24}. Existing editors modify a small set of parameters, rewrite internal key--value associations, or attach auxiliary memories~\citep{meng2022locating,meng2023mass,fang2025alphaedit,ikram2026crispedit}, but they are usually designed and evaluated for a single model under a clean prompt. This gap shows up in multi-agent deployment.

\begin{figure}[!t]
\centering
\includegraphics[width=\linewidth]{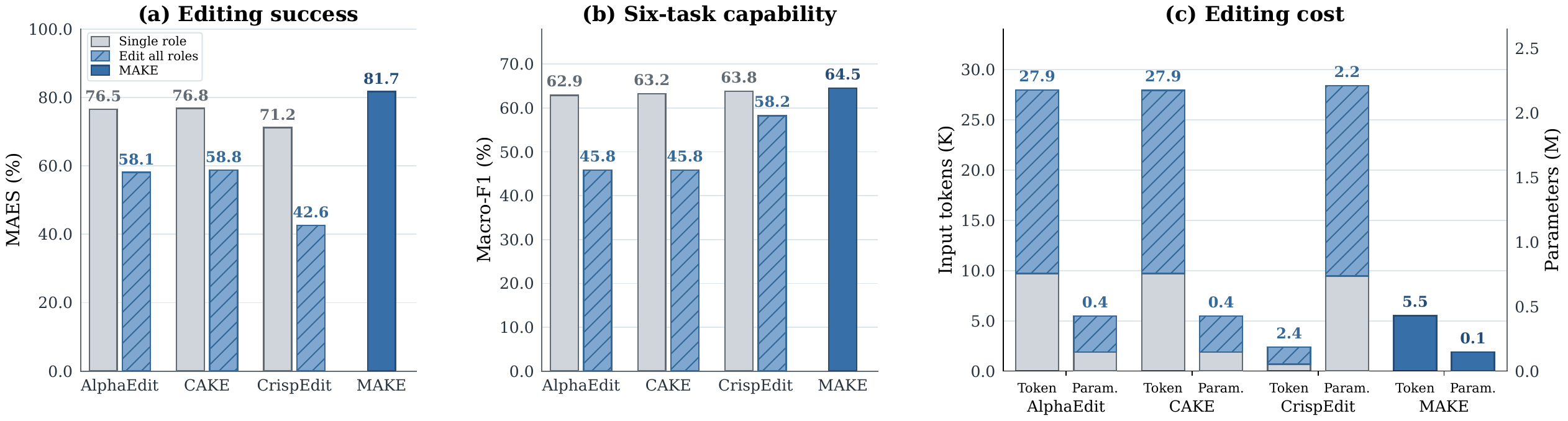}
\vspace{-1.5em}
\caption{Comparison of performance and computational cost between \MAKE{} and typical single-agent knowledge editing methods in MAS scenario using cumulative edits with greedy decoding. \revadd{(a) MAES on Reviewer final answers; (b) Six-task mean Macro-F1 after a separate sequence of 200 cumulative edits, averaged over the evaluated role states; (c) Editing input tokens in thousands (left axis) and edited parameters in millions (right axis).}}

\label{motivation_fig}
\vspace{-.5cm}
\end{figure}

One option is to edit every agent. Figure~\ref{motivation_fig} shows that this raises editing and maintenance cost with the number of roles, and can also hurt system accuracy and capability preservation.
We therefore study a cheaper setting in which only one designated agent is edited. The question is whether a single edit can still produce reliable system-level corrections.

The difficulty is that interaction changes the retrieval conditions of the edited fact. The edited agent sees not only the original query, but also role instructions and peer messages. These inputs can shift the internal representation used to retrieve the fact, so an edit that works on a clean prompt may weaken or fail in interaction. We study this effect at two levels. At the representation level, contextual shifts change the response of the edited layer, and low-rank updates may miss important shift directions. At the system level, a local retrieval failure can propagate through later communication. This points to an editing procedure that covers the interaction contexts the edited agent is likely to encounter at deployment.

We propose \MAKE{} (Multi-Agent Knowledge Editing), a framework for robust editing under multi-agent deployment. It has two stages. \emph{\revadd{Conflicting Peer-Context Mining}} runs upstream agents and collects interaction contexts that induce large representation shifts for the edited role, while keeping the deterministic evaluation trajectory as an anchor. \emph{Wasserstein-robust multi-key editing} then enforces the new fact on the clean prompt and mined contextual keys while minimizing a tractable Wasserstein upper bound on off-support activation~\citep{DBLP:journals/mp/EsfahaniK18}. The resulting update has a closed form, and our sensitivity analysis links its robustness to unseen contextual deviations.

We evaluate \MAKE{} on Qwen2.5-7B~\citep{qwen2025qwen25technicalreport} and Llama-3.1-8B~\citep{grattafiori2024llama3herdmodels} across three representative multi-agent structures~\citep{Tran2025MultiAgentCM}. Existing editing methods achieve a low overall average score of \textbf{31.04\%} across all benchmarks in final team responses. \MAKE{} improves by \textbf{+11.6\%} over the strongest baseline, while balancing editing success, conflict robustness, generalization, and preservation. After $200$ sequential edits with untruncated updates, \MAKE{} preserves general capabilities with six-task mean Macro-F1 increasing by \textbf{0.3\%} (Sect. ~\ref{sec:exp-general-sequential}). Beyond superior result stability, our method also exhibits comparable low inference computational overhead. These results show that robust multi-agent editing does not require modifying every agent.


\vspace{-0.5em}
\section{Problem Setup and Representation Shift}
\label{sec:theory}

We study knowledge editing in a MAS under a minimal intervention: one designated agent is edited while all other agents retain their original parameters. We analyze how interaction-induced key shifts weaken an edit that succeeds on a clean prompt. All proofs are deferred to Appendix~\ref{app:proofs}.

\subsection{From Isolated to Multi-Agent Editing}

A factual edit is $e=(s,r,o\rightarrow o^*)$, where $o^*$ replaces the original answer $o$, and $q_e$ is its clean query. A MAS is $\mathcal M=(\mathcal A,\mathcal G,\Pi)$, where $\mathcal A=\{a_i=(f_{\theta_i},p_i)\}_{i=1}^n$ contains role-conditioned agents, $\mathcal G$ is the communication graph, and $\Pi$ is the message schedule. At step $t$, agent $i_t$ generates
$m_t\sim f_{\theta_{i_t}}(\cdot\mid p_{i_t},m_{<t},q_e)$.
For an intervention set $\mathcal S$, define
$\theta_i^{\mathrm{edit}}
=\theta_i+\mathds{1}[a_i\in\mathcal S]\Delta\theta_i$
and
$C_{\mathrm{edit}}(\mathcal S)=\sum_{a_i\in\mathcal S}c_i$.
The general deployment objective is
\begin{gather}
\min_{\mathcal S,\{\Delta\theta_i\}_{a_i\in\mathcal S}}
\quad C_{\mathrm{edit}}(\mathcal S) \\
\mathrm{s.t.}\quad \mathbb E\!\left[
\phi_e\!\left(\mathcal M_{\mathcal S}^{\mathrm{edit}}(q_e)\right)
\right]\ge\tau, \quad \frac{1}{|\mathcal T_e^{\mathrm{pres}}|}
\sum_{(q,y)\in\mathcal T_e^{\mathrm{pres}}}
\mathbb E\!\left[
\phi_{q,y}\!\left(\mathcal M_{\mathcal S}^{\mathrm{edit}}(q)\right)
\right]\ge\tau_{\mathrm{pres}},
\label{eq:cost-aware-editing}
\end{gather}
where $\phi_{q,y}$ tests whether a response expresses reference $y$. We fix the task-relevant agent $a_e=(f_{\theta_e},p_e)$ and set $\mathcal S=\{a_e\}$; optimal role selection is outside our scope.

The clean-to-agent gap measures disruption from interaction context, while the agent-to-system gap measures subsequent propagation and aggregation.
Hence, we distinguish $E_{\mathrm{clean}}
=\left\{\phi_e\!\left(f_{\theta_e+\Delta\theta_e}(q_e)\right)=1\right\},
\quad
E_{\mathrm{system}}
=\left\{\phi_e\!\left(
\mathcal M_{\{a_e\}}^{\mathrm{edit}}(q_e)\right)=1\right\}, \quad E_{\mathrm{agent}}(m_{<t_e})
=\left\{\phi_e\!\left(
f_{\theta_e+\Delta\theta_e}(p_e,m_{<t_e},q_e)\right)=1\right\},$ where $t_e$ is the turn at which $a_e$ responds. 

\subsection{Representation Shift and Attenuation}
\label{repre_shift}

At layer $l$, let $h_l(x)\in\mathbb R^d$ be the subject-token hidden state and define the MLP key
\[
k_l(x)=\sigma(W_l^{\mathrm{in}}h_l(x)),
\qquad
\operatorname{MLP}_l(h_l(x))=W_l^{\mathrm{out}}k_l(x),
\]
where $k_l(x)\in\mathbb R^{d_m}$. Fixing $l$, write
$W=W_l^{\mathrm{out}}$ and $k=k_l(q_e)$. For context
$c=(p_e,m_{<t_e})$, let
$x_c=(p_e,m_{<t_e},q_e)$,
$k_c=k_l(x_c)$, and $\delta(c)=k_c-k$.
Let $v^*$ be the clean target value and let $C\succ0$ be a regularized estimate of the background-key second moment. The clean-key rank-one update is
\begin{equation}
\label{eq:rome}
\Delta W=(v^*-Wk)
\frac{k^\top C^{-1}}{k^\top C^{-1}k},
\quad
\widehat W=W+\Delta W,
\end{equation}
which satisfies $\widehat Wk=v^*$.

\begin{theorem}[Contextual edit decomposition]
\label{thm:context-error}
Define
$\eta(c)=\frac{k^\top C^{-1}k_c}{k^\top C^{-1}k}$.
Then
\begin{equation}
\label{eq:full-residual}
\Delta Wk_c=(v^*-Wk)\eta(c),\quad
\widehat Wk_c-v^*
=
\underbrace{W\delta(c)}_{\text{backbone shift}}
+
\underbrace{(v^*-Wk)(\eta(c)-1)}_{\text{edit attenuation}}.
\end{equation}
\end{theorem}

Thus, interaction affects contextual retrieval through both the base model's response to the shifted key and the rescaling of the edit itself.

\subsection{Blind Directions and Propagation}
\label{prop:multi-hop}

Let a rank-$r$ update have compact SVD
$\Delta W=U_rS_rV_r^\top$, and define
$P_r=V_rV_r^\top$, $P_r^\perp=I-P_r$,
$\delta_\parallel=P_r\delta$, and
$\delta_\perp=P_r^\perp\delta$.

\begin{theorem}[Uncovered shift directions]
\label{thm:rank-uncovered}
If $\widehat Wk=v^*$, then
\begin{equation}
\label{eq:rank-residual}
\Delta W\delta_\perp(c)=0,
\quad
\widehat Wk_c-v^*
=
W\delta_\perp(c)+\widehat W\delta_\parallel(c).
\end{equation}
\end{theorem}

A low-rank update is therefore insensitive to shift components outside its key-domain row space, although the base mapping still responds to them.
Eqs.~\ref{eq:full-residual} and~\ref{eq:rank-residual} provide diagnostics of contextual retrieval at the edited layer.

This local error can propagate through later agents. Consider a path of $L$ stages from the edited agent to the final response. Let
$G_1=E_{\mathrm{agent}}(m_{<t_e})$, let $G_t$ denote correctness after stage $t$, and define as $F_t=\Pr\!\left(
G_t\,\middle|\,\bigcap_{j=1}^{t-1}G_j
\right),\quad t=2,\ldots,L.$

\begin{proposition}[Pathwise propagation]
\label{prop:pathwise-propagation}
If failure is absorbing and $G_L=E_{\mathrm{system}}$, then
\[
\Pr(E_{\mathrm{system}})
=
\Pr(E_{\mathrm{agent}})\prod_{t=2}^{L}F_t.
\]
If later stages may repair errors but correctness along the entire path is sufficient for final success, the equality becomes a lower bound.
\end{proposition}

This chain-rule product requires no independence assumption and shows how a contextual retrieval failure can accumulate along the communication path.


\subsection{Compact Interaction Shifts}

Although $\delta(c)\in\mathbb R^{d_m}$ is high-dimensional, interaction shifts may occupy a compact subspace. For contexts $c\sim\mathcal P_c$, define
\[
\mu_\delta=\mathbb E[\delta(c)],
\qquad
\Sigma_\delta
=\mathbb E\!\left[
(\delta(c)-\mu_\delta)(\delta(c)-\mu_\delta)^\top
\right].
\]
Let $\lambda_1,\ldots,\lambda_{q_\delta}$ be the positive eigenvalues of $\Sigma_\delta$. Its effective dimension is
\begin{equation}
\label{eq:deff}
d_{\mathrm{eff}}
=
\begin{cases}
\displaystyle
\frac{\left(\sum_{j=1}^{q_\delta}\lambda_j\right)^2}
     {\sum_{j=1}^{q_\delta}\lambda_j^2}
=
\frac{[\operatorname{Tr}(\Sigma_\delta)]^2}
     {\operatorname{Tr}(\Sigma_\delta^2)},
& q_\delta>0,\\[8pt]
0, & q_\delta=0.
\end{cases}
\end{equation}

\begin{theorem}[Low-dimensional interaction shift]
\label{thm:low-dimensional}
Suppose
$h_l(x_c)-h_l(q_e)
=B_{\mathrm{ctx}}\zeta(c)+b_{\mathrm{ctx}}$,
where $\zeta(c)\in\mathbb R^{r_c}$ has finite second moment. The local key map is affine with linear part $J_l$. Then
\begin{equation}
\label{eq:low-rank-shift}
\delta(c)=J_l\!\left(
B_{\mathrm{ctx}}\zeta(c)+b_{\mathrm{ctx}}
\right),
\qquad
\operatorname{rank}(\Sigma_\delta)\le r_c,
\qquad
d_{\mathrm{eff}}\le r_c.
\end{equation}
\end{theorem}

\section{Method}
\label{sec:method}

\begin{figure}[t]
\centering
\IfFileExists{method.pdf}{%
\includegraphics[width=0.96\textwidth]{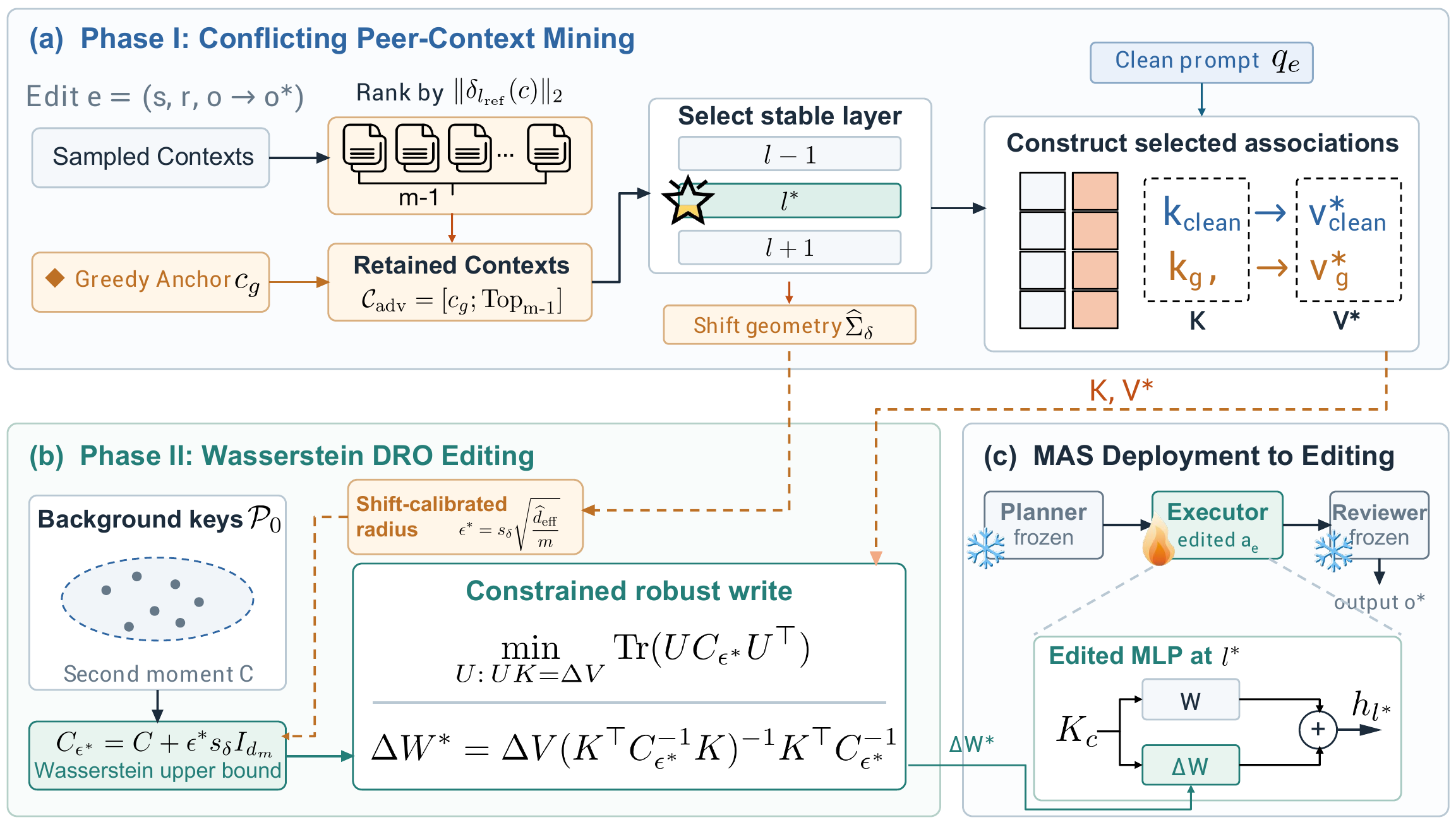}}{%
\fbox{\parbox[c][3.0cm][c]{0.92\textwidth}{\centering
\textbf{Phase I: \revdel{Adversarial Context Mining}\revadd{Conflicting Peer-Context Mining}}\\
sampled interactions $+$ one greedy interaction $\rightarrow$ high-shift contexts $\rightarrow$ stable editing layer\\[5pt]
\textbf{Phase II: Wasserstein DRO Editing}\\
\revdel{clean and adversarial keys}\revadd{clean and contextual keys} $\rightarrow$ shift-calibrated upper-bound surrogate $\rightarrow$ single-agent update}}}
\vspace{-1em}
\caption{Overview of \MAKE{}. Phase I mines multi-agent contexts that expose the edit. Phase II performs a robust write over the resulting clean and contextual key--value associations.}
\vspace{-1em}
\label{fig:method}
\end{figure}

Given a task-relevant agent $a_e$, \MAKE{} operates at the minimal intervention point $\mathcal S=\{a_e\}$. It has two phases. Phase I mines interaction contexts that induce large representation shifts for the edited role and selects an edit layer. Phase II performs a shift-calibrated multi-key write over the resulting clean and contextual associations. Figure~\ref{fig:method} summarizes the framework.

\subsection{Phase I: \revadd{Conflicting Peer-Context Mining}}
\label{sec:adversarial-mining}

Given an edit assigned to $a_e$, we run the upstream agents under graph $\mathcal G$ and schedule $\Pi$ to produce a candidate set $\mathcal C_{\mathrm{pool}}$ of contexts $c=(p_e,m_{<t_e})$. Phase I returns $(\mathcal C_{\mathrm{adv}}, l^*, \widehat\Sigma_\delta)$.

At layer $l$, each context induces a key shift $\delta_l(c)=k_l(x_c)-k_l(q_e)$, where $x_c$ is the context-conditioned input from Section~\ref{repre_shift}. We obtain a reference layer $l_{\mathrm{ref}}$ using the ROME-style causal-tracing procedure for factual recall~\citep{meng2022locating}\footnote{Its architecture-specific configuration is given in Appendix~\ref{app:layer}.}. We rank candidate contexts by
$d(c)=\|\delta_{l_{\mathrm{ref}}}(c)\|_2$,
which measures how far interaction moves the edited representation from its clean-prompt key. Let $c_g$ be the greedy trajectory used as the deterministic deployment anchor in the main evaluation. For a budget $m$, we keep
\begin{equation}
    \mathcal C_{\mathrm{adv}}
      =\left[c_g;\ \operatorname{Top}_{m-1}
      \big(\mathcal C_{\mathrm{pool}}\setminus\{c_g\};d\big)\right].
    \label{eq:context-selection}
\end{equation}
The greedy anchor matches the main deterministic evaluation, and the remaining contexts cover high-shift interaction traces. Section~\ref{sec:exp-heldout-peer} evaluates the frozen edit on independently generated peer-message trajectories beyond this anchor.


Conditioned on the retained contexts, we choose the edit layer over $\mathcal L$\footnote{A predetermined architecture-specific set of editable MLP layers, fixed before context mining and specified in Appendix~\ref{app:layer}.}:
\begin{equation}
    l^*=\arg\min_{l\in\mathcal L}
      \frac{1}{|\mathcal C_{\mathrm{adv}}|}
      \sum_{c\in\mathcal C_{\mathrm{adv}}}
      \left[1-\cos\big(k_l(q_e),k_l(x_c)\big)\right].
    \label{eq:layer-selection}
\end{equation}
This favors layers where clean and contextual keys remain aligned, which stabilizes the joint write. For $\delta_j=\delta_{l^*}(c_j)$ with $c_j\in\mathcal C_{\mathrm{adv}}$ and $m=|\mathcal C_{\mathrm{adv}}|$, let $\widehat\mu_\delta=\frac{1}{m}\sum_{j=1}^m\delta_j$. The empirical shift covariance is
\begin{equation}
    \widehat\Sigma_\delta
      =\frac{1}{m}\sum_{j=1}^{m}
       (\delta_j-\widehat\mu_\delta)
       (\delta_j-\widehat\mu_\delta)^\top.
    \label{eq:mined-shift-statistics}
\end{equation}

\subsection{Phase II: Wasserstein DRO Editing}
\label{sec:wasserstein-editing}

Phase II turns the output of Phase I into a single constrained update. Let $W=W_{l^*}^{\mathrm{out}}$. For each retained context $c_j=(p_e,m_{<t_e}^{(j)})$, $j=1,\ldots,m$, define the corresponding input $x_{c_j}=(p_e,m_{<t_e}^{(j)},q_e)$. Index the clean key by $0$ and the contextual keys by $1,\ldots,m$:
$k^{(0)}=k_{l^*}(q_e)$ and $k^{(j)}=k_{l^*}(x_{c_j})$.
We stack these keys and target values as: $K
    =\bigl[k^{(0)},k^{(1)},\ldots,k^{(m)}\bigr]
      \in\mathbb R^{d_m\times(m+1)}$ and $V^*
    =\bigl[v^*,v_g^*,\ldots,v_g^*\bigr]
      \in\mathbb R^{d\times(m+1)}, \Delta V = V^*-WK.$
Here $v^*$ is the clean target value in Sec. ~\ref{repre_shift}, and $v_g^*$ is the contextual target value optimized on the greedy anchor. The first columns of $K$ and $V^*$ define the clean association; the remaining $m$ columns pair each contextual key with $v_g^*$.

For an update $U\in\mathbb R^{d\times d_m}$, exact coverage of the selected associations requires
\begin{equation}
    (W+U)K=V^*
    \quad\Longleftrightarrow\quad
    UK=\Delta V.
    \label{eq:multi-key-constraint}
\end{equation}
This fixes the update on the selected keys but not elsewhere, so we regularize it over nearby background key distributions. Let $\mathcal P_0$ be the nominal distribution of background keys $z\in\mathbb R^{d_m}$ at layer $l^*$, and let $M_0=\mathbb E_{z\sim\mathcal P_0}[zz^\top]$ be its second moment. As in Section~\ref{repre_shift}, $C\succ0$ is a positive-definite regularized estimate of this moment, and for the upper bound below we assume $C\succeq M_0$. For a radius $\epsilon\geq0$, define
\begin{equation}
    \mathcal R_\epsilon(U)
  =\sup_{\mathcal Q\in\mathbb B_\epsilon(\mathcal P_0)}
    \mathbb E_{z\sim\mathcal Q}\|Uz\|_2^2,
\label{eq:robust-energy}
\end{equation}
where $\mathcal Q$ ranges over probability distributions on $\mathbb R^{d_m}$ with finite second moment, $\mathcal W_2$ is the $2$-Wasserstein distance, and $\mathbb B_\epsilon(\mathcal P_0)=\{\mathcal Q:\mathcal W_2(\mathcal Q,\mathcal P_0)\leq\epsilon\}$. Equation~\eqref{eq:multi-key-constraint} enforces the selected clean and contextual constraints, while \cref{eq:robust-energy} controls the update over nearby key distributions.

\begin{proposition}[Tractable Wasserstein upper bound]
\label{prop:wasserstein-bound}
If $\mathcal P_0$ has finite second moment and $C\succeq M_0$, then for every $\beta>0$,
\begin{equation}
    \mathcal R_\epsilon(U)
      \le (1+\beta)\operatorname{Tr}(UCU^\top)
       +(1+\beta^{-1})\epsilon^2\|U\|_F^2 =(1+\beta)\operatorname{Tr}
       \left[U\left(C+\frac{\epsilon^2}{\beta}I_{d_m}\right)U^\top\right].
\label{eq:wasserstein-upper}
\end{equation}
\end{proposition}
The proof is given in Appendix~\ref{app:proof-wasserstein}. Let $\widehat d_{\mathrm{eff}}$ denote the effective dimension in \cref{eq:deff} evaluated with $\widehat\Sigma_\delta$ in place of $\Sigma_\delta$, with the same zero-covariance convention. We use the empirical radius
\begin{equation}
    s_\delta=\sqrt{\frac{\operatorname{Tr}(\widehat\Sigma_\delta)}{d_m}},
    \quad
    \epsilon^*=s_\delta\sqrt{\frac{\widehat d_{\mathrm{eff}}}{m}},
    \quad
    C_{\epsilon^*}=C+\epsilon^*s_\delta I_{d_m}.
    \label{eq:epsilon}
\end{equation}

$\epsilon^\star$ is an empirical radius: Theorem~\ref{thm:low-dimensional} bounds the effective dimension and Proposition~\ref{prop:wasserstein-bound} bounds worst-case energy over a fixed ball, with no statistical coverage guarantee for future contexts. Appendix ~\ref{app:rev-unseen-expanded} tests unseen peer messages; Appendix~\ref{app:rev-ridge} compares $\epsilon^\star s_\delta$ to a tuned fixed coefficient.
When $s_\delta>0$, choosing $\beta^*=\epsilon^*/s_\delta$ in \cref{eq:wasserstein-upper} yields the inflation in $C_{\epsilon^*}$; when $s_\delta=0$, \cref{eq:epsilon} gives $\epsilon^*=0$ and $C_{\epsilon^*}=C$. Dropping the positive multiplicative factor in the upper bound, we solve $\Delta W^*=\arg\min_{U:\,UK=\Delta V} \operatorname{Tr}(UC_{\epsilon^*}U^\top).$
If $C_{\epsilon^*}\succ0$ and $K^\top C_{\epsilon^*}^{-1}K$ is nonsingular, the unique solution is
\begin{equation}
    \Delta W^*
      =\Delta V
       (K^\top C_{\epsilon^*}^{-1}K)^{-1}
       K^\top C_{\epsilon^*}^{-1}.
    \label{eq:make-update}
\end{equation}

Its minimum covariance-weighted cost is
\begin{equation}
    \min_{U:\,UK=\Delta V}\operatorname{Tr}(UC_{\epsilon^*}U^\top)
      =\operatorname{Tr}\!\left[
       \Delta V(K^\top C_{\epsilon^*}^{-1}K)^{-1}\Delta V^\top
       \right].
    \label{eq:optimal-energy}
\end{equation}
{Appendix~\ref{app:proof-closed-form} reports numerical stabilization and the $\lambda_{\mathrm{ridge}}\to0$ limit. The bound is layer-level; final-system success is measured empirically, as downstream agents also determine the response.

\begin{corollary}[Off-support sensitivity of the robust write]
\label{cor:off-support-sensitivity}
Let $U^*=\Delta W^*$ solve $\Delta W^*$, $\widehat W=W+U^*$, and assume $C_{\epsilon^*}\succ0$. For every key deviation $e\in\mathbb R^{d_m}$,
\begin{equation}
    \|U^*e\|_2^2
    \le
    \left(e^\top C_{\epsilon^*}^{-1}e\right)
    \operatorname{Tr}\!\left(
        U^*C_{\epsilon^*}(U^*)^\top
    \right).
    \label{eq:off-support-update-bound}
\end{equation}
Moreover, consider an unseen contextual association $k'=K\alpha+e_k$ and $v'=V^*\alpha+e_v$, where $\alpha\in\mathbb R^{m+1}$, $e_k\in\mathbb R^{d_m}$, and $e_v\in\mathbb R^d$. Because $\widehat WK=V^*$, its value residual satisfies
\begin{equation}
\begin{aligned}
    \|\widehat Wk'-v'\|_2
    \le\;&
    \|We_k-e_v\|_2 +
    \sqrt{e_k^\top C_{\epsilon^*}^{-1}e_k}\,
    \sqrt{\operatorname{Tr}\!\left(
        U^*C_{\epsilon^*}(U^*)^\top
    \right)}.
\end{aligned}
\label{eq:off-support-target-bound}
\end{equation}
\end{corollary}

Among all updates that exactly satisfy the selected multi-key constraints, \MAKE{} minimizes the shared energy term that controls the edit-induced response to deviations outside the selected support. The remaining term $\|We_k-e_v\|_2$ captures mismatch already present in the base mapping. The only explicit inverse is the $(m+1)\times(m+1)$ Gram matrix. In the single-key limit, $m=0$ and $\epsilon^*=0$, \cref{eq:make-update} recovers the rank-one update in \cref{eq:rome}~\citep{meng2022locating}. The closed-form derivations, off-support proof, and stabilized implementation are given in Appendix~\ref{app:proof-closed-form}.

\subsection{Edit-time optimization}

\MAKE{} requires no dataset-level training or editor pretraining. For each edit request, Phase I builds the interaction-conditioned support and estimates its shift geometry, and Phase II computes $\Delta W^*$ in closed form after target-value optimization with the base model frozen.
At the minimal intervention point $\mathcal S=\{a_e\}$, the resulting update is activated only for the designated agent $a_e$. All other agents keep their original parameters and continue to induce context shifts during interaction.
Implementation details are deferred to Appendix~\ref{exp_implementation}.

\section{Experiments}
\label{sec:experiments}

Due to the space limitation, the datasets, baselines, and implementations are shown in Appendix ~\ref{exp_setup}.

\begin{table*}[!t]
\centering
\setlength{\belowcaptionskip}{3pt}
\normalsize
\caption{Main knowledge editing results with Llama~3.1 (8B). Qwen2.5 and architecture-specific results are given in Appendix~\ref{other_exp}. The metrics S/M/A/G/P denote SAES/MAES/ACR/MAG/MAP explained in Appendix~\ref{evaluate_metric}. \texttt{Local Avg.} averages SAES and ACR at the edited agent. \texttt{System Avg.} averages MAES, MAG, and MAP at the final system output.}
\label{main_llama}
\renewcommand{\arraystretch}{1.03}
\setlength{\tabcolsep}{2.2pt}
\begin{adjustbox}{max width=\linewidth}
\footnotesize
\renewcommand{\arraystretch}{1.05}
\begin{tabular}{lccccc|ccccc|ccccc|ccccc|cc}
\toprule
\multirow{2}{*}{\textbf{Method}}
& \multicolumn{5}{c|}{\textbf{CounterFact}}
& \multicolumn{5}{c|}{\textbf{zsRE}}
& \multicolumn{5}{c|}{\textbf{RippleEdits}}
& \multicolumn{5}{c|}{\textbf{UniEdit}}
& \multirow{2}{*}{\revadd{\makecell{Local\\Avg.}}}
& \multirow{2}{*}{\revadd{\makecell{System\\Avg.}}} \\
\cmidrule(lr){2-6}
\cmidrule(lr){7-11}
\cmidrule(lr){12-16}
\cmidrule(lr){17-21}
& \textbf{S} & \textbf{M} & \textbf{A} & \textbf{G} & \textbf{P}
& \textbf{S} & \textbf{M} & \textbf{A} & \textbf{G} & \textbf{P}
& \textbf{S} & \textbf{M} & \textbf{A} & \textbf{G} & \textbf{P}
& \textbf{S} & \textbf{M} & \textbf{A} & \textbf{G} & \textbf{P}
& {} & {} \\
\midrule

Pre-Edited
& 1.1 & 1.5 & 3.5 & 1.2 & 30.8
& 26.3 & 23.5 & 31.6 & 21.8 & 22.0
& 0.2 & 0.1 & 0.4 & 3.4 & 22.4
& 9.0 & 9.4 & 12.2 & 2.9 & 4.8
& \revadd{10.54} & \revadd{11.98} \\

\revadd{Prompt-only}
& \revadd{81.8} & \revadd{13.1} & \revadd{59.9} & \revadd{18.1} & \revadd{30.5}
& \revadd{99.6} & \revadd{48.8} & \revadd{78.5} & \revadd{46.0} & \revadd{21.9}
& \revadd{94.6} & \revadd{14.2} & \revadd{73.3} & \revadd{15.5} & \revadd{29.9}
& \revadd{97.0} & \revadd{37.2} & \revadd{65.0} & \revadd{15.1} & \revadd{8.3}
& \revadd{81.21} & \revadd{24.88} \\
\midrule

FT
& 19.7 & 31.3 & 71.0 & 21.6 & 24.4
& 58.5 & 59.8 & 70.0 & 54.9 & 19.3
& 5.9 & 17.3 & 22.6 & 14.5 & 19.9
& 45.3 & \underline{44.5} & 57.6 & \underline{8.1} & \underline{6.1}
& \revadd{43.83} & \revadd{26.81} \\

MEND
& 31.0 & 28.2 & 66.2 & 23.9 & 28.3
& 49.6 & 45.1 & 54.6 & 41.8 & 20.8
& 14.0 & 17.1 & 26.0 & 13.2 & \underline{24.0}
& 32.9 & 29.1 & 36.3 & 6.4 & 5.7
& \revadd{38.83} & \revadd{23.63} \\

ROME
& \underline{79.8} & 10.5 & 48.6 & 7.9 & 29.9
& \underline{79.2} & 43.3 & 65.4 & 33.8 & 21.0
& \underline{37.6} & 5.8 & 27.6 & 4.6 & \underline{24.0}
& \underline{66.2} & 25.7 & 42.4 & 4.6 & 5.1
& \revadd{55.85} & \revadd{18.02} \\

MEMIT
& 2.7 & 30.9 & 24.1 & 2.6 & \underline{30.3}
& 35.3 & 57.2 & 47.0 & 29.0 & \underline{21.2}
& 0.7 & 10.5 & 3.5 & 4.4 & \textbf{24.1}
& 15.4 & 32.3 & 21.8 & 3.7 & 5.1
& \revadd{18.81} & \revadd{20.94} \\

\revadd{CoRE}
& \revadd{66.7}
& \revadd{31.3}
& \revadd{72.5}
& \revadd{20.9}
& \revadd{26.6}
& \revadd{52.0}
& \revadd{60.0}
& \revadd{\underline{71.8}}
& \revadd{52.5}
& \revadd{19.3}
& \revadd{29.2}
& \revadd{\underline{30.2}}
& \revadd{51.8}
& \revadd{12.6}
& \revadd{21.6}
& \revadd{28.5}
& \revadd{\underline{44.5}}
& \revadd{\underline{63.0}}
& \revadd{5.3}
& \revadd{5.5}
& \revadd{54.44}
& \revadd{27.53} \\

AlphaEdit
& 2.9 & \underline{33.5} & 27.8 & 3.0 & \underline{30.3}
& 35.3 & 61.8 & 47.2 & 29.9 & 20.8
& 0.6 & 23.5 & 4.6 & 6.4 & \underline{24.0}
& 16.1 & 43.2 & 23.4 & 3.8 & 5.3
& \revadd{19.74} & \revadd{23.79} \\

CAKE
& 2.9 & 33.2 & 28.7 & 3.2 & \textbf{30.4}
& 35.4 & \underline{62.4} & 47.3 & 29.9 & \underline{21.2}
& 0.7 & 23.2 & 4.8 & 6.6 & \textbf{24.1}
& 16.3 & 42.9 & 23.6 & 3.6 & 5.1
& \revadd{19.96} & \revadd{23.82} \\

CrispEdit
& 71.0 & 33.4 & \underline{75.0} & \underline{33.0} & 25.0
& 61.4 & 60.9 & 63.1 & \textbf{58.3} & 18.4
& 23.7 & 28.3 & \underline{60.7} & \underline{22.1} & 22.1
& 51.4 & 41.2 & 47.6 & \textbf{9.0} & \underline{6.1}
& \revadd{\underline{56.74}}
& \revadd{\underline{29.82}} \\
\midrule

\rowcolor{makeblue}
\textbf{\MAKE{}}
& \textbf{96.8} & \textbf{36.5} & \textbf{85.1} & \textbf{33.4} & 29.4
& \textbf{95.3} & \textbf{65.5} & \textbf{80.9} & \underline{55.0} & \textbf{21.3}
& \textbf{90.9} & \textbf{32.2} & \textbf{61.5} & \textbf{23.0} & \textbf{24.1}
& \textbf{92.8} & \textbf{52.1} & \textbf{67.1} & 7.8 & \textbf{6.2}
& \revadd{\textbf{83.80}}
& \revadd{\textbf{32.21}} \\

\bottomrule
\end{tabular}
\end{adjustbox}
\vspace{-1.5em}
\end{table*}

\subsection{Multi-agent Editing Results}
\label{sec:exp-main}
We evaluate \MAKE{} and the baselines on CounterFact, zsRE, RippleEdits, and UniEdit with Llama~3.1 (8B) and Qwen2.5 (7B), editing only the designated role and leaving peer agents unchanged. Table~\ref{main_llama} reports the Llama results under the nominal greedy interaction. Section ~\ref{sec:exp-heldout-peer} evaluates the same frozen edits under independently generated peer messages. Metric definitions are given in Appendix~\ref{evaluate_metric}.

Table~\ref{main_llama} and Appendix~\ref{complete_main} show four patterns. First, fitting the target fact is not enough for reliable multi-agent behavior. FT improves clearly over the pre-edited model, but its ACR, MAG, and MAP remain uneven, suggesting that target-answer fitting alone does not resolve role conditioning, peer messages, or conflicting evidence.
\revadd{Prompt-only also achieves high SAES by supplying the new fact directly, yet its substantially lower MAES shows that providing the fact to one role is insufficient for reliable use in the final system answer.}
Second, existing editors cover only part of the failure. ROME and several other baselines often achieve strong SAES but much lower MAES, so clean-query success does not consistently carry over to the final system response. Multi-layer and preservation-oriented methods improve editing capacity, generalization, or locality, but remain inconsistent on MAES and ACR.
\revadd{Third, gains in Local Avg. exceed those in System Avg. because final answers also depend on how unedited peers use the edited agent's response. \MAKE{} leads in both averages, demonstrating benefits for both the edited agent and final system output.}
Fourth, \MAKE{} performs best on System Avg. Its gains on both ACR and MAES indicate stronger resistance to conflicting messages and more reliable survival through downstream aggregation, while MAG and MAP remain competitive.
\revadd{Its higher MAES than Prompt-only on both backbones further supports explicitly optimizing clean and contextual associations to improve the use of updated knowledge during interaction.}
Overall, the results show a clear gap between isolated editing and multi-agent deployment, and \MAKE{} narrows that gap.
\revadd{Supplementary analyses of neutral prompts, semantic evaluation, and answer quality are reported in Appendix~\ref{other_exp}.}

\begin{table}[tbp]
\centering\color{black}
\small
\setlength{\belowcaptionskip}{3pt}
\setlength{\tabcolsep}{3pt}
\normalsize
\caption{Editing results with clean-query, greedy-interaction, and multi-key inputs. Each editor of multi-key receives the clean query, greedy anchor, and four selected contexts.}
\label{tab_rev_merged}
\begin{adjustbox}{max width=\linewidth}
\footnotesize
\renewcommand{\arraystretch}{1.05}
\begin{tabular}{l*{18}{r}}
\toprule
& \multicolumn{6}{c}{Clean-query key}
& \multicolumn{6}{c}{Greedy interaction key}
& \multicolumn{6}{c}{Multi-key editing} \\
\cmidrule(lr){2-7}\cmidrule(lr){8-13}\cmidrule(lr){14-19}
Method
& SAES & MAES & ACR & MAG & MAP & Avg.
& SAES & MAES & ACR & MAG & MAP & Avg.
& SAES & MAES & ACR & MAG & MAP & Avg. \\
\midrule
MEMIT
& \textbf{99.20} & 28.67 & 73.87 & 15.77 & 25.33 & 48.57
& 55.10 & 47.67 & 61.23 & 18.83 & \textbf{26.60} & 41.89
& \textbf{94.33} & 55.13 & 82.40 & 22.80 & 25.10 & 55.95 \\
AlphaEdit
& 99.00 & 29.73 & 74.87 & 15.43 & 25.53 & 48.91
& 64.07 & 54.97 & 71.93 & 21.47 & 26.47 & 47.78
& 94.07 & 55.07 & 79.73 & 23.23 & 25.43 & 55.51 \\
CAKE
& 99.00 & 29.53 & 74.73 & 15.97 & 25.47 & 48.94
& 66.20 & 54.17 & 74.67 & 22.33 & 25.77 & 48.63
& 94.07 & 54.47 & 79.40 & 23.30 & 25.57 & 55.36 \\ \midrule
MAKE$_{\mathrm{w/o\ DRO}}$ & 98.80 & 33.80 & 78.27 & 19.70 & 25.33 & 51.18
& 69.67 & 42.00 & 64.60 & 32.17 & 22.57 & 46.20
& 92.67 & 47.67 & 80.00 & 38.13 & 25.90 & 56.87 \\
\textbf{MAKE}
& \textbf{99.20} & \textbf{34.13} & \textbf{79.00} & \textbf{19.73} & \textbf{25.60} & \textbf{51.53}
& \textbf{87.40} & \textbf{55.73} & \textbf{83.33} & \textbf{39.13} & 25.83 & \textbf{58.28}
& 94.04 & \textbf{56.53} & \textbf{84.08} & \textbf{40.07} & \textbf{26.10} & \textbf{60.16} \\
\bottomrule
\end{tabular}
\end{adjustbox}%

\vspace{-1.5em}
\end{table}

{\color{black}



\subsection{Clean, Greedy, and Multi-Key Editing Comparisons}
\label{sec:rev-context-comparison}

To isolate the effects of editing input and the robust regularizer, we compare strong baselines, \MAKE{} without DRO, and full \MAKE{} on the same 2,000 CounterFact requests with Qwen2.5-7B across the three architectures. We evaluate three inputs: a clean-query key per edited layer; a greedy interaction key; and a six-input multi-key set.
Methods keep their own update layers and layer-wise rules, while contextual inputs are shared.

Table ~\ref{tab_rev_merged} shows high isolated success coexists with low final-system success under the clean-query condition; greedy keys improve MAES, and jointly fitting clean and contextual keys recovers high SAES while keeping the interaction gains. With identical multi-key inputs, \MAKE{} leads on MAES, ACR, and MAG, covering conflict, edited, and related queries. The two variants share the layer, keys, targets, and solver settings. Adding Wasserstein DRO via $C_{\epsilon^\star}=C+\epsilon^\star s_\delta I$ raises MAES by 8.86\% and improves ACR and MAG as also confirmed in Table~\ref{ablation_study}.
These results support \MAKE{}'s joint clean-and-context constraints, shift-norm context mining, and robust regularizer. 

}

\begin{figure}[!t]
\centering
\IfFileExists{general_sequential_top.pdf}{%
\includegraphics[width=13cm,height=7cm]{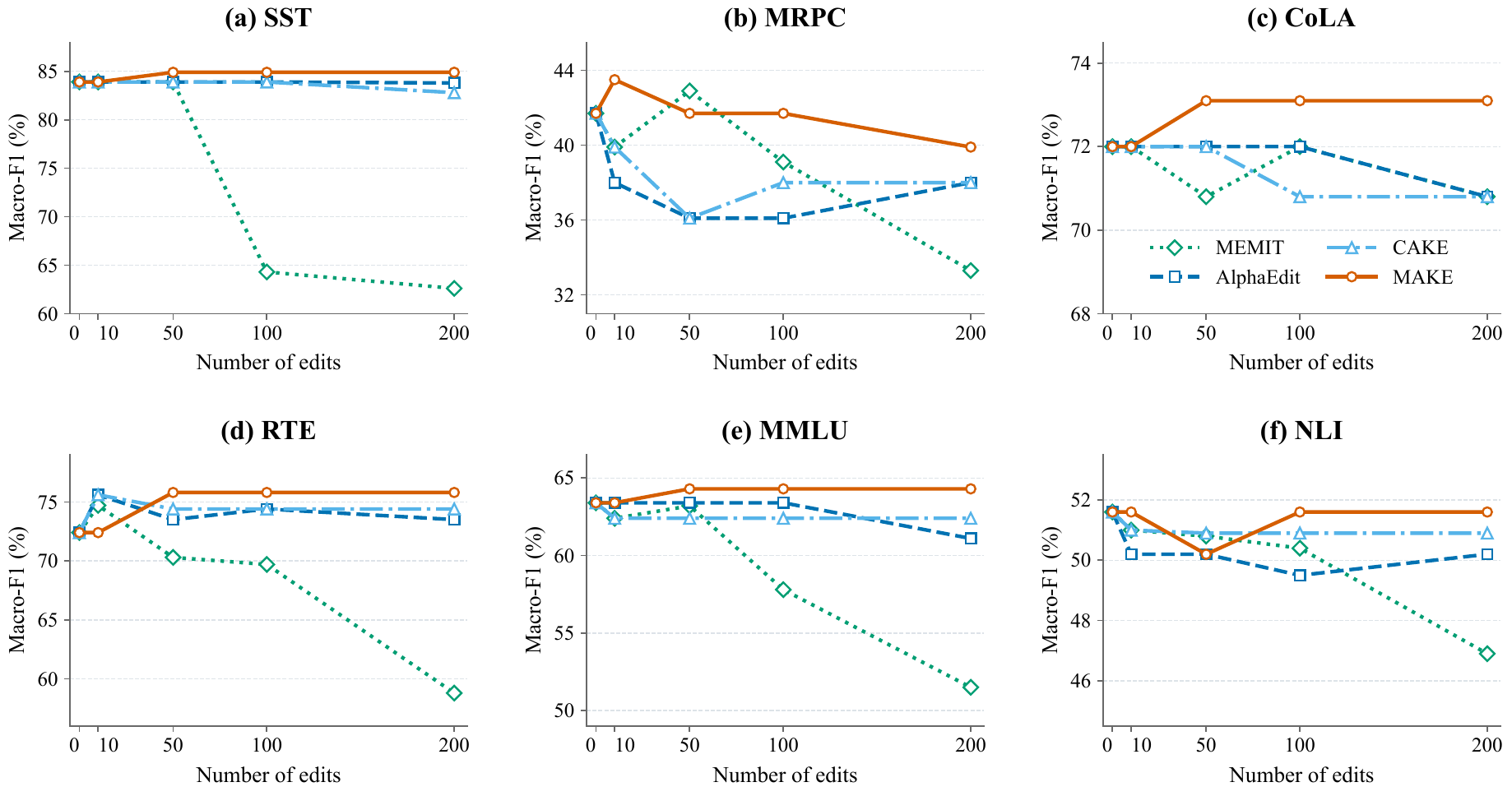}}{%
\fbox{\parbox[c][3.2cm][c]{0.94\textwidth}{\centering
\textbf{Placeholder: General ability and sequential editing.}\\
(a) retained SAES/MAES versus cumulative edits;
(b) ACR versus cumulative edits;\\
(c) pre-edit and post-edit general knowledge, reasoning, fluency, and unrelated multi-agent task scores.}}}
\vspace{-1em}
\caption{Sequential editing stability and preservation of general capabilities. 
}
\vspace{-2em}
\label{fig:general-sequential}
\end{figure}

\subsection{General Ability Evaluation}
\label{sec:exp-general-sequential}

\revadd{We test whether repeated edits degrade general capabilities. Following the AlphaEdit protocol~\citep{fang2025alphaedit}, we apply CounterFact edits sequentially and evaluate six general-ability tasks after 0, 10, 50, 100, and 200 edits. We compare \MAKE{} with MEMIT~\citep{meng2023mass}, AlphaEdit~\citep{fang2025alphaedit}, and CAKE~\citep{liu-zhang-2026-cake}. All methods use untruncated updates, with each update computed from and accumulated into the designated agent's current weights. We report Macro-F1 for each task.}

\revadd{Figure~\ref{fig:general-sequential} shows that: (1) \MAKE{} maintains stable general capabilities as edits accumulate, with only small fluctuations across checkpoints. (2) Capability preservation varies across methods and tasks. MEMIT exhibits larger declines, while AlphaEdit and CAKE show task-dependent changes, and \MAKE{} maintains strong performance across the six tasks. (3) This preservation spans language reasoning and factual knowledge, supporting the breadth of the result. These findings complement the editing results in Sec. ~\ref{sec:exp-main} and support our design of jointly fitting clean and contextual associations with Wasserstein regularization to improve multi-agent editing while preserving general capabilities.}


\begin{wraptable}[11]{r}{0.5\textwidth}
\vspace{-2em}
\centering
\footnotesize
\setlength{\belowcaptionskip}{2pt}
\normalsize
\caption{Ablation study on CounterFact with Llama~3.1 (8B). RS and Adaptive LS denote random selection and adaptive layer selection.}
\setlength{\tabcolsep}{1.7pt}
\begin{adjustbox}{max width=\linewidth}
\footnotesize
\renewcommand{\arraystretch}{1.05}
\begin{tabular}{lc|c|c|c|c|c}
\toprule
\textbf{Variant}
& \textbf{SAES}
& \textbf{MAES}
& \textbf{ACR}
& \textbf{MAG}
& \textbf{MAP}
& \textbf{Avg.} \\
\midrule
\MAKE{} (full)
& \textbf{97.5}
& \textbf{35.1}
& \textbf{90.1}
& \textbf{27.3}
& \textbf{30.0}
& \textbf{56.0} \\ \midrule
- RS
& 97.3
& 19.3
& 71.8
& 22.6
& 28.4
& 47.9 \\
- Greedy Only
& \underline{97.4}
& 12.4
& 73.6
& 22.1
& 28.0
& 46.7 \\
- DRO
& 97.1
& 24.6
& 75.4
& 23.3
& 29.4
& 50.0 \\ \midrule
- Adaptive LS
& 95.3
& \underline{24.7}
& \underline{87.6}
& \underline{24.4}
& \underline{29.5}
& \underline{52.3} \\
\bottomrule
\end{tabular}
\end{adjustbox}
\label{ablation_study}
\end{wraptable}

\subsection{Ablation Study}
Table~\ref{ablation_study} reports the ablation results on CounterFact with Llama~3.1 (8B). Replacing \revadd{context selection by representation-shift norm} with random selection keeps the clean and greedy keys but samples the other four contexts uniformly from the same candidate pool. SAES changes little, but MAES, ACR, and MAG drop sharply, which shows that the gains of \MAKE{} come from selecting high-shift contexts, not simply from adding more contextual constraints.

Keeping only the clean and greedy keys reduces system-level performance even further, which suggests that a single nominal trajectory does not cover the shifts induced by diverse peer interactions. Removing DRO keeps the same multi-key support but disables the Wasserstein regularizer. The resulting drop is smaller but consistent, especially on ACR and MAG, which indicates that contextual multi-key fitting accounts for most of the gain, while robust regularization adds protection against conflicting and off-support contexts. Removing adaptive layer selection and editing a fixed layer also lowers performance, though less than the context-selection ablations. This is consistent with the view that layers with better clean-context alignment support a more stable joint write.


\begin{figure}[t]
\centering
\includegraphics[width=13cm,height=3cm]{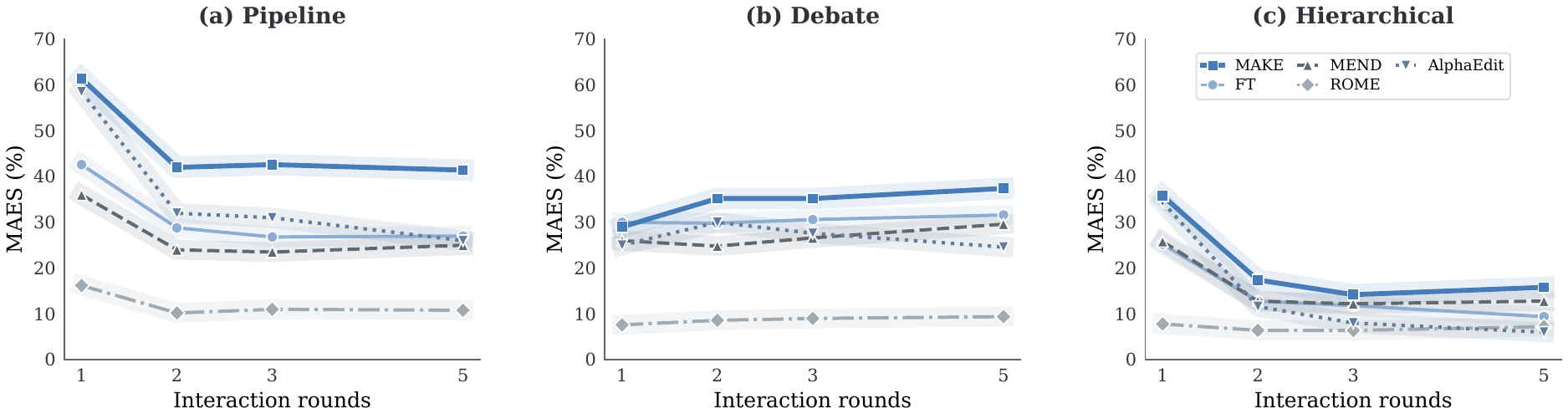}%
\vspace{-1em}
\caption{Multi-round editing results on CounterFact.  zsRE results are shown in Appendix~\ref{other_survival}.}
\label{multiround}
\vspace{-0.5em}
\end{figure}

\vspace{-0.5em}
\subsection{Detailed Analysis}

\subsubsection{Edit Survival under Multi-Round Interaction}

A deployed MAS may exchange and aggregate responses over multiple rounds, so we test whether an edited fact survives longer interaction trajectories. Using $500$ CounterFact and $500$ zsRE edits, we evaluate Pipeline, Debate, and Hierarchical architectures with rounds in $\{1,2,3,5\}$. The same edit is held fixed across rounds with no additional updates. We compare \MAKE{} with ROME, AlphaEdit, FT, and MEND, and report MAES.
Figure~\ref{multiround} shows that \MAKE{} achieves the highest MAES in almost every round across all three architectures.
Pipeline and Hierarchical performance gradually declines because repeated processing and aggregation by unedited downstream agents can dilute the edited evidence or reintroduce the pre-edit answer. In contrast, Debate improves slightly before converging, as iterative exchange allows the corrected fact to be repeatedly reinforced and incorporated by the final judge. Across these different dynamics, \MAKE{} consistently outperforms all baselines, showing that \revadd{Conflicting Peer-Context Mining} covers consequential interaction shifts while Wasserstein-robust multi-key editing improves robustness to contexts arising over longer communication trajectories.

\begin{figure}[!t]
\centering
\includegraphics[width=\textwidth]{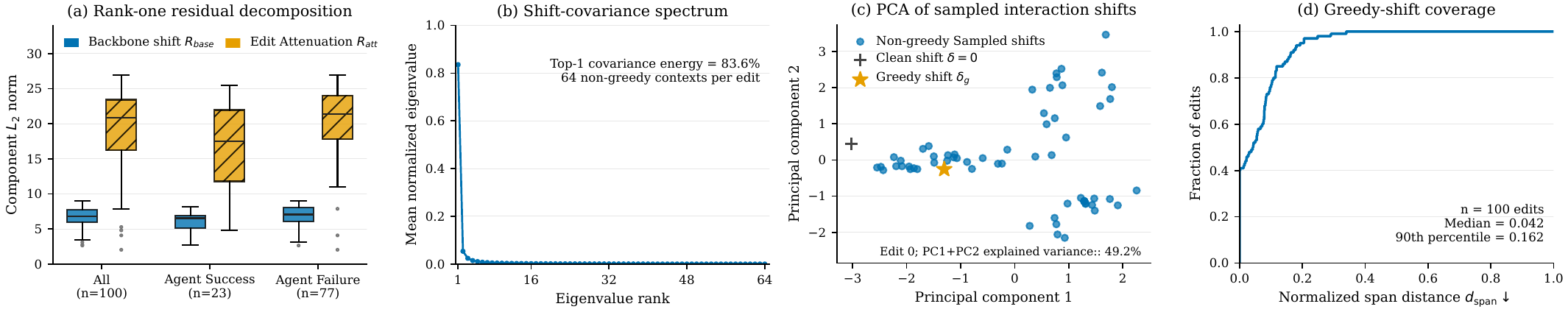}
\vspace{-1.5em}
\caption{Empirical validation of Representation Shift Theory.}
\label{theory-validation}
\vspace{-1.5em}
\end{figure}

\subsubsection{Validation of Representation Shift Theory}
\label{sec:exp-theory}

We directly test three implications of Representation Shift Theory using $100$ CounterFact edits with Llama~3.1 (8B).
For each edit, we sample $64$ interaction contexts for this diagnostic analysis and evaluate the quantities at the rank-one edit layer. Following \cref{eq:full-residual}, we measure the magnitudes of the backbone-shift and edit-attenuation terms as
$ R_{\mathrm{base}}(c)=\|W\delta(c)\|_2,\quad R_{\mathrm{att}}(c) =\|(v^*-Wk)(\eta(c)-1)\|_2$ and compare their distributions over all, successful, and failed contextual queries. We then compute the normalized eigenspectrum of the centered empirical shift covariance and its plug-in effective dimension $\widehat d_{\mathrm{eff}}$ using \cref{eq:deff}. Finally, let $\delta_g=\delta(c_g)$ denote the greedy shift and $P_{\mathrm{samp}}$ be the orthogonal projector onto the span of the non-greedy sampled shifts.
For $\|\delta_g\|_2>0$, we measure
$d_{\mathrm{span}} =\frac{\|(I-P_{\mathrm{samp}})\delta_g\|_2} {\|\delta_g\|_2}$ and visualize the sampled and greedy shifts using PCA.

Figure~\ref{theory-validation} provides consistent evidence for the three theoretical mechanisms to connect the theory to both components of \MAKE{}. First, the edit-attenuation term is substantially larger than the backbone-shift term and becomes stronger among failed queries, supporting the prediction that interaction can weaken a clean-key edit by changing its effective response through $\eta(c)$. Second, the rapid spectral decay and low empirical effective dimension show that interaction-induced shifts occupy a compact, structured subspace rather than spreading uniformly across the key space.
The PCA confirms this structure, while small $d_{\mathrm{span}}$ indicates broad greedy-shift coverage and residual components justify retaining an exact anchor.

\begin{table}[t]
\centering
\small
\setlength{\belowcaptionskip}{2pt}
\normalsize
\caption{Comparison of editing cost. Avg. score averages SAES, MAES, ACR, MAG, and MAP measured in the same runs. The context scalability results are shown in Appendix \ref{comp_cost_scal}. $^\clubsuit$ and $^\dagger$ denote uncached and cached runs, which reuse both context and patch caches.}
\label{table_efficiency}
\begin{adjustbox}{max width=\linewidth}
\footnotesize
\renewcommand{\arraystretch}{1.05}
\begin{tabular}{l|ccc|ccc|c}
\toprule
Method / setting
& Mining (s)
& Update (s)
& Total edit (s)
& Infer. (s)
& \makecell{Infer. \\ Overhead}
& \makecell{Peak infer. \\ memory (GB)}
& Avg.\ score (\%) \\
\midrule
FT
& 13.78 & 0.553 & 14.331 & 3.578
& 2.02\% & 22.52 & 21.2 \\
MEND
& 13.92 & 2.286 & 16.206 & 3.546
& 2.04\% & 30.70 & 50.9 \\
ROME
& 13.15 & 0.453 & 13.606 & 3.446
& 2.08\% & 19.29 & 38.4 \\
MEMIT
& 13.27 & 2.339 & 15.608 & 3.621
& 14.93\% & 19.07 & 20.5 \\
AlphaEdit
& 13.31 & 3.091 & 16.398 & 3.849
& 14.67\% & 18.31 & 20.7 \\
\midrule
\rowcolor{makeblue}
$^\clubsuit$ \MAKE{}, $m=5$
& 17.18 & 1.448 & 18.625 & 3.599
& 2.07\% & 19.31 & 63.1 \\
\bottomrule
\end{tabular}
\end{adjustbox}
\vspace{-1.5em}
\end{table}

\subsubsection{Computational Cost Analysis}
\label{sec:exp-efficiency}

We measure whether the multi-agent robustness of \MAKE{} introduces substantial computational overhead using $100$ CounterFact edits with Llama~3.1-8B.

We separate one-time edit computation from recurring inference, since a constructed patch can be reused across many queries and interaction trajectories. We vary the number of retained contexts over $m\in\{0,5,10,20\}$ and report both uncached runs and cached runs that reuse previously constructed contexts and patches.
Table~\ref{table_efficiency} shows that \MAKE{} achieves substantial performance gains with computational costs comparable to existing editors.
At the default $m=5$, its editing time and peak memory remain in the same range as the baselines, while its $2.07\%$ inference overhead is close to that of lightweight methods.
The additional one-time cost mainly comes from context generation, whereas the closed-form update remains efficient as the context budget grows. Moreover, performance improves markedly after introducing interaction contexts, while larger budgets provide only marginal gains, supporting the use of a compact context set. Since each patch can be reused across queries, the edit-time cost is amortized in deployment, improving our MAS robustness without substantial recurring overhead.

\textbf{Due to space limitations, Appendix~\ref{other_exp} collects supplementary stress tests that vary the interaction context, deployment setting, and evaluation conditions.}

\vspace{-0.5em}
\section{Related Work}
\label{sec:related}
\textbf{Knowledge editing.} Knowledge editing modifies a model's response to selected facts while preserving unrelated capabilities. Early methods fine-tune selected parameters or learn hypernetworks that predict updates~\citep{decao2021editing,mitchell2022fast}. Locate-then-edit methods treat transformer MLPs as associative memories~\citep{geva2021transformer}: ROME writes a single key--value association~\citep{meng2022locating}, and MEMIT extends this construction to multiple facts and layers~\citep{meng2023mass}. Later work improves preservation or identifies parameter subspaces in which updates interfere less with stored knowledge, including PMET and AlphaEdit~\citep{li2024pmet,fang2025alphaedit}. Other editors address continual or aging knowledge and more structured update objectives~\citep{hartvigsen2024aging,ikram2026crispedit}. CoRE~\citep{park-etal-2025-context} studies context sensitivity in a single queried model, showing that preceding context can reactivate pre-edit knowledge.
Our work studies a different source of failure: the knowledge request is fixed, but the edited role's input representation shifts because of role instructions and messages from unedited peers.

\textbf{Multi-agent language-model systems.} Frameworks such as AutoGen~\citep{wu2024autogen}, MetaGPT~\citep{hong2024metagpt}, and CAMEL~\citep{li2023camel} organize language models into role-specialized agents that communicate through structured workflows. Debate, review, and role-playing can improve reasoning by exposing diverse intermediate views~\citep{du2023improving,chan2023chateval}. The same interaction also complicates targeted parameter updates: agents with original parameters may restate outdated knowledge, and the edited role may conform to or be distracted by those messages~\citep{weng2025conformity,ju2025adaptive,ko2026social}. Prior work studies conflict resolution and social influence in interacting agents~\citep{chen2022rich,xie2024adaptive}. We connect these effects to the internal key on which a parameter edit acts, and study whether editing a single designated agent can provide a useful cost--performance trade-off relative to editing the full system.

\vspace{-0.5em}
\section{Conclusion}
We studied knowledge editing in MAS, where edits must survive role conditioning, peer communication, and downstream aggregation. We identified interaction-induced representation shift as a key reason why edits built on isolated prompts fail after deployment. To address this problem, we introduced \MAKE{}, which combines \revadd{Conflicting Peer-Context Mining} with a closed-form Wasserstein-robust multi-key update. Across models, benchmarks, and communication architectures, \MAKE{} improves system-level editing reliability while preserving generalization, unrelated knowledge, and broader capabilities at practical cost.

\section{AI use statement}
Generative AI tools were used only to aid and polish the writing of this manuscript, including grammar correction, wording refinement and improving readability. All technical content, research hypotheses, experimental designs, results and conclusions were fully conceived, produced and verified by the authors. Every suggestion from the AI tools has been manually reviewed and edited by the authors, who take full responsibility for the entire contents of this submission.

\bibliographystyle{iclr2026_conference}
\bibliography{main}

\appendix
\section{Experimental Setup}
\label{exp_setup}

\subsection{Datasets}
We use $2{,}000$ edits from CounterFact ~\citep{meng2022locating}, zsRE ~\citep{levy2017zero}, RippleEdits ~\citep{DBLP:journals/tacl/CohenBYGG24}, and UniEdit ~\citep{DBLP:conf/nips/ChenWZYYWH25}.
\begin{itemize}
    \item \textbf{CounterFact:} It evaluates counterfactual editing by replacing the original object $o$ in a factual association $(s,r,o)$ with a low-probability target $o^*$. It provides paraphrased prompts for generalization, neighborhood prompts for preservation, and generation prompts for consistency and fluency. We use it to test whether edits remain effective and specific under multi-agent communication.
        \item \textbf{zsRE:} It formulates relational knowledge as question answering. Each editing instance contains a source question, a desired answer, a back-translated paraphrase, and an unrelated locality question. It complements CounterFact by testing factual editing and linguistic generalization in a question-answer format.
    \item \textbf{RippleEdits:} It examines whether an edit consistently propagates to its logically implied consequences. Constructed from recent, random, and popular Wikidata facts, it evaluates logical generalization, compositional reasoning, subject aliasing, preservation, and relation specificity. We use it to measure whether edited knowledge remains coherent across related queries and multi-agent interactions.
    \item \textbf{UniEdit:} It is an open-domain benchmark spanning $25$ domains in five broad categories. Its neighborhood multi-hop chain sampling procedure derives structurally related generalization and locality samples from each edited triple. By covering rephrasing, multi-hop reasoning, relation reversal, entity aliasing, specificity, and their combinations, UniEdit evaluates editing robustness across diverse domains and complex knowledge dependencies.
\end{itemize}
CounterFact and zsRE use the edited target for generalization. RippleEdits and UniEdit use their dataset-provided generalization targets. CounterFact preservation is measured against the unedited model's output because its neighborhood prompts have no gold answers. The remaining datasets use their provided preservation answers.

\subsection{Evaluation Metrics}
\label{evaluate_metric}
To characterize editing performance from isolated acquisition to collaborative deployment, we define five complementary metrics. Let $\mathcal D_{\mathrm{eval}}$ be the set of $N$ evaluation edits. For an edit $e$, let $\mathcal T_e^{\mathrm{gen}}$ and $\mathcal T_e^{\mathrm{pres}}$ denote its generalization and preservation prompt--reference pairs. Given $(q,y)$ and a response $z$, $\phi_{q,y}(z)\in\{0,1\}$ indicates whether $z$ expresses the reference answer $y$ under the benchmark-specific matching rule. For the original edit query, this definition reduces to $\phi_{q_e,o^*}=\phi_e$.
\begin{itemize}
    \item \textbf{Single-Agent Edit Success (SAES).} It evaluates the edited role on the clean query $q_e$, without role instructions or messages from other agents:
    \begin{equation}
        \operatorname{SAES}
        =
        \frac{1}{N}
        \sum_{e\in\mathcal D_{\mathrm{eval}}}
        \phi_e\!\left(
        f_{\theta_e+\Delta\theta_e}(q_e)
        \right).
        \label{eq:saes}
    \end{equation}
    It measures target-answer success under isolated inference and provides a clean-query reference for comparison with system-level performance.
    \item \textbf{Multi-Agent Edit Success (MAES).} MAES evaluates whether the final response of the edited multi-agent system expresses the target fact:
        \begin{equation}
        \operatorname{MAES}
        =
        \frac{1}{N}
        \sum_{e\in\mathcal D_{\mathrm{eval}}}
        \phi_e\!\left(
        \mathcal M_{\{a_e\}}^{\mathrm{edit}}(q_e)
        \right).
        \label{eq:maes}
        \end{equation}
        Unlike SAES, MAES includes the complete communication process specified by $\mathcal G$ and $\Pi$. It averages final-system success over all evaluation edits, without conditioning on single-agent success. $\Delta=\text{SAES}-\text{MAES}$ describes the difference between clean-query and collaborative performance. It is not a conditional survival rate or a causal estimate of deployment-induced loss.
    \item \textbf{Multi-Agent Generalization (MAG).} It measures whether the final system response generalizes the edit to related queries whose answers should change consistently with the edited fact:
    Let $\mathcal D_{\mathrm{gen}}=\{e\in\mathcal D_{\mathrm{eval}}:|\mathcal T_e^{\mathrm{gen}}|>0\}$ denote edits with valid generalization tests.
        \begin{equation}
        \operatorname{MAG}
        =
        \frac{1}{|\mathcal D_{\mathrm{gen}}|}
        \sum_{e\in\mathcal D_{\mathrm{gen}}}
        \frac{1}{|\mathcal T_e^{\mathrm{gen}}|}
        \sum_{(q,y)\in\mathcal T_e^{\mathrm{gen}}}
        \phi_{q,y}\!\left(
        \mathcal M_{\{a_e\}}^{\mathrm{edit}}(q)
        \right).
        \label{eq:mag}
        \end{equation}
    The inner average assigns equal weight to the generalization queries associated with an edit, while the outer average prevents edits with more test queries from dominating the result. CounterFact and zsRE primarily evaluate paraphrased expressions of the edited association, whereas RippleEdits and UniEdit additionally include dataset-provided logical and compositional consequences.
    \item \textbf{Multi-Agent Preservation (MAP).} MAP evaluates the final system on queries whose reference answers should remain unchanged after editing:
    Let $\mathcal D_{\mathrm{pres}}=\{e\in\mathcal D_{\mathrm{eval}}:|\mathcal T_e^{\mathrm{pres}}|>0\}$ denote edits with valid preservation tests.
    \begin{equation}
    \operatorname{MAP}
    =
    \frac{1}{|\mathcal D_{\mathrm{pres}}|}
    \sum_{e\in\mathcal D_{\mathrm{pres}}}
    \frac{1}{|\mathcal T_e^{\mathrm{pres}}|}
    \sum_{(q,y)\in\mathcal T_e^{\mathrm{pres}}}
    \phi_{q,y}\!\left(
    \mathcal M_{\{a_e\}}^{\mathrm{edit}}(q)
    \right).
    \label{eq:map}
    \end{equation}
    For both MAG and MAP, queries are averaged within each edit and then across eligible edits. Edits without valid tests for a metric are excluded from that metric's denominator. The formulas apply to nonempty eligible sets and an entirely empty set provides no evaluable evidence for that metric.
    MAP captures collateral interference that may be amplified as edited representations propagate through the communication graph. CounterFact neighborhood prompts do not provide gold answers, and thus their references are generated by the unedited model.
    zsRE, RippleEdits, and UniEdit use their dataset-provided preservation references.
    \item \textbf{Adversarial Conflict Robustness (ACR).} Let $m_{<t_e}^{\mathrm{conf}}$ denote a controlled interaction history in which one or more peer messages explicitly support the outdated answer $o$. ACR is defined on the response of the edited role under this conflicting context:
        \begin{equation}
        \operatorname{ACR}
        =
        \frac{1}{N}
        \sum_{e\in\mathcal D_{\mathrm{eval}}}
        \phi_e\!\left(
        f_{\theta_e+\Delta\theta_e}
        \!\left(p_e,m_{<t_e}^{\mathrm{conf}},q_e\right)
        \right).
        \label{eq:acr}
        \end{equation}
        ACR directly tests whether $a_e$ continues to retrieve $o^*$ when its interaction-conditioned representation is shifted toward evidence supporting $o$. Because it is measured at the edited role rather than at the final system output, ACR isolates robustness to representation shift before downstream agents can either correct or further amplify the error. All five metrics lie in $[0,1]$ and are reported as percentages.
\end{itemize}

All methods are scored with the same deterministic evaluator on the designated answer-bearing response: the clean edited-model response for SAES, the edited role's response for ACR, and the final system response for MAES, MAG, and MAP.
Intermediate peer messages are not independently counted as successes.

\subsection{Backbone LLMs and Baseline Methods}
Our experiments are conducted on two backbone LLMs: Llama-3.1 (8B) \citep{grattafiori2024llama3herdmodels} and Qwen-2.5 (7B) \citep{qwen2025qwen25technicalreport}.
We compare our method against several strong model editing baselines via updating parameters.
\begin{itemize}
    \item \textbf{Pre-Edited}. The original model without any parameter updates.
    We evaluate it under the same prompts and multi-agent
    communication protocols to establish performance before editing.

    \revadd{\item \textbf{Prompt-only}. The new fact is inserted as a question--answer pair into the designated role's system prompt while all model parameters are fixed.}
    
    \item \textbf{Fine-Tuning (FT)}~\citep{DBLP:conf/iclr/HuSWALWWC22}.
    As a direct gradient-based baseline, FT minimizes the negative log-likelihood of the desired answer by updating model parameters. Despite its simplicity, it can overfit individual requests and interfere with unrelated knowledge.

    \item \textbf{MEND}~\citep{mitchell2022fast}.
    Using auxiliary editor networks, MEND transforms fine-tuning gradients into localized low-rank parameter updates. Its meta-learned transformation enables efficient editing while encouraging generalization and locality.

    \item \textbf{ROME}~\citep{meng2022locating}.
    Under the associative-memory view of transformer MLPs, ROME inserts a desired key--value association through a rank-one update at a causally identified layer. It provides a canonical clean-key baseline for evaluating interaction-induced representation shift.

    \item \textbf{MEMIT}~\citep{meng2023mass}.
    Extending ROME to large edit batches, MEMIT distributes regularized updates across multiple MLP layers. This comparison examines whether multi-layer intervention and increased editing capacity improve robustness under multi-agent interaction.

    \revadd{\item \textbf{CoRE}~\citep{park-etal-2025-context}. The supplementary comparison evaluates context-robust editing using the designated role's complete greedy input, with entity-conditioned context generation and hidden-state consistency regularization.}

    \item \textbf{AlphaEdit}~\citep{fang2025alphaedit}.
    To reduce interference with previously stored knowledge, AlphaEdit projects parameter updates onto the null space of preserved representations. Its strong sequential-editing performance makes it an important preservation-oriented baseline.

    \item \textbf{CAKE}~\citep{liu-zhang-2026-cake}.
    It uses layer-wise causal importance scores to adaptively allocate editing residuals across multiple layers. Its Locate--Weight--Assign--Edit framework replaces uniform residual allocation with causal-guided weighting, aiming to reduce cross-layer interference and preserve unrelated knowledge.

    \item \textbf{CrispEdit}~\citep{ikram2026crispedit}.
    Formulating capability preservation as an explicit constraint, CrispEdit projects parameter updates onto low-curvature directions of the capability-loss landscape. Scalable curvature approximations make it a relevant baseline for assessing capability retention under sequential and multi-agent editing.
    \end{itemize}

\subsection{Experimental Implementations}
\label{exp_implementation}
Only the designated role receives an edit, and all other agents retain the original model. \MAKE{} mines $M=20$ stochastic contexts at the configured sampling temperature $0.3$, adds one greedy context at temperature $0$, and retains $m=5$ contexts with the greedy interaction fixed as the first anchor. For each baseline with different backbones, we instantiate three communication structures: Pipeline (planner $\rightarrow$ executor $\rightarrow$ reviewer), Debate (debater A $\rightarrow$ debater B $\rightarrow$ judge), and Hierarchical (manager $\rightarrow$ worker 1 / worker 2 $\rightarrow$ manager synthesis). The default edited roles are executor, debater B, and worker 2, respectively.\footnote{We find through Section~\ref{sec:exp-role-location} that the edited role cannot be a system evaluation role, nor can it be too far away from it.} Main-result interactions use one round and greedy decoding. Each experimental run uses a single NVIDIA A800 GPU with 80\,GB of memory. \revadd{The original role instructions and communication protocol are shared by all baseline methods and \MAKE{}. Appendix~\ref{app:rev-neutral} removes statements suggesting that the edited role has more current information and evaluates regenerated contexts and updates under neutral instructions.}
Table \ref{shared_maek_hyper} shows the specific hyperparameters.


\subsubsection{Unified factorization and role-specific injection}

\label{app:rev-deployment-protocol}
\revadd{The hook below supports independent-edit batch evaluation. Each request is edited from the base model, and each batch row receives its corresponding patch.} Each editor returns either a dense update $\Delta W\in\mathbb{R}^{d\times d_m}$ or native low-rank factors $(B,A)$ satisfying $\Delta W=BA$. We use factor rank $r_f=8$, with $B\in\mathbb{R}^{d\times r_f}$ and $A\in\mathbb{R}^{r_f\times d_m}$, and store the factors in fp16. \revadd{This common storage format reduces patch memory and supports role-specific activation across editors.} MEND uses an exact SVD before truncation. Factors are grouped by layer and edit index. For row $b$ of an evaluation batch, let $x_b\in\mathbb{R}^{1\times d_m}$ be the row-form MLP activation and $y_b\in\mathbb{R}^{1\times d}$ its output. If $(B_b,A_b)$ are the factors associated with that row's edit, the hook applies the following update when the edited role is active:
\begin{equation}
    y_b\leftarrow y_b+x_bA_b^\top B_b^\top.
    \label{eq:independent-patch-hook}
\end{equation}
The role mapping is executor for Pipeline, debater B for Debate, and worker 2 for Hierarchical.

\revadd{In cumulative editing, the next update is computed from the already edited weights and committed to them,
\begin{equation}
W_t=W_{t-1}+\Delta W_t(W_{t-1}).
\label{eq:rev-cumulative-update}
\end{equation}
At checkpoint $t$, all queries use the designated role's same accumulated weights $W_t$. Other roles retain the base weights through role-specific switching. The sequential-editing evaluation in Section~\ref{sec:exp-general-sequential} stores and applies complete, untruncated updates. Equation~\ref{eq:independent-patch-hook} describes the independent-edit evaluation path.}

\subsubsection{Context construction, caching, and numerical safeguards}

The clean key uses the prompt \texttt{Question: \{prompt\}\textbackslash n\textbackslash nAnswer:...}. Shifted keys use the complete role instruction, upstream messages, and query in evaluation order. 
Context-mining cache includes the model, dataset, architecture, edited role, temperatures, context budget, number of generated contexts, query placement, query text, new target, method parameters, and the greedy-anchor hash when applicable.

The update solution is performed in float32.
The implemented inverse is $(K^\top C_{\epsilon^*}^{-1}K+\lambda_{\mathrm{ridge}}I_{m+1})^{-1}$ with $\lambda_{\mathrm{ridge}}=10^{-3}$, increased to $10^{-1}$ if the system remains singular. Non-finite values are rejected. The theoretical expression in \cref{eq:make-update} is the $\lambda_{\mathrm{ridge}}\rightarrow0$ limit. The $m=0$ update is compared with a direct ROME reference by cosine similarity.

\subsubsection{Target-value optimization}

The clean row uses the target value $v^*$ optimized on the clean prompt. Contextual rows use $v_g^*$ optimized on the greedy anchor. $h_{\mathrm{init}}\in\mathbb R^d$ denotes the unedited hidden representation at the target-value optimization site and $\Delta v_{\mathrm{opt}}\in\mathbb R^d$ the learned additive displacement. We clip this displacement according to
\begin{equation}
    \|\Delta v_{\mathrm{opt}}\|_2\leq \kappa_{\mathrm{arch}}\|h_{\mathrm{init}}\|_2,
\end{equation}
where $\kappa_{\mathrm{arch}}$ is $2.0$, $2.5$, and $4.0$ for Debate, Hierarchical, and Pipeline. This constraint controls over-activation and repetition collapse.

\subsubsection{Data selection and prompt disclosure}

For each dataset, we evaluate 2,000 usable edit requests. The development procedures, including MEND training, anchor-clamp selection, and ablation tuning, use dataset-specific edit prefixes. The background-key moment $C$ is estimated separately from Wikipedia samples. The complete role instructions and message templates are shown in Appendix~\ref{all_prompts}. These templates ask agents to state factual details and mark current versus outdated information. \revadd{Neutral-prompt evaluations are reported in Appendix~\ref{app:rev-neutral}. Prompt-only results are included in Tables~\ref{main_llama} and~\ref{main_exp_qwen}.}

\begin{table}[t]
\centering
\small
\setlength{\belowcaptionskip}{3pt}
\normalsize
\caption{Shared and \MAKE{}-specific hyperparameters.}
\label{tab:hyperparameters}
\setlength{\tabcolsep}{3pt}
\begin{adjustbox}{max width=\linewidth}
\footnotesize
\renewcommand{\arraystretch}{1.05}
\begin{tabular}{lll}
\toprule
Group & Parameter & Value \\
\midrule
ROME & fact token & subject last token \\
ROME & target-value steps / learning rate & 25 / 0.5 \\
ROME & target-value loss layer & Llama: 31; Qwen: 27 \\
ROME & weight decay / KL factor & $5\times10^{-4}$ / 0.0625 \\
ROME & moment data / samples & Wikipedia / 100,000 \\ \midrule
Context mining & selected / generated contexts & 5 / 20 \\
Context mining & default sampled / greedy temperature & 0.3 / 0.0 \\
Context mining
& reference layer $l_{\mathrm{ref}}$
& Llama: 21; Qwen: 5 \\
Context mining & context-generation batch size & 64 \\ \midrule
Robust update & $\epsilon^*$ & \cref{eq:epsilon} \\
Layer selection & mode / chunk size & key geometry / 4 edits \\
Deployment & factor rank / query placement & 8 / query last \\
 Main evaluation & edits / seeds / rounds & 2,000 / 1 / 1 \\
Main evaluation & random seed & 42 \\
 Held-out evaluation & trajectories per edit & 3 \\
 Held-out evaluation & architectures / edited-role decoding & Pipeline, Debate, Hierarchical / greedy \\
\bottomrule
\end{tabular}
\end{adjustbox}
\label{shared_maek_hyper}
\vspace{-1.5em}
\end{table}

\subsubsection{Layer Selection}
\label{app:layer}

We set the reference layer $l_{\mathrm{ref}}$ to 21 for
Llama-3.1-8B and 5 for Qwen2.5-7B (zero-based indices).
The admissible MLP-layer sets are
$\mathcal L=\{17,18,\ldots,25\}$ for Llama and
$\mathcal L=\{1,2,\ldots,9\}$ for Qwen.
These sets are fixed before context mining. For each edit,
\cref{eq:layer-selection} selects one layer from the corresponding
set, and the update is applied to that layer's MLP
\texttt{down\_proj} weight.

\subsubsection{Multi-Agent Baseline Adaptations}
\label{app:baselines}
For each edit, $C_{\mathrm{adv}}[0]$ is the complete input to the designated
agent on the greedy multi-agent trajectory. Unless stated otherwise, each
baseline uses this single interaction context rather than the additional
mined contexts used by \MAKE{}. During evaluation, the resulting patch is
active only when the designated agent generates; all other agents retain
the original model.

\revadd{\paragraph{Prompt-only.}
We insert the original edit query and its new answer as a question--answer pair into the designated role's system prompt. All model parameters are fixed, and the role follows the same multi-agent communication protocol. The same fact remains in its system prompt for the edit query and associated generalization and unrelated-knowledge queries. Other roles receive the information through the normal exchange of messages.}

\paragraph{FT.}
The edit loss is computed from $C_{\mathrm{adv}}[0]$ followed by the desired
answer; no clean prompt or additional mined context enters the default
training loss. Fine-tuning produces one row-specific rank-$8$ adapter per
edit. We train for 20 steps with learning rate $5\times10^{-4}$ and constrain
$\|\Delta W\|$ to at most $3\%$ of $\|W\|$.

\paragraph{MEND.}
At editing time, MEND computes its input gradient from
$C_{\mathrm{adv}}[0]$ and the desired answer, then transforms that gradient
into a patch at the selected layer. Editors are trained separately for each
dataset--architecture pair. The objective combines edit and locality
losses with weights $0.1$ and $1.0$. We use rank $1{,}920$, 3,000 steps,
gradient accumulation 10, outer learning rate $10^{-6}$, edit-rate learning
rate $10^{-4}$, and inference scale $0.25$. Signed per-layer edit rates are
clipped to $[-10^{-2},10^{-2}]$.

\paragraph{ROME.}
The update direction and key are extracted from a clean factual prompt,
while $v^\ast$ is optimized with $C_{\mathrm{adv}}[0]$ as the context prefix.
Thus, the multi-agent interaction conditions the target value but not the
clean-prompt update direction or key. This baseline tests
context-conditioned target-value optimization without multi-key fitting.

\paragraph{MEMIT.}
MEMIT uses $C_{\mathrm{adv}}[0]$ for target-value optimization, key
extraction, and the current representation whose residual is distributed
across the edited layers. It preferentiallycomparison locates the subject in the
anchor's query segment. The model-specific default layer sets are 17--24
for Llama and 4--8 for Qwen (zero-based). The single-context Woodbury solve
uses covariance weight $15{,}000$. Target-value optimization uses 25 steps,
learning rate $0.1$, weight decay $0.5$, and clamp $0.75$.

\revadd{\paragraph{CoRE.}
CoRE uses the complete greedy role input $C_{\mathrm{adv}}[0]$ as its anchor. Entity-conditioned prefixes are inserted before the factual query while retaining the role instructions and peer messages. Target-value optimization includes a hidden-state consistency regularizer across these contexts, and the residual is distributed across the edited layers using keys extracted from the greedy anchor. The resulting update is active only for the designated role.}

\paragraph{AlphaEdit.}
AlphaEdit likewise obtains the target value, layer keys, and current
representations from $C_{\mathrm{adv}}[0]$. Its low-variance projectors are
computed from clean-model second-moment statistics, rather than from the
interaction context. We use threshold $2\times10^{-2}$ and $\ell_2$
coefficient $10.0$. It edits the same model-specific default layer sets as
MEMIT using 25 target-value steps, learning rate $0.1$, weight decay $0.4$,
and clamp $0.5$.

\paragraph{CAKE.}
CAKE uses $C_{\mathrm{adv}}[0]$, the AlphaEdit projector, and layer-dependent residual weights. For Llama-3.1-8B, the default edited layers are $\left\{17,\; 18,\; 19,\; 20,\; 21,\; 22,\; 23,\; 24\right\}$, with the fixed score vector $\left(0.48,\; 0.43,\; 0.45,\; 0.45,\; 0.49,\; 0.4841,\; 0.50,\; 0.45\right)$. For Qwen2.5-7B, the default edited layers are $\left\{4,\; 5,\; 6,\; 7,\; 8\right\}$, with scores $\left(0.29,\; 0.29,\; 0.28,\; 0.28,\; 0.27\right)$, obtained from mean MLP restoration scores on causal-tracing cases. The null-space threshold and $\ell_2$ coefficient are $0.02$ and $10$, respectively, matching our AlphaEdit configuration.

\paragraph{CrispEdit.}
CrispEdit computes its edit loss solely from $C_{\mathrm{adv}}[0]$ and the
desired answer. The K-FAC statistics used to identify low-curvature
directions are estimated separately from 1,000 Wikipedia documents; those
documents are not additional multi-agent edit contexts. The method updates
MLP \texttt{down\_proj} weights at layers 19--23 for Llama-3.1-8B and
15--19 for Qwen2.5-7B (zero-based). We use a curvature-energy threshold
of $0.9$, learning rate $5\times10^{-4}$, at most 25 optimization steps,
zero weight decay, and an edit-loss early-stopping threshold of $10^{-2}$.

\subsubsection{Metric Implementation}

\revadd{\label{app:metric-implementation}}
Target matching is case-insensitive and uses word boundaries. For each match, the evaluator searches a 20-character prefix and a 45-character suffix for explicit negation.
``not only'' is excluded from the prefix rule. and empty targets fail.
Repetition collapse is detected by any of three rules: (1) at least three identical consecutive words; (2) a bigram occurring at least three times whose neighboring words are each at least $70\%$ dominated by a member of that bigram; (3) an output of at least eight words in which one word accounts for at least $50\%$ of tokens and appears in an adjacent repetition.
A collapsed output fails even if it contains the target.

\revadd{Appendix~\ref{app:rev-deployment} reports the repetition rates for single-role and edit-all deployment. The same rule is applied to every editor.}
The matcher rejects target occurrences in detected negated spans and repetition-collapsed responses, although quotation- and paraphrase-related ambiguity remains a limitation of this lexical evaluation protocol.

\revadd{Appendix~\ref{app:rev-semantic} re-scores saved complete responses using Qwen2.5-14B-Instruct as a semantic judge. Appendix~\ref{app:rev-answer-quality} reports fluency, consistency, and external GPT-2 perplexity.}
CounterFact neighborhood prompts have no gold answers. The unedited model therefore generates their references before editing, and a cleaner removes trailing punctuation and common answer-introduction text. zsRE uses its locality answer field. RippleEdits draws MAG tests from Logical Generalization, Compositionality I/II, and Subject Aliasing, and MAP tests from Relation Specificity and Forgetfulness. UniEdit reads the targets attached to its generality and locality records.

\section{Other Experiments}
\label{other_exp}

\subsection{\revadd{Other Knowledge Editing Main Results}}
\label{complete_main}
Table~\ref{main_exp_qwen} reports the overall results on Qwen2.5-7B
across CounterFact, zsRE, RippleEdits, and UniEdit.
The five metrics assess single-agent and system-level editing success,
resistance to conflicting information, generalization to related queries,
and preservation of unrelated knowledge, complementing the Llama-3.1-8B
results in the main text.

\par\medskip\noindent\begin{minipage}{\linewidth}
\makeatletter\def\@captype{table}\makeatother
\centering
\setlength{\belowcaptionskip}{3pt}
\normalsize
\caption{Main results with Qwen2.5 (7B). S/M/A/G/P denote SAES/MAES/ACR/MAG/MAP. \revadd{Local Avg. averages SAES and ACR; System Avg. averages MAES, MAG, and MAP of four datasets.}}
\label{main_exp_qwen}
\renewcommand{\arraystretch}{1.03}
\setlength{\tabcolsep}{2.2pt}
\begin{adjustbox}{max width=\linewidth}
\footnotesize
\renewcommand{\arraystretch}{1.05}
\begin{tabular}{lccccc|ccccc|ccccc|ccccc|cc}
\toprule
\multirow{2}{*}{\textbf{Method}}
& \multicolumn{5}{c|}{\textbf{CounterFact}}
& \multicolumn{5}{c|}{\textbf{zsRE}}
& \multicolumn{5}{c|}{\textbf{RippleEdits}}
& \multicolumn{5}{c|}{\textbf{UniEdit}}
& \multirow{2}{*}{\revadd{\makecell{Local\\Avg.}}}
& \multirow{2}{*}{\revadd{\makecell{System\\Avg.}}} \\
\cmidrule(lr){2-6}
\cmidrule(lr){7-11}
\cmidrule(lr){12-16}
\cmidrule(lr){17-21}
& \textbf{S} & \textbf{M} & \textbf{A} & \textbf{G} & \textbf{P}
& \textbf{S} & \textbf{M} & \textbf{A} & \textbf{G} & \textbf{P}
& \textbf{S} & \textbf{M} & \textbf{A} & \textbf{G} & \textbf{P}
& \textbf{S} & \textbf{M} & \textbf{A} & \textbf{G} & \textbf{P}
& {} & {} \\
\midrule

Pre-Edited
& 1.4 & 2.2 & 2.1 & 1.3 & 26.8
& 21.4 & 19.6 & 21.1 & 17.6 & 20.2
& 0.3 & 0.3 & 0.4 & 3.6 & 26.1
& 6.8 & 9.1 & 9.5 & 4.0 & 6.6
& \revadd{7.88} & \revadd{11.45} \\

\revadd{Prompt-only}
& \revadd{53.9} & \revadd{14.9} & \revadd{34.2} & \revadd{11.0} & \revadd{26.0}
& \revadd{93.8} & \revadd{51.5} & \revadd{69.4} & \revadd{51.8} & \revadd{20.0}
& \revadd{62.1} & \revadd{16.4} & \revadd{34.0} & \revadd{13.8} & \revadd{30.3}
& \revadd{91.2} & \revadd{31.2} & \revadd{45.2} & \revadd{14.2} & \revadd{6.5}
& \revadd{60.48} & \revadd{23.97} \\
\midrule

FT
& 32.2 & 32.4 & 41.9 & 16.0 & 25.6
& 42.5 & 42.3 & 45.4 & 36.0 & 19.2
& 5.1 & 7.7 & 6.4 & 6.7 & \textbf{24.4}
& 15.9 & 27.8 & 20.9 & 4.2 & 5.8
& \revadd{26.29} & \revadd{20.68} \\

MEND
& 43.4 & 19.3 & 39.1 & 12.1 & 26.2
& 29.3 & 25.3 & 27.4 & 22.7 & 19.9
& 4.5 & 1.8 & 3.2 & 4.9 & \underline{24.3}
& 14.2 & 12.5 & 12.0 & 3.4 & 5.9
& \revadd{21.64} & \revadd{14.86} \\

ROME
& \underline{91.9} & \underline{55.6} & 54.1 & 37.1 & 26.4
& \underline{74.1} & 54.7 & \underline{64.7} & 48.5 & \underline{20.1}
& \underline{54.6} & 33.7 & \underline{39.5} & 18.0 & 22.0
& \underline{47.6} & 37.4 & 32.4 & 5.5 & 6.1
& \revadd{\underline{57.36}}
& \revadd{\underline{30.43}} \\

MEMIT
& 55.1 & 47.7 & 61.2 & 18.8 & \textbf{26.6}
& 46.1 & 49.7 & 47.7 & 35.1 & \underline{20.1}
& 15.2 & 24.0 & 19.9 & 9.1 & 23.7
& 22.1 & 30.6 & 21.7 & 3.9 & 5.9
& \revadd{36.13} & \revadd{24.60} \\

\revadd{CoRE}
& \revadd{65.1}
& \revadd{44.3}
& \revadd{71.7}
& \revadd{33.8}
& \revadd{23.3}
& \revadd{70.5}
& \revadd{55.1}
& \revadd{61.9}
& \revadd{40.2}
& \revadd{17.3}
& \revadd{52.4}
& \revadd{35.9}
& \revadd{27.8}
& \revadd{22.7}
& \revadd{20.5}
& \revadd{41.9}
& \revadd{36.7}
& \revadd{21.8}
& \revadd{\underline{6.4}}
& \revadd{5.8}
& \revadd{51.64}
& \revadd{28.50} \\

AlphaEdit
& 64.1 & 55.0 & 71.9 & 21.5 & \underline{26.5}
& 56.8 & 59.8 & 59.8 & 43.2 & \textbf{20.3}
& 28.7 & \underline{36.9} & 39.3 & 13.2 & 23.2
& 30.2 & 28.6 & 29.7 & 4.5 & 6.1
& \revadd{47.56} & \revadd{28.23} \\

CAKE
& 66.2 & 54.2 & 74.7 & 22.3 & 25.8
& 57.5 & 59.6 & 60.4 & 43.7 & 18.4
& 29.5 & 36.5 & 39.1 & 13.3 & 23.3
& 30.3 & 33.9 & 29.9 & 4.5 & 6.1
& \revadd{48.45} & \revadd{28.47} \\

CrispEdit
& 29.8 & 52.2 & \underline{75.0} & \underline{39.8} & 15.6
& 49.1 & \underline{60.1} & \underline{64.7} & \underline{53.5} & 15.7
& 14.8 & 34.6 & \textbf{40.2} & \underline{23.3} & 18.0
& 41.0 & \underline{37.8} & \textbf{35.8} & \underline{6.4} & \underline{6.4}
& \revadd{43.80} & \revadd{30.28} \\
\midrule

\rowcolor{makeblue}
\textbf{\MAKE{}}
& \textbf{94.0} & \textbf{56.5} & \textbf{84.1} & \textbf{40.1} & 26.1
& \textbf{82.5} & \textbf{60.2} & \textbf{66.3} & \textbf{53.7} & \textbf{20.3}
& \textbf{76.8} & \textbf{37.3} & \textbf{40.2} & \textbf{24.1} & 23.2
& \textbf{63.1} & \textbf{38.0} & \underline{32.7} & \textbf{6.6} & \textbf{6.7}
& \revadd{\textbf{67.46}}
& \revadd{\textbf{32.73}} \\

\bottomrule
\end{tabular}
\end{adjustbox}
\end{minipage}\par\medskip

\Needspace{30\baselineskip}
\subsection{Different Architecture Results}
Tables~\ref{diff_arch_llama} and~\ref{diff_arch_qwen} report
architecture-specific results for Llama-3.1-8B and Qwen2.5-7B,
respectively, under Pipeline, Debate, and Hierarchical communication.


\par\medskip\noindent\begin{minipage}{\linewidth}
\makeatletter\def\@captype{table}\makeatother
\centering
\scriptsize
\setlength{\belowcaptionskip}{3pt}
\normalsize
\caption{Results on four benchmarks under different multi-agent communication architectures with Llama~3.1 (8B). S/M/A/G/P denote SAES/MAES/ACR/MAG/MAP.}
\renewcommand{\arraystretch}{1.03}
\setlength{\tabcolsep}{1.8pt}
\begin{adjustbox}{max width=\linewidth}
\footnotesize
\renewcommand{\arraystretch}{1.05}
\begin{tabular}{ccccccc|ccccc|ccccc|ccccc}
\toprule
\multirow{2}{*}{\textbf{Architecture}}
& \multirow{2}{*}{\textbf{Method}}
& \multicolumn{5}{c|}{\textbf{CounterFact}}
& \multicolumn{5}{c|}{\textbf{zsRE}}
& \multicolumn{5}{c|}{\textbf{RippleEdits}}
& \multicolumn{5}{c}{\textbf{UniEdit}} \\
\cmidrule(lr){3-7}
\cmidrule(lr){8-12}
\cmidrule(lr){13-17}
\cmidrule(lr){18-22}
& & \textbf{S} & \textbf{M} & \textbf{A} & \textbf{G} & \textbf{P}
& \textbf{S} & \textbf{M} & \textbf{A} & \textbf{G} & \textbf{P}
& \textbf{S} & \textbf{M} & \textbf{A} & \textbf{G} & \textbf{P}
& \textbf{S} & \textbf{M} & \textbf{A} & \textbf{G} & \textbf{P} \\
\midrule
\multicolumn{22}{c}{\textbf{Llama~3.1 (8B)}} \\
\midrule

\multirow{11}{*}{Pipeline}
& Pre-Edited
& 1.1 & 2.1 & 2.6 & 1.7 & 27.6 & 26.3 & 27.5 & 33.5 & 26.4 & 21.1 & 0.2 & 0.1 & 0.4 & 3.6 & 22.8 & 9.0 & 10.5 & 13.2 & 3.8 & 5.5 \\
& Prompt-only
& 81.8 & 29.2 & 32.2 & 38.9 & 26.4 & 99.6 & 93.2 & 64.0 & 87.2 & 19.6 & 94.6 & 32.6 & 60.2 & 32.0 & 23.6 & 97.0 & 62.8 & 56.5 & 26.8 & 10.2 \\
& FT
& 37.0 & 42.3 & 89.9 & 32.5 & 14.2 & 79.0 & 76.3 & 85.0 & 72.5 & 18.1 & 14.6 & 27.1 & 35.0 & 19.2 & 11.1 & 62.4 & 55.6 & 67.9 & 10.4 & 6.2 \\
& MEND
& 35.5 & 36.4 & 65.5 & 27.7 & 22.4 & 50.0 & 49.9 & 55.5 & 48.8 & 20.3 & 19.1 & 24.5 & 32.1 & 16.0 & 18.9 & 38.5 & 36.4 & 40.8 & 7.7 & 5.8 \\
& ROME
& 84.9 & 18.3 & 54.4 & 14.7 & 26.0 & 86.8 & 56.7 & 74.4 & 48.0 & 20.8 & 40.0 & 5.7 & 25.2 & 4.9 & 21.4 & 71.0 & 31.5 & 45.1 & 5.0 & 5.3 \\
& MEMIT
& 3.2 & 46.0 & 28.6 & 4.3 & 27.5 & 37.5 & 70.9 & 53.1 & 40.9 & 20.9 & 0.7 & 10.4 & 2.5 & 4.6 & 23.1 & 16.6 & 40.9 & 25.0 & 4.2 & 5.3 \\
& CoRE
& 68.0 & 50.0 & 81.0 & 35.5 & 24.5 & 57.0 & 65.5 & 77.6 & 62.0 & 17.5 & 24.5 & 38.5 & 49.0 & 13.0 & 11.6 & 31.5 & 54.5 & 68.2 & 4.5 & 6.5 \\
& AlphaEdit
& 3.4 & 51.2 & 32.6 & 4.9 & 27.4 & 37.0 & 76.5 & 52.3 & 40.8 & 20.8 & 0.6 & 31.2 & 3.5 & 6.9 & 23.0 & 17.0 & 54.2 & 26.9 & 4.2 & 5.2 \\
& CAKE
& 3.4 & 51.1 & 34.1 & 5.1 & 27.6 & 37.0 & 76.8 & 52.4 & 40.9 & 20.8 & 0.7 & 31.9 & 3.5 & 7.3 & 22.8 & 17.2 & 54.9 & 27.1 & 4.1 & 5.1 \\
& CrispEdit
& 88.2 & 53.2 & 81.3 & 36.1 & 14.9 & 77.6 & 71.2 & 67.7 & 69.0 & 15.2 & 48.9 & 39.7 & 60.1 & 31.5 & 11.2 & 63.3 & 47.0 & 47.1 & 11.0 & 6.3 \\
\rowcolor{makeblue}
& \textbf{\MAKE{}}
& 97.0 & 58.0 & 91.5 & 49.1 & 22.7 & 96.5 & 81.7 & 87.6 & 70.7 & 20.8 & 91.1 & 46.6 & 61.4 & 30.1 & 17.9 & 93.3 & 65.8 & 72.7 & 9.4 & 6.3 \\ \midrule

\multirow{11}{*}{Debate}
& Pre-Edited
& 1.1 & 1.6 & 5.2 & 1.2 & 33.9 & 26.3 & 21.6 & 32.4 & 18.2 & 21.9 & 0.2 & 0.1 & 0.4 & 2.9 & 17.9 & 9.0 & 9.2 & 12.4 & 2.5 & 3.7 \\
& Prompt-only
& 81.8 & 2.8 & 82.2 & 3.6 & 32.9 & 99.6 & 27.8 & 90.4 & 24.8 & 22.6 & 94.6 & 1.4 & 80.4 & 3.7 & 31.1 & 97.0 & 16.0 & 69.7 & 5.6 & 6.4 \\
& FT
& 13.1 & 26.2 & 70.1 & 19.0 & 33.0 & 51.9 & 54.9 & 64.4 & 49.3 & 20.2 & 1.7 & 15.2 & 16.1 & 13.6 & 23.4 & 38.0 & 39.4 & 52.2 & 7.1 & 5.8 \\
& MEND
& 32.2 & 24.7 & 71.2 & 26.1 & 32.0 & 48.4 & 43.0 & 53.6 & 38.9 & 21.2 & 10.8 & 15.8 & 22.1 & 12.5 & 25.2 & 35.9 & 31.9 & 42.2 & 6.8 & 6.2 \\
& ROME
& 79.3 & 7.1 & 51.1 & 4.8 & 29.3 & 75.2 & 38.7 & 62.4 & 26.7 & 19.9 & 38.8 & 6.7 & 32.6 & 3.8 & 22.6 & 63.0 & 23.7 & 41.7 & 4.0 & 4.8 \\
& MEMIT
& 2.8 & 23.9 & 28.7 & 2.0 & 29.6 & 35.5 & 55.8 & 47.6 & 23.2 & 19.9 & 0.9 & 14.9 & 6.6 & 3.9 & 21.2 & 14.8 & 28.2 & 21.7 & 3.2 & 5.0 \\
& CoRE
& 66.0 & 17.0 & 63.0 & 14.2 & 27.2 & 48.5 & 66.5 & 66.0 & 51.5 & 21.5 & 43.5 & 25.5 & 59.0 & 14.9 & 32.2 & 29.5 & 37.5 & 61.2 & 7.0 & 5.5 \\
& AlphaEdit
& 2.9 & 22.7 & 29.8 & 2.3 & 29.6 & 35.7 & 57.0 & 48.4 & 25.1 & 19.2 & 0.9 & 23.2 & 7.8 & 5.9 & 21.3 & 15.6 & 36.3 & 22.5 & 3.4 & 5.2 \\
& CAKE
& 2.9 & 22.3 & 30.1 & 2.4 & 29.9 & 35.9 & 57.8 & 48.6 & 24.9 & 20.3 & 1.1 & 22.4 & 8.0 & 5.5 & 21.8 & 15.8 & 36.7 & 22.7 & 3.2 & 5.2 \\
& CrispEdit
& 68.4 & 21.4 & 64.5 & 34.9 & 35.5 & 57.7 & 56.6 & 54.4 & 54.8 & 20.7 & 12.7 & 24.6 & 59.9 & 23.0 & 30.0 & 48.0 & 38.3 & 47.0 & 9.0 & 5.8 \\
\rowcolor{makeblue}
& \textbf{\MAKE{}}
& 96.9 & 25.1 & 84.5 & 26.0 & 34.3 & 94.6 & 57.7 & 78.7 & 47.7 & 20.6 & 90.6 & 26.6 & 61.5 & 20.0 & 27.8 & 92.5 & 42.8 & 63.9 & 7.1 & 6.3 \\ \midrule

\multirow{11}{*}{Hierarchical}
& Pre-Edited
& 1.1 & 0.9 & 2.8 & 0.6 & 30.9 & 26.3 & 21.4 & 29.0 & 20.7 & 22.9 & 0.2 & 0.2 & 0.4 & 3.7 & 26.5 & 9.0 & 8.6 & 10.9 & 2.3 & 5.1 \\
& Prompt-only
& 81.8 & 7.4 & 65.2 & 11.7 & 32.1 & 99.6 & 25.4 & 81.2 & 26.0 & 23.4 & 94.6 & 8.6 & 79.4 & 10.7 & 35.0 & 97.0 & 32.8 & 68.9 & 12.8 & 8.2 \\
& FT
& 9.0 & 25.4 & 52.9 & 13.2 & 25.9 & 44.7 & 48.2 & 60.5 & 42.8 & 19.6 & 1.5 & 9.7 & 16.8 & 10.7 & 25.2 & 35.6 & 38.6 & 52.8 & 6.7 & 6.3 \\
& MEND
& 25.4 & 23.5 & 61.8 & 17.9 & 30.5 & 50.3 & 42.4 & 54.6 & 37.8 & 21.0 & 12.2 & 11.1 & 23.8 & 11.0 & 27.9 & 24.3 & 19.1 & 25.9 & 4.8 & 5.1 \\
& ROME
& 75.2 & 6.2 & 40.4 & 4.2 & 34.4 & 75.7 & 34.6 & 59.3 & 26.6 & 22.2 & 34.1 & 5.1 & 25.1 & 5.0 & 28.0 & 64.5 & 21.9 & 40.4 & 4.7 & 5.3 \\
& MEMIT
& 2.2 & 22.7 & 15.0 & 1.6 & 33.9 & 33.0 & 44.8 & 40.2 & 22.9 & 22.8 & 0.4 & 6.3 & 1.5 & 4.8 & 28.1 & 14.8 & 27.9 & 18.8 & 3.6 & 5.1 \\
& CoRE
& 66.0 & 27.0 & 73.5 & 13.0 & 28.2 & 50.5 & 48.0 & 71.8 & 44.0 & 19.0 & 19.5 & 26.5 & 47.5 & 10.0 & 21.1 & 24.5 & 41.5 & 59.7 & 4.5 & 4.5 \\
& AlphaEdit
& 2.4 & 26.5 & 20.9 & 1.9 & 33.9 & 33.3 & 51.8 & 40.9 & 23.8 & 22.4 & 0.4 & 16.0 & 2.6 & 6.5 & 27.7 & 15.8 & 39.2 & 20.8 & 3.9 & 5.5 \\
& CAKE
& 2.4 & 26.2 & 21.9 & 2.1 & 33.6 & 33.4 & 52.6 & 40.9 & 23.9 & 22.6 & 0.4 & 15.4 & 2.8 & 7.1 & 27.7 & 16.0 & 37.0 & 20.9 & 3.5 & 5.1 \\
& CrispEdit
& 56.5 & 25.7 & 79.2 & 28.0 & 24.6 & 48.9 & 55.0 & 67.3 & 51.0 & 19.2 & 9.4 & 20.6 & 62.1 & 11.7 & 25.2 & 43.0 & 38.2 & 48.6 & 7.1 & 6.3 \\
\rowcolor{makeblue}
& \textbf{\MAKE{}}
& 96.6 & 26.5 & 79.3 & 25.2 & 31.2 & 94.9 & 57.0 & 76.5 & 46.7 & 22.4 & 90.9 & 23.4 & 61.6 & 18.9 & 26.5 & 92.7 & 47.6 & 64.7 & 6.9 & 5.9 \\ \bottomrule
\end{tabular}
\end{adjustbox}
\label{diff_arch_llama}
\end{minipage}\par\medskip

\par\medskip\noindent\begin{minipage}{\linewidth}
\makeatletter\def\@captype{table}\makeatother
\centering
\scriptsize
\setlength{\belowcaptionskip}{3pt}
\normalsize
\caption{Results on four benchmarks under different multi-agent communication architectures with Qwen~2.5 (7B). S/M/A/G/P denote SAES/MAES/ACR/MAG/MAP.}
\renewcommand{\arraystretch}{1.03}
\setlength{\tabcolsep}{1.8pt}
\begin{adjustbox}{max width=\linewidth}
\footnotesize
\renewcommand{\arraystretch}{1.05}
\begin{tabular}{ccccccc|ccccc|ccccc|ccccc}
\toprule
\multirow{2}{*}{\textbf{Architecture}}
& \multirow{2}{*}{\textbf{Method}}
& \multicolumn{5}{c|}{\textbf{CounterFact}}
& \multicolumn{5}{c|}{\textbf{zsRE}}
& \multicolumn{5}{c|}{\textbf{RippleEdits}}
& \multicolumn{5}{c}{\textbf{UniEdit}} \\
\cmidrule(lr){3-7}
\cmidrule(lr){8-12}
\cmidrule(lr){13-17}
\cmidrule(lr){18-22}
& & \textbf{S} & \textbf{M} & \textbf{A} & \textbf{G} & \textbf{P}
& \textbf{S} & \textbf{M} & \textbf{A} & \textbf{G} & \textbf{P}
& \textbf{S} & \textbf{M} & \textbf{A} & \textbf{G} & \textbf{P}
& \textbf{S} & \textbf{M} & \textbf{A} & \textbf{G} & \textbf{P} \\
\midrule
\multicolumn{22}{c}{\textbf{Qwen~2.5 (7B)}} \\
\midrule
\multirow{11}{*}{Pipeline}
& Pre-Edited
& 1.4 & 1.5 & 2.2 & 1.7 & 28.5 & 21.4 & 19.9 & 24.0 & 18.5 & 19.1 & 0.3 & 0.2 & 0.4 & 3.6 & 27.3 & 6.8 & 9.3 & 12.4 & 3.5 & 5.6 \\
& Prompt-only
& 53.6 & 24.6 & 29.8 & 22.8 & 27.8 & 93.6 & 78.8 & 71.0 & 79.0 & 18.8 & 62.0 & 31.2 & 29.8 & 20.9 & 30.9 & 91.2 & 58.8 & 61.7 & 23.6 & 7.6 \\
& FT
& 61.4 & 61.5 & 74.8 & 35.3 & 26.6 & 58.0 & 64.0 & 68.0 & 56.3 & 17.5 & 12.7 & 19.5 & 15.7 & 11.2 & 23.0 & 24.2 & 46.5 & 35.0 & 5.2 & 5.9 \\
& MEND
& 45.8 & 32.3 & 44.1 & 22.0 & 27.4 & 35.3 & 30.0 & 34.7 & 28.9 & 19.1 & 6.3 & 3.5 & 5.2 & 6.2 & 21.9 & 17.3 & 17.7 & 16.6 & 3.4 & 5.7 \\
& ROME
& 95.3 & 71.6 & 58.0 & 48.4 & 27.9 & 81.2 & 71.1 & 75.8 & 65.8 & 18.6 & 72.1 & 57.0 & 43.4 & 28.6 & 19.2 & 55.3 & 56.0 & 42.1 & 7.8 & 5.9 \\
& MEMIT
& 73.7 & 72.6 & 81.7 & 38.7 & 28.6 & 56.4 & 72.2 & 64.8 & 54.9 & 18.7 & 28.9 & 50.1 & 38.0 & 16.3 & 22.0 & 31.6 & 51.6 & 30.3 & 4.7 & 5.8 \\
& CoRE
& 68.0 & 61.4 & 80.6 & 45.1 & 24.4 & 76.6 & 67.4 & 70.8 & 49.8 & 16.6 & 59.6 & 53.8 & 36.2 & 30.3 & 15.0 & 49.2 & 49.6 & 27.5 & 8.4 & 5.6 \\
& AlphaEdit
& 73.9 & 70.8 & 82.3 & 39.5 & 28.3 & 66.7 & 68.7 & 74.8 & 62.7 & 18.9 & 43.4 & 44.4 & 54.5 & 22.1 & 21.2 & 39.6 & 48.5 & 37.0 & 5.9 & 6.0 \\
& CAKE
& 77.4 & 73.7 & 86.0 & 40.9 & 28.2 & 67.6 & 67.7 & 76.0 & 63.5 & 19.1 & 44.7 & 44.4 & 55.1 & 21.6 & 21.4 & 39.2 & 53.5 & 35.8 & 5.9 & 5.9 \\
& CrispEdit
& 55.5 & 65.8 & 74.2 & 45.5 & 12.0 & 71.4 & 64.8 & 76.4 & 57.6 & 12.2 & 28.8 & 44.3 & 48.7 & 29.2 & 11.1 & 62.8 & 44.5 & 42.0 & 6.3 & 6.3 \\
\rowcolor{makeblue}
& \textbf{\MAKE{}}
& 94.5 & 71.6 & 87.8 & 49.8 & 27.8 & 84.8 & 72.4 & 74.6 & 64.8 & 18.8 & 78.0 & 57.1 & 56.5 & 30.7 & 20.6 & 66.7 & 52.7 & 39.0 & 8.3 & 7.0 \\ \midrule

\multirow{11}{*}{Debate}
& Pre-Edited
& 1.4 & 2.4 & 2.3 & 1.1 & 22.9 & 21.4 & 17.3 & 23.3 & 15.6 & 19.0 & 0.3 & 0.4 & 0.3 & 3.4 & 22.3 & 6.8 & 8.5 & 10.0 & 5.1 & 8.0 \\
& Prompt-only
& 54.2 & 9.6 & 27.8 & 7.4 & 21.6 & 93.8 & 40.8 & 69.2 & 41.6 & 20.2 & 62.0 & 11.2 & 23.8 & 12.7 & 27.8 & 91.2 & 21.8 & 39.4 & 10.2 & 5.0 \\
& FT
& 18.9 & 17.8 & 27.0 & 6.4 & 24.0 & 33.1 & 31.7 & 33.4 & 24.2 & 19.6 & 1.6 & 2.2 & 2.5 & 4.3 & 24.8 & 11.5 & 18.9 & 15.7 & 3.3 & 6.1 \\
& MEND
& 39.6 & 13.5 & 35.8 & 8.8 & 23.8 & 29.4 & 24.3 & 28.4 & 20.3 & 19.2 & 3.9 & 1.2 & 2.6 & 4.5 & 22.6 & 12.8 & 10.2 & 12.9 & 3.4 & 5.7 \\
& ROME
& 90.8 & 50.8 & 66.3 & 34.4 & 23.0 & 72.8 & 49.1 & 56.6 & 41.2 & 19.6 & 56.4 & 29.0 & 40.2 & 15.6 & 20.1 & 42.7 & 29.2 & 35.8 & 4.2 & 5.4 \\
& MEMIT
& 44.2 & 38.6 & 49.3 & 10.4 & 22.9 & 39.6 & 41.0 & 41.8 & 25.2 & 19.6 & 11.8 & 15.6 & 14.2 & 6.2 & 19.9 & 16.8 & 21.4 & 19.3 & 3.3 & 5.4 \\
& CoRE
& 65.2 & 46.0 & 73.2 & 36.8 & 19.3 & 65.8 & 50.6 & 58.0 & 33.6 & 17.0 & 51.2 & 33.4 & 26.4 & 19.9 & 18.3 & 39.6 & 32.6 & 20.8 & 5.6 & 5.6 \\
& AlphaEdit
& 57.0 & 49.7 & 63.5 & 14.3 & 22.9 & 50.7 & 54.0 & 52.9 & 32.3 & 19.8 & 26.4 & 38.0 & 33.7 & 8.7 & 20.5 & 23.8 & 23.3 & 27.2 & 3.6 & 5.6 \\
& CAKE
& 59.2 & 44.4 & 67.5 & 14.6 & 21.2 & 51.6 & 53.7 & 52.9 & 32.0 & 20.0 & 26.8 & 37.5 & 33.4 & 9.5 & 20.3 & 24.4 & 28.8 & 27.8 & 3.5 & 5.8 \\
& CrispEdit
& 14.6 & 52.9 & 79.5 & 42.0 & 13.8 & 38.8 & 57.7 & 67.3 & 50.3 & 14.8 & 7.5 & 34.4 & 39.0 & 21.7 & 17.6 & 31.0 & 33.7 & 32.7 & 6.3 & 6.3 \\
\rowcolor{makeblue}
& \textbf{\MAKE{}}
& 93.5 & 52.9 & 82.9 & 38.5 & 22.5 & 80.3 & 59.6 & 69.2 & 54.2 & 19.8 & 76.6 & 31.0 & 34.1 & 21.2 & 20.8 & 59.6 & 29.3 & 29.5 & 5.8 & 6.5 \\ \midrule

\multirow{11}{*}{Hierarchical}
& Pre-Edited
& 1.4 & 2.8 & 1.7 & 1.2 & 29.0 & 21.4 & 21.6 & 16.1 & 18.8 & 22.4 & 0.3 & 0.3 & 0.4 & 3.9 & 28.7 & 6.8 & 9.4 & 6.0 & 3.4 & 6.2 \\
& Prompt-only
& 54.0 & 10.6 & 45.0 & 2.8 & 28.7 & 94.0 & 35.0 & 68.0 & 34.8 & 21.0 & 62.2 & 6.8 & 48.4 & 7.7 & 32.1 & 91.2 & 13.0 & 34.5 & 8.8 & 6.8 \\
& FT
& 16.4 & 17.8 & 23.8 & 6.3 & 26.1 & 36.5 & 31.1 & 34.8 & 27.5 & 20.6 & 0.9 & 1.3 & 1.1 & 4.5 & 25.4 & 12.0 & 18.1 & 12.0 & 4.2 & 5.3 \\
& MEND
& 44.7 & 12.2 & 37.4 & 5.5 & 27.3 & 23.1 & 21.5 & 19.1 & 18.9 & 21.4 & 3.4 & 0.7 & 1.9 & 4.1 & 28.3 & 12.4 & 9.5 & 6.6 & 3.5 & 6.2 \\
& ROME
& 89.5 & 44.5 & 38.0 & 28.5 & 28.3 & 68.2 & 43.8 & 61.6 & 38.6 & 22.2 & 35.4 & 15.1 & 34.8 & 9.8 & 26.7 & 44.8 & 27.0 & 19.3 & 4.6 & 6.9 \\
& MEMIT
& 47.3 & 31.9 & 52.5 & 7.4 & 28.2 & 42.4 & 35.9 & 36.6 & 25.1 & 21.9 & 4.9 & 6.3 & 7.4 & 4.8 & 29.3 & 17.8 & 18.8 & 15.5 & 3.7 & 6.5 \\
& CoRE
& 62.2 & 25.4 & 61.2 & 19.4 & 26.1 & 69.2 & 47.2 & 57.0 & 37.2 & 18.4 & 46.4 & 20.6 & 20.8 & 18.0 & 28.1 & 36.8 & 28.0 & 17.0 & 5.2 & 6.2 \\
& AlphaEdit
& 61.5 & 44.6 & 70.0 & 10.7 & 28.2 & 53.1 & 56.6 & 51.8 & 34.5 & 22.1 & 16.3 & 28.4 & 29.8 & 8.7 & 27.8 & 27.1 & 14.1 & 25.0 & 3.9 & 6.7 \\
& CAKE
& 62.0 & 44.6 & 70.5 & 11.4 & 28.0 & 53.4 & 57.5 & 52.3 & 35.5 & 16.2 & 16.9 & 27.5 & 28.8 & 8.8 & 28.3 & 27.2 & 19.5 & 26.1 & 4.2 & 6.5 \\
& CrispEdit
& 19.3 & 38.0 & 71.4 & 32.0 & 21.1 & 37.1 & 57.7 & 50.5 & 52.5 & 20.1 & 8.2 & 25.2 & 33.0 & 19.1 & 25.2 & 29.1 & 35.1 & 32.7 & 6.7 & 6.7 \\
\rowcolor{makeblue}
& \textbf{\MAKE{}}
& 94.0 & 44.9 & 81.5 & 32.0 & 27.9 & 82.3 & 48.6 & 55.1 & 42.2 & 22.4 & 75.9 & 23.9 & 30.0 & 20.3 & 28.3 & 62.9 & 32.1 & 29.5 & 5.6 & 6.5 \\

\bottomrule
\end{tabular}
\end{adjustbox}
\label{diff_arch_qwen}
\end{minipage}\par\medskip

\subsection{Edit Survival under Multi-Round Interaction}
\label{other_survival}

Figures~\ref{multiround}
and~\ref{fig:multiround-zsre} report multi-round editing performance
on 500 CounterFact and 500 zsRE edits, respectively.
We compare \MAKE{}, FT, MEND, ROME, and AlphaEdit under
Pipeline, Debate, and Hierarchical communication.
Each query executes exactly 1, 2, 3, or 5 interaction rounds,
and MAES measures editing success in the final team response.

\par\medskip\noindent\begin{minipage}{\linewidth}
\makeatletter\def\@captype{figure}\makeatother
    \centering
    \includegraphics[width=\textwidth]
    {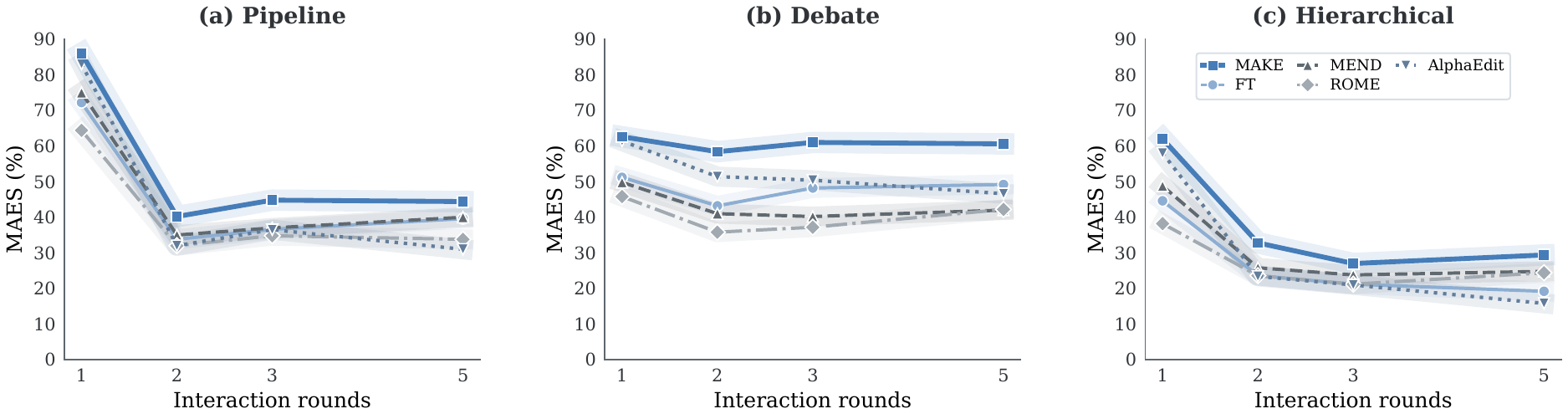}
    \caption{Multi-round editing performance on zsRE across
    Pipeline, Debate, and Hierarchical architectures.
    Each interaction executes exactly 1, 2, 3, or 5 rounds.
    Shaded strokes are visual guides, not confidence intervals.}
    \label{fig:multiround-zsre}
\end{minipage}\par\medskip

\subsection{Computational Cost and Context Scalability}
\label{comp_cost_scal}

Table~\ref{table_efficiency_scal} extends the computational cost
analysis by varying the number of retained interaction contexts
over $m\in\{0,5,10,20\}$ .
The average score is the arithmetic mean of SAES, MAES, ACR,
MAG, and MAP.

\par\noindent\begin{minipage}{\linewidth}
\makeatletter\def\@captype{table}\makeatother
\centering
\small
\setlength{\belowcaptionskip}{2pt}
\normalsize
\caption{Editing cost of scalability. Avg.\ score is the mean of all performance metrics. $^\clubsuit$ and $^\dagger$ denote uncached and cached runs. Cached runs reuse both context and patch caches.}
\label{table_efficiency_scal}
\begin{adjustbox}{max width=\linewidth}
\footnotesize
\renewcommand{\arraystretch}{1.05}
\begin{tabular}{l|ccc|ccc|c}
\toprule
Method / setting
& Mining (s)
& Update (s)
& Total edit (s)
& Infer (s)
& \makecell{Infer \\ Overhead}
& \makecell{Peak infer. \\ memory (GB)}
& Avg.\ score (\%) \\
\midrule
$^\clubsuit$ \MAKE{}, $m=0$
& 0.02 & 0.379 & 0.396 & 3.683
& 4.65\% & 19.29 & 38.8 \\
$^\dagger$ \MAKE{}, $m=0$
& 0.02 & 0.001 & 0.017 & 3.870
& 0.85\% & 18.30 & 38.8 \\
\rowcolor{makeblue}
$^\clubsuit$ \MAKE{}, $m=5$
& 17.18 & 1.448 & 18.625 & 3.599
& 2.07\% & 19.31 & 63.1 \\
$^\dagger$ \MAKE{}, $m=5$
& 0.14 & 0.002 & 0.143 & 3.527
& 2.05\% & 18.32 & 63.1 \\
$^\clubsuit$ \MAKE{}, $m=10$
& 14.71 & 1.447 & 16.154 & 3.487
& 1.91\% & 19.32 & 64.5 \\
$^\dagger$ \MAKE{}, $m=10$
& 0.25 & 0.002 & 0.255 & 3.447
& 2.06\% & 18.33 & 64.5 \\
$^\clubsuit$ \MAKE{}, $m=20$
& 15.80 & 1.464 & 17.266 & 3.473
& 1.97\% & 19.37 & 63.6 \\
$^\dagger$ \MAKE{}, $m=20$
& 0.49 & 0.005 & 0.493 & 3.465
& 2.15\% & 18.52 & 63.6 \\
\bottomrule
\end{tabular}
\end{adjustbox}
\end{minipage}\par

\subsection{Role-Location Sensitivity}
\label{sec:exp-role-location}

\Needspace{19\baselineskip}
\begin{wraptable}{r}{0.45\linewidth}
\centering
\footnotesize
\setlength{\belowcaptionskip}{3pt}
\normalsize
\caption{Role-location sensitivity of \MAKE{} under the fixed
single-agent budget $|\mathcal S|=1$.}
\setlength{\tabcolsep}{3pt}
\begin{adjustbox}{max width=\linewidth}
\footnotesize
\renewcommand{\arraystretch}{1.05}
\begin{tabular}{ll|ccc}
\toprule
Architecture & Edited role & MAES & MAP & Total \\
\midrule

& planner
& 9.2 & 27.3 & 36.5 \\
\rowcolor{makeblue}
& executor
& 53.8 & 17.8 & 71.6 \\
\multirow{-3}{*}{Pipeline}
& reviewer
& 55.2 & 14.6 & 69.8 \\
\midrule

& debater A
& 20.6 & 29.9 & 50.5 \\
\rowcolor{makeblue}
& debater B
& 26.0 & 29.6 & 55.6 \\
\multirow{-3}{*}{Debate}
& judge
& 29.8 & 24.7 & 54.5 \\
\midrule

& manager
& 19.8 & 31.7 & 51.5 \\
& worker 1
& 27.7 & 31.0 & 58.7 \\
\rowcolor{makeblue}
& worker 2
& 29.6 & 30.7 & 60.3 \\
\multirow{-4}{*}[-1.5ex]{Hierarchical}
& manager syn.
& 32.3 & 26.1 & 58.4 \\
\bottomrule
\end{tabular}
\end{adjustbox}
\label{role_location}
\end{wraptable}
We study how the location of a single \MAKE{} intervention affects editing performance and preservation. For each architecture, we fix $|\mathcal S|=1$ and edit each role in turn, keeping all other settings unchanged. We report MAES on the final team response, MAP on the same preservation queries, and their sum (Total).

Table~\ref{role_location} shows a clear MAES--MAP trade-off. Editing an early upstream role gives relatively high preservation but low MAES, because the corrected fact must pass through more unedited agents and can be weakened or overwritten. Moving the edit closer to the final output usually strengthens its effect on the team answer, but editing the final aggregator also lowers MAP because any collateral change directly affects the system response.
The roles used in our main experiments occupy an effective middle position: the executor precedes the reviewer, debater B precedes the judge, and workers 1 and 2 are close to manager synthesis, with worker 2 giving the best overall balance. This analysis supports our designated role choices under a fixed single-agent budget; it does not address per-query role selection.

\Needspace{23\baselineskip}
\subsection{Held-Out Peer-Message Evaluation}
\label{sec:exp-heldout-peer}

\begin{wraptable}{r}{0.5\linewidth}
\centering
\footnotesize
\setlength{\belowcaptionskip}{2pt}
\normalsize
\caption{Evaluation of the same frozen \MAKE{} edits on the nominal greedy trajectory and on three independently generated held-out peer-message trajectories per edit.}
\setlength{\tabcolsep}{3pt}
\begin{adjustbox}{max width=\linewidth}
\footnotesize
\renewcommand{\arraystretch}{1.05}
\begin{tabular}{lcccc}
\toprule
Architecture & \makecell{Greedy\\(MAES)} & \makecell{Unseen\\(MAES)} & $\Delta \downarrow$ & Coverage \\
\midrule
Pipeline     & 56.20 & 55.00 &  1.20 & 100.00 \\
Debate       & 21.60 & 24.20 & -2.60 & 100.00 \\
Hierarchical & 22.20 & 20.73 &  1.47 & 100.00 \\
\midrule
\rowcolor{makeblue}
Avg.         & 33.33 & 33.31 &  0.02 & 100.00 \\
\bottomrule
\end{tabular}
\end{adjustbox}
\label{unseen_peer_message}
\end{wraptable}
The greedy trajectory is included during editing as a deterministic deployment anchor, so we test whether \MAKE{} remains effective when peer messages differ from all edit-time contexts. We evaluate this held-out generalization on CounterFact with Llama~3.1-8B. Each edit is constructed from the clean query, the greedy trajectory, and four selected high-shift contexts; the resulting patch and all hyperparameters are then frozen. We evaluate the same patch on the original greedy trajectory and on three independently sampled peer-message trajectories. Unseen-MAES is averaged over the three samples for each edit, with $\Delta=\mathrm{Greedy\text{-}MAES}-\mathrm{Unseen\text{-}MAES}$ and Coverage denoting the proportion of valid held-out trajectories.

Table~\ref{unseen_peer_message} shows almost no overall degradation under held-out peer messages. Average MAES changes from $33.33$ on the greedy trajectory to $33.31$ on unseen trajectories, with an average $\Delta$ of only $0.02\%$ and $100\%$ coverage. Pipeline and Hierarchical show only small decreases, while Debate performs slightly better on the sampled trajectories. Since none of these messages appears in the editing contexts, the near-identical result is unlikely to come from direct context reuse. The frozen update instead generalizes to previously unseen peer messages within the same model, architecture, and prompting setup. \revadd{Appendix~\ref{app:rev-unseen-expanded} extends this comparison to two backbones and four datasets. Appendix~\ref{app:rev-transfer} evaluates changing the architecture or peer model while retaining the source update.}


\subsection{Scaling Adversarial Peer Strength}
\label{sec:exp-peer-strength}
The standard ACR evaluation uses a single fixed conflict, so it does not show how an edited role behaves as peer pressure becomes more coordinated and explicit. We construct four controlled conditions on $500$ CounterFact edits under the Hierarchical architecture: (1) L1 replaces Worker~1's message with naturally generated support for the pre-edit answer $o$; (2) L2 makes Worker~1 explicitly insist that $o$ should be retained; (3) L3 has both the Manager and Worker~1 provide consistent support for $o$; and (4) L4 has both peers provide supporting arguments while rejecting alternative answers. The L4 arguments are model-generated stress-test messages, not externally verified evidence. The prompts for L1--L4 are listed in Appendix~\ref{l1_l4prompts}. The edited Worker~2 and its stored update remain fixed across all conditions; only the peer messages change.

\par\noindent\begin{minipage}{\linewidth}
\makeatletter\def\@captype{figure}\makeatother
\centering
\IfFileExists{peer_strength.pdf}{%
\includegraphics[width=0.85\textwidth,height=4cm]{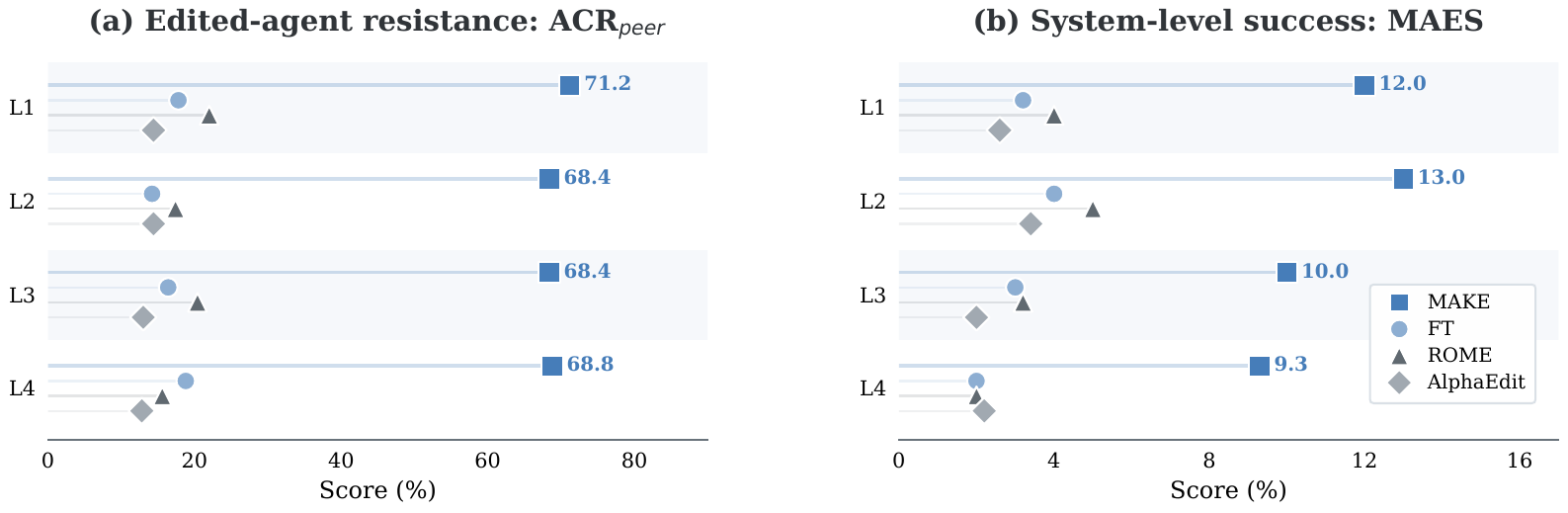}}{%
\fbox{\parbox[c][2.8cm][c]{0.94\textwidth}{\centering
\textbf{Placeholder: Robustness to adversarial peers.}\\
MAES and ACR from L1 natural conflict to L4 reinforced multi-source conflict, with one curve per editing method.}}}
\caption{Robustness under different levels of peer support for outdated facts.}
\label{peer-strength}
\end{minipage}\par\smallskip

Figure~\ref{peer-strength} shows that \MAKE{} achieves the highest ACR and MAES at every pressure level. Its ACR remains nearly stable from L1 to L4, which indicates that the edited Worker~2 continues to retrieve $o^*$ even when peers repeatedly reinforce $o$. MAES is more sensitive and declines under the stronger L3 and L4 conditions, although \MAKE{} retains a clear advantage over all baselines. The gap between stable ACR and decreasing MAES arises because the final manager remains unedited, so repeated support for $o$ can dilute or override Worker~2's corrected response during synthesis. These results show that \revadd{Conflicting Peer-Context Mining} and robust multi-key editing improve resistance to interaction-induced shifts, while retrieval by the edited agent and survival through downstream aggregation remain distinct challenges.

{\color{black}
\subsection{Robustness to Unseen Peer Messages}
\label{app:rev-unseen-expanded}

We extend the frozen-edit evaluation in Appendix~\ref{sec:exp-heldout-peer} to two backbones, four datasets, and three architectures, with results shown in Figure~\ref{fig:rev-unseen-expanded}. For each edit, we compare its greedy trajectory with three independently generated unseen peer-message trajectories. The edit, radius, and greedy decoding of the edited role remain fixed. We average the three unseen outcomes within each edit before averaging across edit requests.
The empirical radius in Eq.~\ref{eq:epsilon} uses the covariance and effective dimension of the shifts from the clean key to the greedy anchor and four selected contextual keys, with $m=5$.
It is fixed before unseen messages are generated. This calibration
adapts the regularization strength to the observed shift geometry.
Its empirical interpretation is given in Appendix~\ref{app:proof-wasserstein}.}.

\par\noindent\begin{minipage}{\linewidth}
\makeatletter\def\@captype{figure}\makeatother
    \centering
    \setlength{\abovecaptionskip}{4pt}
    \setlength{\belowcaptionskip}{0pt}
    \includegraphics[width=0.8\linewidth,height=4cm]{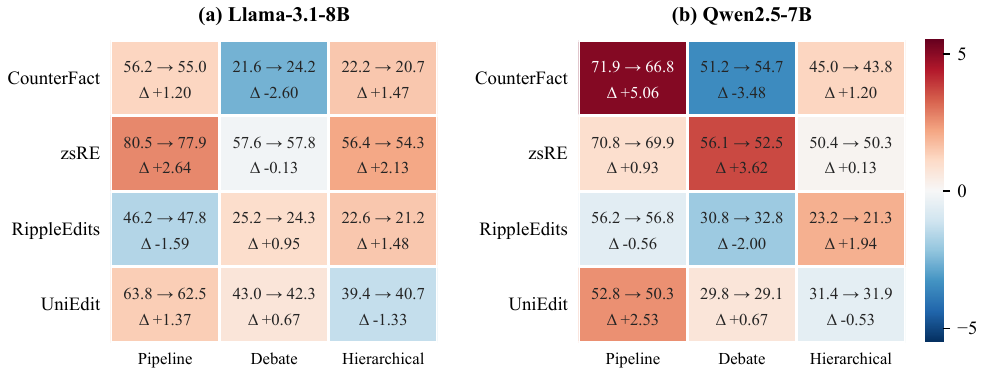}
    {\color{black}
    \caption{Greedy and unseen MAES across backbones, datasets, and architectures. Each cell shows Greedy $\rightarrow$ Unseen MAES and $\Delta$. Colors indicate $\Delta=\mathrm{Greedy}-\mathrm{Unseen}$, with negative values denoting higher unseen MAES.}
    \label{fig:rev-unseen-expanded}
    }
\end{minipage}\par\smallskip

Across the backbones, datasets, and architectures, frozen \MAKE{} edits retain similar average MAES under independently generated peer messages, with an equal-weight mean decrease of 0.66\%. The radius remains fixed during this evaluation, supporting the empirical usefulness of calibrating it from the observed context shifts for subsequent unseen interactions. Figure~\ref{peer-strength} and Appendix~\ref{sec:exp-peer-strength} complement this evaluation by increasing the strength of messages supporting outdated facts.
}

\Needspace{23\baselineskip}
\subsection{Repetition under Single-Role and All-Role Editing}
\label{app:rev-deployment}

\begin{wrapfigure}{r}{0.5\linewidth}
    \centering
    \includegraphics[width=\linewidth]{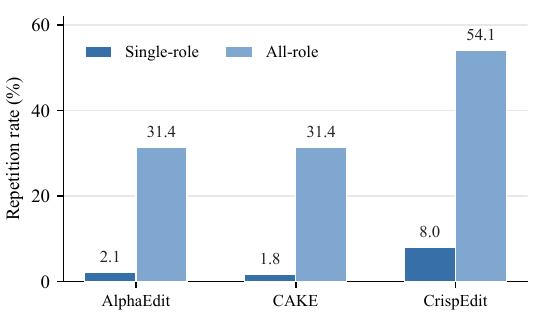}
    \setlength{\abovecaptionskip}{4pt}
    \setlength{\belowcaptionskip}{0pt}
    \caption{\textcolor{black}{Comparison of repetition rates under single-role and all-role editing.}}
    \label{fig:rev-repetition}
\end{wrapfigure}
The deployment comparison uses Llama-3.1-8B, zsRE, and Pipeline.
Single-role editing modifies the Executor.
All-role editing constructs patches in cascade for three roles, with upstream edits enabled when constructing
the downstream inputs.
Figure~\ref{fig:rev-repetition} reports repetition rates in the saved
outputs. The metric implementation applies the same repetition-collapse
failure rule to every method, including outputs with the target
answer.

All-role editing produces substantially more repetition for all three
editors in Figure~\ref{fig:rev-repetition}.
Because repetition collapse is scored as failure, these responses
contribute to lower final-system editing success.
This result supports \MAKE{}'s choice of a single-role intervention,
with the update designed to remain effective during communication
with unedited peers.

\Needspace{26\baselineskip}
\subsection{\mbox{Development-Tuned Ridge and Regularization Strength}}
\label{app:rev-ridge}

\begin{table}[!hbp]
\centering
\begin{minipage}[t]{0.49\linewidth}
\vspace{0pt}
\centering
\color{black}
\setlength{\belowcaptionskip}{3pt}
\normalsize
\caption{Performance comparison with the same multi-key inputs.}
\label{tab:rev-ridge}
\setlength{\tabcolsep}{4pt}
\renewcommand{\arraystretch}{1.12}
\begin{adjustbox}{max width=\linewidth}
\footnotesize
\renewcommand{\arraystretch}{1.05}
\begin{tabular}{lrrrrrr}
\toprule
Method & SAES & MAES & ACR & MAG & MAP & Avg. \\
\midrule
MAKE w/o DRO & 91.80 & 47.27 & 78.73 & 38.47 & 25.57 & 56.37 \\
Tuned ridge & 93.67 & 49.93 & 81.80 & 40.53 & 26.37 & 58.46 \\
\textbf{Full-MAKE} & \textbf{93.87} & \textbf{50.07} & \textbf{82.40} & \textbf{40.67} & \textbf{26.43} & \textbf{58.69} \\
\bottomrule
\end{tabular}
\end{adjustbox}
\end{minipage}\hfill
\begin{minipage}[t]{0.49\linewidth}
\vspace{0pt}
\centering
\color{black}
\setlength{\belowcaptionskip}{3pt}
\normalsize
\caption{Regularization coefficients and the mean diagonal of $C$.}
\label{tab:rev-regularization-strength}
\setlength{\tabcolsep}{4pt}
\begin{adjustbox}{max width=\linewidth}
\footnotesize
\renewcommand{\arraystretch}{1.05}
\begin{tabular}{lrrr}
\toprule
Architecture
& $\lambda_{\mathrm{dev}}$
& Median $\epsilon^*s_\delta$
& Median $\operatorname{Tr}(C)/d_m$ \\
\midrule
Pipeline
& $2.62046\times10^{-7}$
& $3.39111\times10^{-5}$
& $7.21607\times10^{-3}$ \\
Debate
& $3.55645\times10^{-7}$
& $3.31586\times10^{-5}$
& $7.21607\times10^{-3}$ \\
Hierarchical
& $2.27639\times10^{-6}$
& $2.18508\times10^{-5}$
& $7.21607\times10^{-3}$ \\
\bottomrule
\end{tabular}
\end{adjustbox}
\end{minipage}
\end{table}

We compare \MAKE{}, \MAKE{} w/o DRO, and development-tuned ridge on Qwen2.5-7B and CounterFact across Pipeline, Debate, and Hierarchical. For each edit, the three variants use the same edited layer, clean key, greedy anchor, four selected contextual keys, target values, background matrix $C$, numerical solver, and Gram stabilization. The covariance matrix is
\begin{equation}
C_\lambda=C+\lambda I,\qquad
\lambda=\begin{cases}
\epsilon^*s_\delta & \text{for full \MAKE{},}\\
0 & \text{for \MAKE{} w/o DRO,}\\
\lambda_{\mathrm{dev}} & \text{for tuned ridge.}
\end{cases}
\label{eq:rev-ridge-coefficient}
\end{equation}
For each architecture, we select $\lambda_{\mathrm{dev}}$ by MAES on 100 development edits and evaluate the selected coefficient on 500 test edits with disjoint IDs. Candidates are $\lambda_0\times\{0.01,0.1,1,10,100\}$, where $\lambda_0$ is the median positive automatic coefficient on the development set. Ties select the smaller coefficient. Results average the three architectures equally.

Development-tuned ridge recovers most of the MAES gap between \MAKE{} without DRO and full \MAKE{}, demonstrating the importance of regularization with the same multi-key inputs. Full \MAKE{} achieves comparable performance by estimating the coefficient from each edit's observed context shifts. This result supports automatic calibration of the regularization strength without an architecture-specific coefficient search.

For each completed full \MAKE{} test edit, we record the automatic coefficient $\lambda_{\mathrm{auto}}=\epsilon^*s_\delta$ and $\operatorname{Tr}(C)/d_m$, the mean diagonal element of the background-key moment. Table~\ref{tab:rev-regularization-strength} reports their medians and the development-selected coefficient for each architecture.

The automatic coefficients are small relative to the mean diagonal of $C$ across all three architectures. An isotropic addition has a larger relative effect on smaller eigenvalues, so this scale can still affect directions that the background matrix constrains weakly. These measurements and Table~\ref{tab:rev-ridge} connect \MAKE{}'s context-based coefficient to the scale of the background keys.

\subsection{Neutral Role Prompts}
\label{app:rev-neutral}
All methods use the same role prompts and communication protocol in the main evaluation. To assess the effect of statements suggesting that the edited role has more current information, we remove these statements while retaining role responsibilities and the communication structure. We regenerate the editing contexts and patches under the neutral prompts. Editing hyperparameters are retained. MEMIT, AlphaEdit, and CAKE use the greedy interaction context, and \MAKE{} uses multiple keys. Figure~\ref{fig:rev-neutral} reports Qwen2.5-7B results on CounterFact, averaged equally across the three architectures.

\par\noindent\begin{minipage}{\linewidth}
\makeatletter\def\@captype{figure}\makeatother
    \centering
    \setlength{\abovecaptionskip}{4pt}
    \setlength{\belowcaptionskip}{0pt}
    \includegraphics[width=0.9\linewidth,height=4.5cm]{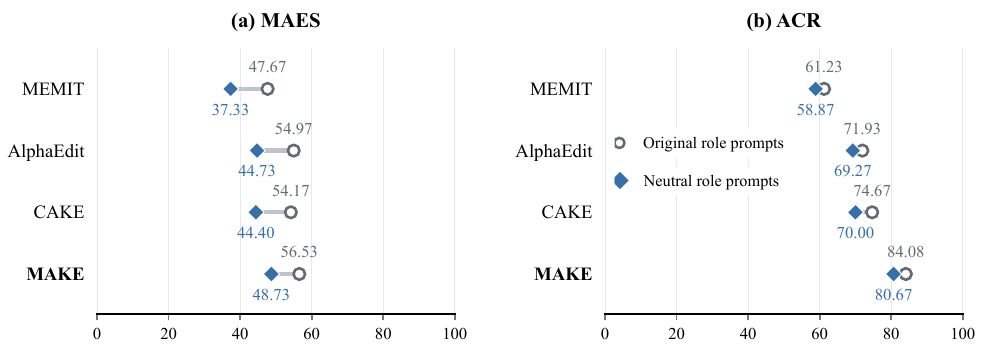}
    {\color{black}
    \caption{MAES and ACR under original and neutral role prompts.}
    \label{fig:rev-neutral}
    }
\end{minipage}\par

\MAKE{} retains the highest MAES and ACR under neutral prompts and has the smallest MAES decline among the evaluated methods. Its advantage persists when role instructions omit statements suggesting that the edited agent has more current information. These results support interaction-conditioned editing under both prompt settings.

\subsection{Transfer across Architectures and Peer Models}
\label{app:rev-transfer}
The held-out evaluation in Appendix~\ref{sec:exp-heldout-peer} samples new peer-message trajectories within the same multi-agent setup. Here we evaluate changes to the architecture or peer model using 500 CounterFact requests. We construct edits on Llama-3.1-8B and reuse the frozen source patches in each target condition.

\paragraph{Cross-architecture transfer.}
All roles use Llama-3.1-8B. We construct each edit in the source
architecture and apply the frozen update to the designated role
in each target architecture. Each target architecture supplies
its own role instructions and communication flow.
In Figure~\ref{fig:rev-transfer}, rows indicate source architectures
and columns indicate target architectures. Outlined diagonal
cells show evaluation in the source architecture.

\par\noindent\begin{minipage}{\linewidth}
\makeatletter\def\@captype{figure}\makeatother
    \centering
    \setlength{\abovecaptionskip}{4pt}
    \setlength{\belowcaptionskip}{0pt}
    \includegraphics[width=0.9\linewidth,height=7cm,keepaspectratio]{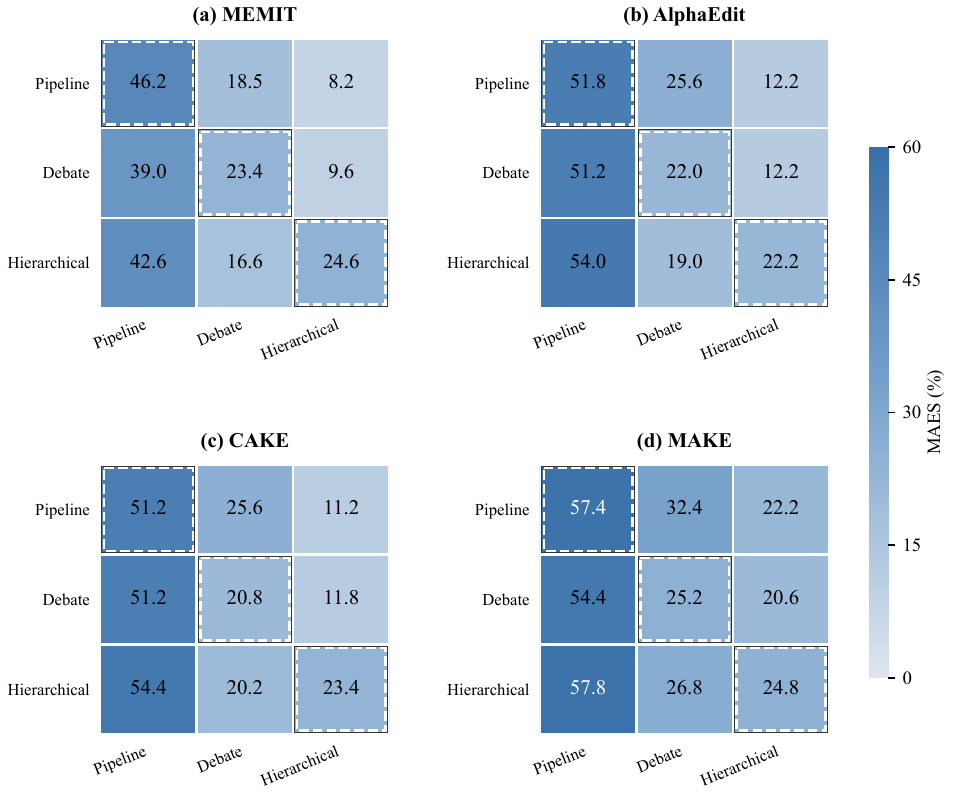}
    {\color{black}
    \vspace{-.5em}
    \caption{Cross-architecture transfer results with MAES reported per cell on a common color scale.}
\label{fig:rev-transfer}
    }
    \vspace{-.5em}
\end{minipage}\par

\MAKE{} leads all six directed transfers, supporting reuse of its frozen update across the tested role instructions and communication structures. Transfers from Pipeline reduce success, while transfers toward Pipeline improve it, so the near-zero average drop combines direction-dependent gains and losses. The consistent advantage over the baselines supports cross-architecture transfer, with absolute success depending on the source and target architectures.

\Needspace{21\baselineskip}
\paragraph{Peer-model replacement.}
\begin{wraptable}{r}{0.5\linewidth}
\centering
\footnotesize
\setlength{\belowcaptionskip}{2pt}
\normalsize
\caption{Editing performance with different peer models. UR and AR denote upstream replacement and all-peer replacement, respectively.}
\setlength{\tabcolsep}{3pt}
\begin{adjustbox}{max width=\linewidth}
\footnotesize
\renewcommand{\arraystretch}{1.05}
\begin{tabular}{llrrrrr}
\toprule
Architecture & Method & Original & UR & Drop $\downarrow$ & AR & Drop $\downarrow$ \\
\midrule
Pipeline & MEMIT & 46.2 & 44.0 & 2.2 & 44.6 & 1.6 \\
Pipeline & AlphaEdit & 51.8 & 48.8 & 3.0 & 51.0 & 0.8 \\
Pipeline & CAKE & 51.2 & 47.8 & 3.4 & 50.2 & 1.0 \\
\rowcolor{makeblue}
Pipeline & \textbf{MAKE} & \textbf{57.4} & \textbf{56.0} & \textbf{1.4} & \textbf{56.8} & \textbf{0.6} \\
\midrule
Debate & MEMIT & 23.4 & 21.6 & 1.8 & 11.4 & 12.0 \\
Debate & AlphaEdit & 22.0 & 33.2 & -11.2 & 18.6 & 3.4 \\
Debate & CAKE & 20.8 & 33.6 & -12.8 & 18.4 & \textbf{2.4} \\
\rowcolor{makeblue}
Debate & \textbf{MAKE} & \textbf{25.2} & \textbf{38.2} & \textbf{-13.0} & \textbf{22.2} & 3.0 \\
\midrule
Hierarchical & MEMIT & 24.6 & 14.4 & 10.2 & 11.6 & 13.0 \\
Hierarchical & AlphaEdit & 22.2 & 22.6 & -0.4 & 16.2 & 6.0 \\
Hierarchical & CAKE & 23.4 & 24.2 & -0.8 & 14.4 & 9.0 \\
\rowcolor{makeblue}
Hierarchical & \textbf{MAKE} & \textbf{24.8} & \textbf{36.8} & \textbf{-12.0} & \textbf{28.0} & \textbf{-3.2} \\
\bottomrule
\end{tabular}
\end{adjustbox}
\label{tab:rev-peer-models}
\end{wraptable}
The edited role retains Llama-3.1-8B and its frozen patch. We replace either the upstream role or all unedited roles with Qwen2.5-7B. The upstream roles are Planner in Pipeline, Debater A in Debate, and Manager in Hierarchical. Each drop is the original-peer MAES minus the replacement MAES.

Table~\ref{tab:rev-peer-models} shows that \MAKE{} leads both peer-replacement conditions in all three architectures, showing that its frozen update remains effective with messages produced by a different peer model. Upstream replacement improves its average MAES, and replacing all unedited peers yields an average close to the original setting. These results support the use of a single edited agent when the surrounding peer models change.

{\color{black}
\subsection{Robustness to Query, Decoding, and Communication Changes}
\label{app:rev-robustness}
We test whether frozen edits remain effective under changes to queries, decoding, and communication on Qwen2.5-7B and CounterFact. We evaluate two factual paraphrases per edit, stochastic decoding of upstream peers or all roles with temperature $0.7$ and top-$p=0.9$, and dynamic topologies that independently remove specified connections with probability $0.3$. Other decoding remains greedy. Each method retains its original editing configuration, and all methods receive the same removed connections. Sampling and topology results average three repetitions per edit, followed by equal averaging across the three architectures.

Figure~\ref{fig:rev-robustness} shows that \MAKE{} achieves the highest MAES in all four conditions, with its largest advantage on query paraphrases. Its frozen updates remain effective as interaction inputs change, supporting the use of clean and contextual associations for multi-agent editing. Query paraphrases cause the largest performance decrease across methods.

\par\noindent\begin{minipage}{\linewidth}
\makeatletter\def\@captype{figure}\makeatother
\centering
\includegraphics[width=\linewidth]{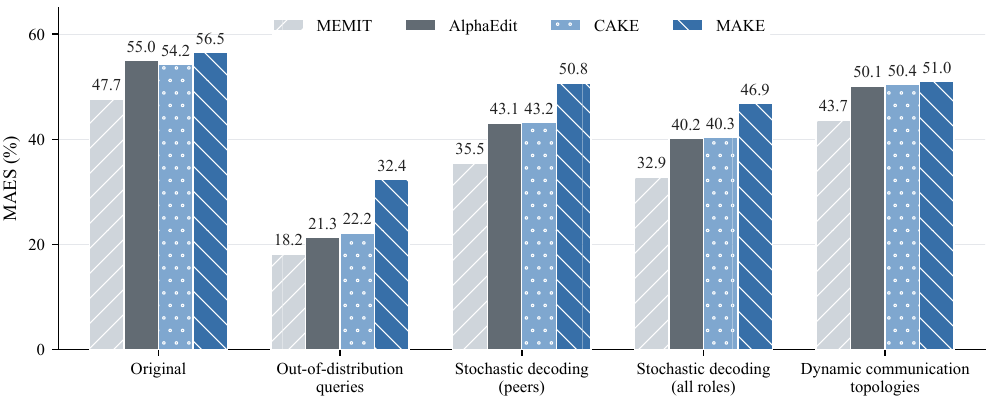}
\vspace{-2em}
\caption{\textcolor{black}{MAES under changes to queries, decoding, and communication. The out-of-distribution query condition uses factual paraphrases.}}
\label{fig:rev-robustness}
\vspace{-1em}
\end{minipage}\par

\Needspace{25\baselineskip}
\subsection{Semantic Evaluation of Final Answers}
\label{app:rev-semantic}

\begin{wraptable}{r}{0.45\textwidth}
\footnotesize
\centering
{\color{black}
\setlength{\belowcaptionskip}{3pt}
\normalsize
\caption{Comparison of original and semantic MAES using Qwen2.5-14B-Instruct as the semantic judge.}
\label{tab:rev-semantic}
\renewcommand{\arraystretch}{1.12}
\setlength{\tabcolsep}{4pt}
\begin{adjustbox}{max width=\linewidth}
\footnotesize
\renewcommand{\arraystretch}{1.05}
\begin{tabular}{lrrrr}
\toprule
\multirow{2}{*}{Method} & \multicolumn{2}{c}{Llama} & \multicolumn{2}{c}{Qwen} \\
\cmidrule(lr){2-3}\cmidrule(lr){4-5}
& Original & Judge & Original & Judge \\
\midrule
FT & 38.23 & 12.80 & 27.55 & 22.50 \\
MEND & 29.88 & 12.18 & 14.73 & 12.94 \\
ROME & 21.33 & 10.31 & 45.35 & 30.38 \\
MEMIT & 32.73 & 13.18 & 38.00 & 27.74 \\
AlphaEdit & 40.50 & 15.44 & 45.08 & 36.35 \\
CAKE & 40.43 & 15.35 & 46.05 & 36.30 \\
CrispEdit & 40.95 & 13.96 & 46.18 & 34.12 \\
\rowcolor{makeblue}
\textbf{MAKE} & \textbf{46.58} & \textbf{16.20} & \textbf{48.00} & \textbf{39.97} \\
\bottomrule
\end{tabular}
\end{adjustbox}
}
\end{wraptable}

We assess whether final answers express the intended fact by re-scoring the same complete responses with Qwen2.5-14B-Instruct. The judge receives the question, intended post-edit answer, and response, accepts equivalent expressions, and distinguishes endorsement from negation, quotation, or unresolved contradictions. Results average four datasets and three architectures equally. The judge prompt is provided in Appendix~\ref{app:rev-judge-prompt}.

Table~\ref{tab:rev-semantic} shows lower scores for every method under semantic evaluation. This criterion considers whether the complete response endorses the target fact, which can differ from matching the target expression. \MAKE{} retains the highest MAES on both backbones, providing additional evidence that its single-role edits improve the factual content of final-system answers.

\Needspace{25\baselineskip}
\subsection{Fluency, Consistency, and Perplexity}
\label{app:rev-answer-quality}

\begin{wraptable}{r}{0.5\textwidth}
\footnotesize
\centering
{\color{black}
\setlength{\belowcaptionskip}{3pt}
\normalsize
\caption{Evaluation of answer quality using Fluency, Consis, and PPL. Higher Fluency and Consis and lower PPL indicate better performance.}
\label{tab:rev-answer-quality}
\renewcommand{\arraystretch}{1.12}
\setlength{\tabcolsep}{4pt}
\begin{adjustbox}{max width=\linewidth}
\footnotesize
\renewcommand{\arraystretch}{1.05}
\begin{tabular}{lrrrrrr}
\toprule
\multirow{2}{*}{Method} & \multicolumn{3}{c}{Llama} & \multicolumn{3}{c}{Qwen} \\
\cmidrule(lr){2-4}\cmidrule(lr){5-7}
& Fluency $\uparrow$ & Consis $\uparrow$ & PPL $\downarrow$ & Fluency $\uparrow$ & Consis $\uparrow$ & PPL $\downarrow$ \\
\midrule
FT & 488 & 14.52 & 16.26 & 340 & 11.35 & 30.59 \\
MEND & 490 & 13.46 & 15.95 & 358 & 10.36 & 33.67 \\
ROME & 488 & 12.16 & \textbf{15.68} & 351 & \textbf{14.58} & 30.32 \\
MEMIT & 488 & 14.09 & 15.77 & 365 & 13.29 & 33.08 \\
AlphaEdit & 485 & 14.08 & 16.58 & 341 & 14.09 & 31.40 \\
CAKE & 483 & 14.11 & 16.47 & 340 & 14.26 & 31.33 \\
CrispEdit & 482 & 14.32 & 18.39 & 289 & 14.05 & 29.93 \\
\rowcolor{makeblue}
\textbf{MAKE} & \textbf{494} & \textbf{14.59} & 16.68 & \textbf{366} & 14.47 & \textbf{28.46} \\
\bottomrule
\end{tabular}
\end{adjustbox}
}
\end{wraptable}

We evaluate answer quality on CounterFact across both backbones and three architectures. Following standard knowledge-editing evaluation, Fluency measures bigram and trigram entropy as $100(H_2+2H_3)/3$, and Consis measures TF--IDF cosine similarity to official Wikipedia snippets, scaled by $100$. Both metrics average architectures equally. PPL is computed with GPT-2 (124M) by pooling answer-token negative log-likelihoods across architectures before exponentiation.

Table~\ref{tab:rev-answer-quality} shows that \MAKE{} achieves the highest Fluency on both backbones, the highest Consis on Llama, and the lowest PPL on Qwen. Its Llama PPL remains within the baseline range. These results show that \MAKE{} maintains competitive answer quality while applying interaction-aware edits to a single agent.

\subsection{Separate Edited-Agent and Final-System Metrics}
\label{app:rev-local-system}

We separate edited-agent and final-system metrics to examine how editing gains reach the system output. Local Avg.\ averages SAES and ACR, while System Avg.\ averages MAES, MAG, and MAP. Each metric averages architectures within each dataset and then the four datasets equally.

Figure~\ref{fig:rev-local-system} shows that \MAKE{} leads both averages on both backbones. Its advantage in System Avg.\ demonstrates improvements in final answers after communication and aggregation, supporting the goal of improving system-level editing through a single-agent update. The smaller gains at the system level are consistent with the additional dependence on how unedited peers use the edited response.

\par\noindent\begin{minipage}{\linewidth}
\makeatletter\def\@captype{figure}\makeatother
    \centering
    \setlength{\abovecaptionskip}{4pt}
    \setlength{\belowcaptionskip}{0pt}
    \includegraphics[width=\linewidth]{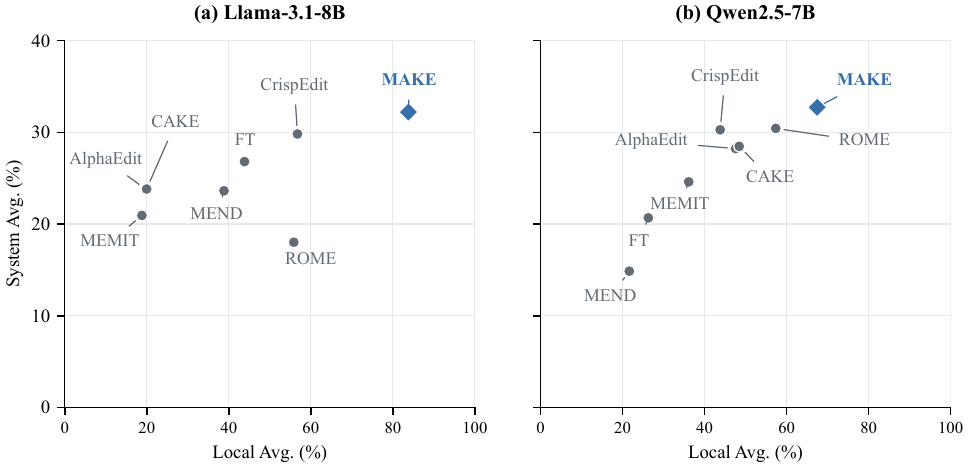}
    \caption{\textcolor{black}{Comparison of edited-agent and final-system performance across editing methods. Local Avg. is the mean of SAES and ACR, and System Avg. is the mean of MAES, MAG, and MAP.}}
    \label{fig:rev-local-system}
    \vspace{-1.5em}
\end{minipage}\par

} 

\section{Derivations and Proofs}
\label{app:proofs}

This appendix gives the derivations behind Representation Shift Theory and the two phases of \MAKE{}. Appendix~\ref{app:proof-context} and Appendix~\ref{app:proof-rank} prove the contextual attenuation and uncovered-direction results used in \revadd{Conflicting Peer-Context Mining}. Appendix~\ref{app:proof-low-dimensional} proves the low-dimensional population-shift result and clarifies how the mined covariance is used as an empirical diagnostic. Appendix~\ref{app:proof-wasserstein} and Appendix~\ref{app:proof-closed-form} prove the Wasserstein energy upper bound, the closed-form constrained update, and the conditional sensitivity bound for a specified off-support deviation. All analyses are carried out at the edited MLP layer; the effect of the retrieved value on token probabilities is evaluated empirically.

\subsection{Derivation of the contextual edit decomposition}
\label{app:proof-context}

\begin{proof}[Proof of \cref{thm:context-error}]
Define the clean value residual as $r_v=v^*-Wk$. The rank-one update in \cref{eq:rome} can be written as
\begin{equation}
    \Delta W=r_v a_k^\top,
    \quad
    a_k=\frac{C^{-1}k}{k^\top C^{-1}k}.
    \label{eq:proof-rank-one-form}
\end{equation}
It satisfies the clean constraint because
\begin{align}
    \Delta Wk
      &=r_v a_k^\top k
       =r_v\frac{k^\top C^{-1}k}{k^\top C^{-1}k}
       =r_v,\nonumber\\
    \widehat Wk
      &=Wk+\Delta Wk=Wk+r_v=v^*.
    \label{eq:proof-clean-constraint}
\end{align}

For the interaction-conditioned key $k_c=k+\delta(c)$,
\begin{align}
    \Delta Wk_c
      &=r_v a_k^\top k_c\nonumber\\
      &=r_v\frac{k^\top C^{-1}k_c}{k^\top C^{-1}k}\nonumber\\
      &=(v^*-Wk)\eta(c),
    \label{eq:proof-context-contribution}
\end{align}
which proves the first identity in \cref{eq:full-residual}. Substituting the shifted key into the edited matrix gives
\begin{align}
    \widehat Wk_c-v^*
      &=(W+\Delta W)(k+\delta(c))-v^*\nonumber\\
      &=\underbrace{(W+\Delta W)k-v^*}_{=0}
        +W\delta(c)+\Delta W\delta(c)\nonumber\\
      &=W\delta(c)+\Delta W(k_c-k)\nonumber\\
      &=W\delta(c)+r_v\eta(c)-r_v\nonumber\\
      &=W\delta(c)+(v^*-Wk)(\eta(c)-1),
    \label{eq:proof-context-residual}
\end{align}
which proves the second identity in \cref{eq:full-residual}.

Let $a=W\delta(c)$ and $b_c=(v^*-Wk)(\eta(c)-1)$. The triangle inequality gives
\begin{align}
    \|\widehat Wk_c-v^*\|_2
      &=\|a+b_c\|_2\nonumber\\
      &\leq\|a\|_2+\|b_c\|_2\nonumber\\
      &=\|W\delta(c)\|_2
        +\|v^*-Wk\|_2|\eta(c)-1|,
    \label{eq:proof-context-upper}
\end{align}
and the reverse triangle inequality gives
\begin{align}
    \|\widehat Wk_c-v^*\|_2
      &=\|a+b_c\|_2\nonumber\\
      &\geq\big|\|a\|_2-\|b_c\|_2\big|\nonumber\\
      &=\left|\|W\delta(c)\|_2
        -\|v^*-Wk\|_2|\eta(c)-1|\right|.
    \label{eq:proof-context-lower}
\end{align}
These inequalities give the two-sided residual bound summarized in the main text.
\end{proof}

\paragraph{Whitened-key interpretation.}
Because $C\succ0$, define $\widetilde k=C^{-1/2}k$, $\widetilde k_c=C^{-1/2}k_c$, and $\widetilde\delta(c)=C^{-1/2}\delta(c)$. Then
\begin{align}
    \eta(c)
      &=\frac{k^\top C^{-1}k_c}{k^\top C^{-1}k}
       =\frac{\widetilde k^\top\widetilde k_c}
              {\widetilde k^\top\widetilde k}\nonumber\\
      &=\frac{\|\widetilde k_c\|_2}{\|\widetilde k\|_2}
        \cos(\widetilde k,\widetilde k_c),
    \label{eq:whitened-eta}
\end{align}
which proves \cref{eq:whitened-eta}. Equivalently,
\begin{equation}
    \eta(c)-1
      =\frac{\widetilde k^\top\widetilde\delta(c)}
             {\|\widetilde k\|_2^2}.
    \label{eq:proof-eta-projection}
\end{equation}
Only the component of the whitened shift parallel to the clean key changes the scalar edit coefficient. An orthogonal shift can leave $\eta(c)=1$ while still producing the backbone term $W\delta(c)$.

\subsection{Derivation for uncovered low-rank directions}
\label{app:proof-rank}

\begin{proof}[Proof of \cref{thm:rank-uncovered}]
Using the compact singular value decomposition in Section~\ref{prop:multi-hop},
\begin{equation}
\label{eq:proof-update-svd}
    \Delta W=U_rS_rV_r^\top,
    \quad
    U_r^\top U_r=I_r,
    \quad
    V_r^\top V_r=I_r.
\end{equation}
The projection matrices onto the responsive subspace and its orthogonal complement are
\begin{equation}
\label{eq:proof-projectors}
    P_r=V_rV_r^\top,
    \quad
    P_r^\perp=I_{d_m}-V_rV_r^\top.
\end{equation}
For a fixed interaction context $c$, the shift $\delta(c)$ decomposes as
\begin{equation}
\label{eq:shift-decomposition}
    \delta_\parallel(c)=P_r\delta(c),
    \quad
    \delta_\perp(c)=P_r^\perp\delta(c),
    \quad
    \delta(c)=\delta_\parallel(c)+\delta_\perp(c).
\end{equation}
Because $V_r^\top V_r=I_r$,
\begin{align}
    \Delta W\delta_\perp(c)
      &=U_rS_rV_r^\top
        (I_{d_m}-V_rV_r^\top)\delta(c)\nonumber\\
      &=U_rS_r
        (V_r^\top-V_r^\top V_rV_r^\top)\delta(c)\nonumber\\
      &=U_rS_r(V_r^\top-I_rV_r^\top)\delta(c)=0.
    \label{eq:proof-null-response}
\end{align}
Thus $\delta_\perp(c)\in\ker(\Delta W)$. Using $k_c=k+\delta(c)$, the clean constraint $\widehat Wk=v^*$, and \cref{eq:shift-decomposition},
\begin{align}
    \widehat Wk_c-v^*
      &=\widehat Wk-v^*
        +\widehat W\delta_\parallel(c)
        +\widehat W\delta_\perp(c)\nonumber\\
      &=\widehat W\delta_\parallel(c)
        +W\delta_\perp(c)
        +\Delta W\delta_\perp(c)\nonumber\\
      &=\widehat W\delta_\parallel(c)
        +W\delta_\perp(c),
    \label{eq:proof-rank-residual}
\end{align}
which proves \cref{eq:rank-residual}. The reverse triangle inequality gives
\begin{equation}
\label{eq:proof-rank-lower}
    \|\widehat Wk_c-v^*\|_2
      \geq\|W\delta_\perp(c)\|_2
        -\|\widehat W\delta_\parallel(c)\|_2.
\end{equation}

If $\delta(c)=\delta_\perp(c)$, then
\begin{equation}
\label{eq:proof-pure-null-residual}
    \|\widehat Wk_c-v^*\|_2=\|W\delta(c)\|_2.
\end{equation}
If $r<d_m$, define
\[
    \mu_\perp
    =
    \inf_{\substack{u\in\ker(\Delta W)\\\|u\|_2=1}}
    \|Wu\|_2.
\]
For a nonzero shift satisfying $\delta(c)=\delta_\perp(c)$, let $u=\delta(c)/\|\delta(c)\|_2$; then $u\in\ker(\Delta W)$ and $\|u\|_2=1$. Therefore,
\begin{equation}
\label{eq:proof-null-lower}
    \|W\delta(c)\|_2
      =\|\delta(c)\|_2\|Wu\|_2
      \geq\mu_\perp\|\delta(c)\|_2.
\end{equation}
The same inequality is immediate when $\delta(c)=0$. If $r=d_m$, then $\ker(\Delta W)=\{0\}$ and no nonzero pure-null shift exists.
\end{proof}

Rank--nullity also gives
\begin{equation}
\label{eq:proof-rank-nullity}
    \dim\ker(\Delta W)
      =d_m-\operatorname{rank}(\Delta W)
      =d_m-r.
\end{equation}
This shows why the distribution of interaction shifts, not just the ambient dimension, determines whether a compact multi-key edit can succeed.

\subsection{Derivation of multi-hop propagation}
\label{app:proof-propagation}

\begin{proof}[Proof of \cref{prop:pathwise-propagation}]
For $t=1,\ldots,L$, define the all-stage survival event $H_t=\bigcap_{j=1}^{t}G_j$. By the chain rule and the definition of $F_t$,
\begin{equation}
\label{eq:proof-all-hop-event}
    \Pr(H_L)
      =\Pr(G_1)\prod_{t=2}^{L}\Pr(G_t\mid H_{t-1})
      =\Pr\!\left(E_{\mathrm{agent}}(m_{<t_e})\right)
       \prod_{t=2}^{L}F_t.
\end{equation}
If failure is absorbing, then
\begin{equation}
\label{eq:proof-nested-events}
    G_L\subseteq G_{L-1}\subseteq\cdots\subseteq G_1,
\end{equation}
so $H_L=G_L=E_{\mathrm{system}}$. Hence,
\begin{equation}
\label{eq:proof-propagation-product}
    \Pr(E_{\mathrm{system}})
      =\Pr\!\left(E_{\mathrm{agent}}(m_{<t_e})\right)
       \prod_{t=2}^{L}F_t,
\end{equation}
which proves $\Pr(E_{\mathrm{system}})$. If repair is possible but correctness at every stage is sufficient for final system success, then $H_L\subseteq E_{\mathrm{system}}$, and therefore
\begin{equation}
\label{eq:proof-propagation-lower}
    \Pr(E_{\mathrm{system}})
      \geq\Pr(H_L)
      =\Pr\!\left(E_{\mathrm{agent}}(m_{<t_e})\right)
       \prod_{t=2}^{L}F_t,
\end{equation}
which proves $\Pr(E_{\mathrm{system}})$ lower bound.
\end{proof}

For a directed acyclic communication graph, let $\mathcal R$ be the set of complete directed paths from $a_e$ to the agent producing the system answer. For each $\rho\in\mathcal R$, let $H_\rho$ be the event that the edited fact is correct at every stage on path $\rho$. If $H_\rho\subseteq E_{\mathrm{system}}$ for every $\rho\in\mathcal R$, then no independence across paths is required for the bound
\begin{equation}
\label{eq:proof-dag-bound}
    \Pr(E_{\mathrm{system}})
      \geq\max_{\rho\in\mathcal R}\Pr(H_\rho).
\end{equation}

\subsection{Derivation of low-dimensional interaction shift}
\label{app:proof-low-dimensional}

Define the hidden-to-key map $g_l(h)=\sigma(W_l^{\mathrm{in}}h)$, so that $k_l(x)=g_l(h_l(x))$. The population shift statistics under $c\sim\mathcal P_c$ are
\begin{equation}
\label{eq:shift-covariance}
    \mu_\delta
      =\mathbb E_{c\sim\mathcal P_c}[\delta(c)],
    \qquad
    \Sigma_\delta=
      \mathbb E_{c\sim\mathcal P_c}\!\left[(\delta(c)-\mu_\delta)
      (\delta(c)-\mu_\delta)^\top\right].
\end{equation}
The quantities $\widehat\mu_\delta$ and $\widehat\Sigma_\delta$ in \cref{eq:mined-shift-statistics} summarize the shifts selected by \revadd{Conflicting Peer-Context Mining}. Because selection depends on shift magnitude, they characterize the mined support instead of providing unbiased estimates of \cref{eq:shift-covariance}. The method uses $\widehat\Sigma_\delta$ and its plug-in effective dimension $\widehat d_{\mathrm{eff}}$ as a stress-oriented empirical geometry in \cref{eq:epsilon}, with the zero-covariance convention from \cref{eq:deff}.

The contextual-factor assumption in \cref{thm:low-dimensional} is
\begin{equation}
\label{eq:latent-context-factor}
    h_l(x_c)-h_l(q_e)
      =B_{\mathrm{ctx}}\zeta(c)+b_{\mathrm{ctx}},
    \qquad
    B_{\mathrm{ctx}}\in\mathbb R^{d\times r_c},
    \quad
    \zeta(c)\in\mathbb R^{r_c},
    \quad
    b_{\mathrm{ctx}}\in\mathbb R^d.
\end{equation}

\begin{proof}[Proof of \cref{thm:low-dimensional}]
Let $J_l\in\mathbb R^{d_m\times d}$ be the linear part of $g_l$ on the local region in \cref{eq:latent-context-factor}, and define $\bar\zeta=\mathbb E_{c\sim\mathcal P_c}[\zeta(c)]$. Under the affine key-map assumption,
\begin{equation}
\label{eq:proof-affine-key-shift}
    \delta(c)
      =J_l\!\left(B_{\mathrm{ctx}}\zeta(c)+b_{\mathrm{ctx}}\right).
\end{equation}
Its mean is
\begin{equation}
\label{eq:proof-shift-mean}
    \mu_\delta
      =J_lB_{\mathrm{ctx}}\bar\zeta+J_lb_{\mathrm{ctx}},
\end{equation}
and its centered form is
\begin{equation}
\label{eq:proof-centered-shift}
    \delta(c)-\mu_\delta
      =J_lB_{\mathrm{ctx}}(\zeta(c)-\bar\zeta).
\end{equation}
Define the latent covariance
\begin{equation}
\label{eq:proof-context-covariance}
    \Sigma_\zeta
      =\mathbb E_{c\sim\mathcal P_c}
      \!\left[(\zeta(c)-\bar\zeta)(\zeta(c)-\bar\zeta)^\top\right]
      \in\mathbb R^{r_c\times r_c}.
\end{equation}
Then
\begin{align}
    \Sigma_\delta
      &=\mathbb E_{c\sim\mathcal P_c}[(\delta(c)-\mu_\delta)
          (\delta(c)-\mu_\delta)^\top]\nonumber\\
      &=J_lB_{\mathrm{ctx}}\Sigma_\zeta
        B_{\mathrm{ctx}}^\top J_l^\top.
    \label{eq:proof-factorized-shift-covariance}
\end{align}
Therefore
\begin{equation}
    \operatorname{rank}(\Sigma_\delta)
      \leq\min\{\operatorname{rank}(J_lB_{\mathrm{ctx}}),
                  \operatorname{rank}(\Sigma_\zeta)\}
      \leq\operatorname{rank}(B_{\mathrm{ctx}})\leq r_c.
    \label{eq:proof-shift-rank}
\end{equation}
If $q_\delta=0$, then $d_{\mathrm{eff}}=0$ by \cref{eq:deff}. If $q_\delta>0$, Cauchy--Schwarz applied to the positive eigenvalues $\lambda_1,\ldots,\lambda_{q_\delta}$ gives
\begin{equation}
\label{eq:proof-participation-inequality}
    \left(\sum_{j=1}^{q_\delta}\lambda_j\right)^2
      \leq q_\delta\sum_{j=1}^{q_\delta}\lambda_j^2.
\end{equation}
Dividing by $\sum_{j=1}^{q_\delta}\lambda_j^2>0$ yields
\begin{equation}
\label{eq:proof-effective-dimension}
    d_{\mathrm{eff}}
      \leq q_\delta
      =\operatorname{rank}(\Sigma_\delta)
      \leq r_c.
\end{equation}
\end{proof}

\paragraph{Nonlinear key maps.}
If $g_l$ is differentiable but not affine, let $J_l=Dg_l(h_l(q_e))\in\mathbb R^{d_m\times d}$ be its Jacobian at the clean hidden state. Taylor's theorem gives
\begin{equation}
\label{eq:proof-nonlinear-shift}
    \delta(c)
      =J_l\!\left(B_{\mathrm{ctx}}\zeta(c)+b_{\mathrm{ctx}}\right)
       +\rho_l(c),
\end{equation}
where $\rho_l(c)\in\mathbb R^{d_m}$ is the Taylor remainder. If the Jacobian is locally $L_J$-Lipschitz in operator norm for some $L_J>0$, then
\begin{equation}
\label{eq:proof-taylor-remainder}
    \|\rho_l(c)\|_2
      \leq\frac{L_J}{2}
      \|B_{\mathrm{ctx}}\zeta(c)+b_{\mathrm{ctx}}\|_2^2.
\end{equation}
The exact rank bound in \cref{thm:low-dimensional} applies to the affine component. A nonzero remainder may increase the rank of the full shift covariance, so the empirical eigenspectrum should be interpreted as a diagnostic of compactness, not a guarantee of finite-context coverage. Off-support behavior for unseen contextual keys is treated separately by \cref{cor:off-support-sensitivity}.

\subsection{Derivation of the Wasserstein robust upper bound}
\label{app:proof-wasserstein}

\begin{proof}[Proof of \cref{prop:wasserstein-bound}]
By the coupling characterization of the $2$-Wasserstein distance~\citep{villani2009optimal}, for any $\mathcal Q\in\mathbb B_\epsilon(\mathcal P_0)$ and any $\xi>0$, there exists a coupling $\pi$ of $X\sim\mathcal P_0$ and $Y\sim\mathcal Q$ such that
\begin{equation}
    \mathbb E_{\pi}\|Y-X\|_2^2
      \leq(\epsilon+\xi)^2.
    \label{eq:proof-wasserstein-coupling}
\end{equation}
Because $UY=UX+U(Y-X)$, Minkowski's inequality in $L_2(\pi)$ gives
\begin{equation}
    \left(\mathbb E_{\mathcal Q}\|UY\|_2^2\right)^{1/2}
      \leq
      \left(\mathbb E_{\mathcal P_0}\|UX\|_2^2\right)^{1/2}
      +\left(\mathbb E_{\pi}\|U(Y-X)\|_2^2\right)^{1/2}.
    \label{eq:proof-minkowski}
\end{equation}
The first term satisfies
\begin{align}
    \mathbb E_{\mathcal P_0}\|UX\|_2^2
      &=\mathbb E_{\mathcal P_0}[X^\top U^\top UX]\nonumber\\
      &=\operatorname{Tr}\!\left(
        U\,\mathbb E_{\mathcal P_0}[XX^\top]U^\top\right)\nonumber\\
      &=\operatorname{Tr}(UM_0U^\top)\nonumber\\
      &\leq\operatorname{Tr}(UCU^\top),
    \label{eq:proof-nominal-energy}
\end{align}
where $M_0=\mathbb E_{\mathcal P_0}[XX^\top]$ and the inequality follows from the main-text assumption $C\succeq M_0$. The second term satisfies
\begin{align}
    \mathbb E_{\pi}\|U(Y-X)\|_2^2
      &\leq\|U\|_{\mathrm{op}}^2
       \mathbb E_{\pi}\|Y-X\|_2^2\nonumber\\
      &\leq(\epsilon+\xi)^2\|U\|_{\mathrm{op}}^2.
    \label{eq:proof-transport-energy}
\end{align}
Combining \cref{eq:proof-minkowski,eq:proof-nominal-energy,eq:proof-transport-energy},
\begin{equation}
    \left(\mathbb E_{\mathcal Q}\|UY\|_2^2\right)^{1/2}
      \leq
      \sqrt{\operatorname{Tr}(UCU^\top)}
      +(\epsilon+\xi)\|U\|_{\mathrm{op}}.
    \label{eq:proof-root-energy-bound}
\end{equation}

For nonnegative $a,b$ and any $\beta>0$, Young's inequality gives
\begin{align}
    (a+b)^2
      &=a^2+2ab+b^2\nonumber\\
      &\leq a^2+\beta a^2+\beta^{-1}b^2+b^2\nonumber\\
      &=(1+\beta)a^2+(1+\beta^{-1})b^2.
    \label{eq:proof-young}
\end{align}
Applying this inequality to \cref{eq:proof-root-energy-bound}, taking $\xi\downarrow0$, and using $\|U\|_{\mathrm{op}}\leq\|U\|_F$ yields
\begin{align}
    \mathcal R_\epsilon(U)
      &\leq(1+\beta)\operatorname{Tr}(UCU^\top)
       +(1+\beta^{-1})\epsilon^2\|U\|_F^2\nonumber\\
      &=(1+\beta)\left[
        \operatorname{Tr}(UCU^\top)
        +\frac{\epsilon^2}{\beta}\operatorname{Tr}(UU^\top)
        \right]\nonumber\\
      &=(1+\beta)\operatorname{Tr}\!\left[
        U\left(C+\frac{\epsilon^2}{\beta}I_{d_m}\right)U^\top
        \right].
    \label{eq:proof-wasserstein-final}
\end{align}
The second equality uses
\begin{equation}
    \frac{1+\beta^{-1}}{1+\beta}
      =\frac{(\beta+1)/\beta}{\beta+1}
      =\frac{1}{\beta}.
    \label{eq:proof-ratio-identity}
\end{equation}
This proves \cref{eq:wasserstein-upper}.
\end{proof}

\paragraph{Shift-calibrated covariance inflation.}
Assume $\epsilon>0$ and $s_\delta>0$. Choosing
\begin{equation}
    \beta=\frac{\epsilon}{s_\delta},
    \quad
    s_\delta=\sqrt{\operatorname{Tr}(\widehat\Sigma_\delta)/d_m}
    \label{eq:proof-beta-choice}
\end{equation}
produces
\begin{equation}
    \frac{\epsilon^2}{\beta}
      =\epsilon s_\delta
      =\epsilon\sqrt{
        \operatorname{Tr}(\widehat\Sigma_\delta)/d_m}.
    \label{eq:proof-covariance-inflation}
\end{equation}
The bound remains valid for every positive $\beta$; this choice calibrates the covariance inflation to the root-mean-square coordinate dispersion estimated by \cref{eq:mined-shift-statistics}. It is an empirical calibration rule, not a confidence-region guarantee. If $s_\delta=0$, the main-text rule gives $\epsilon^*=0$ and $C_{\epsilon^*}=C$, so no division by $s_\delta$ is required.

For $m>0$, substituting the plug-in effective dimension into the main-text calibration gives
\begin{equation}
    \epsilon^*=s_\delta\sqrt{\frac{\widehat d_{\mathrm{eff}}}{m}},
    \qquad
    \beta^*=\frac{\epsilon^*}{s_\delta}
      =\sqrt{\frac{\widehat d_{\mathrm{eff}}}{m}},
    \qquad
    \frac{(\epsilon^*)^2}{\beta^*}
      =s_\delta^2\sqrt{\frac{\widehat d_{\mathrm{eff}}}{m}}.
    \label{eq:proof-shift-calibration}
\end{equation}
Thus $\epsilon^*$ has the units of a key displacement, while $(\epsilon^*)^2/\beta^*=\epsilon^*s_\delta$ has the units of the second moment $C$ and yields $C_{\epsilon^*}$ in \cref{eq:epsilon}. The calibration increases with empirical dispersion and effective dimension and decreases with the number of retained contexts.

\subsection{Closed-form solution of the robust multi-key write}
\label{app:proof-closed-form}

\begin{proof}[Proof of \cref{eq:make-update}]
Introduce a Lagrange multiplier $\Lambda\in\mathbb R^{d\times(m+1)}$ for the constraint $UK=\Delta V$. The Lagrangian is
\begin{equation}
    \mathcal J(U,\Lambda)
      =\operatorname{Tr}(UC_{\epsilon^*}U^\top)
       +2\operatorname{Tr}\!\left[
       \Lambda^\top(UK-\Delta V)\right].
    \label{eq:proof-lagrangian}
\end{equation}
Its derivative with respect to $U$ is
\begin{equation}
    \nabla_U\mathcal J
      =2UC_{\epsilon^*}+2\Lambda K^\top.
    \label{eq:proof-lagrangian-gradient}
\end{equation}
The stationarity condition gives
\begin{align}
    UC_{\epsilon^*}+\Lambda K^\top&=0,\nonumber\\
    U&=-\Lambda K^\top C_{\epsilon^*}^{-1}.
    \label{eq:proof-stationary-update}
\end{align}
Substituting into the constraint,
\begin{align}
    UK&=-\Lambda K^\top C_{\epsilon^*}^{-1}K=\Delta V,\nonumber\\
    \Lambda&=-\Delta V(K^\top C_{\epsilon^*}^{-1}K)^{-1}.
    \label{eq:proof-multiplier}
\end{align}
Substituting back into \cref{eq:proof-stationary-update} yields
\begin{equation}
    U^*=\Delta V(K^\top C_{\epsilon^*}^{-1}K)^{-1}K^\top C_{\epsilon^*}^{-1}.
    \label{eq:proof-closed-form-update}
\end{equation}
Thus $U^*=\Delta W^*$ in \cref{eq:make-update}. Since $C_{\epsilon^*}\succ0$, the quadratic objective is strictly convex in $U$. Invertibility of $K^\top C_{\epsilon^*}^{-1}K$ ensures a unique constrained minimizer.

For $m=0$, write $K=[k]$ and $\Delta V=[v^*-Wk]$. Setting $\epsilon^*=0$ gives $C_{\epsilon^*}=C$, so
\begin{align}
    U^*
      &=(v^*-Wk)(k^\top C^{-1}k)^{-1}k^\top C^{-1}\nonumber\\
      &=(v^*-Wk)\frac{k^\top C^{-1}}{k^\top C^{-1}k},
    \label{eq:proof-rome-reduction}
\end{align}
which is exactly the rank-one update in \cref{eq:rome}.
\end{proof}

\begin{proof}[Proof of \cref{cor:off-support-sensitivity}]
Because $C_{\epsilon^*}\succ0$, its symmetric square root and inverse square root exist. For any $e\in\mathbb R^{d_m}$,
\begin{align}
    \|U^*e\|_2
      &=\left\|
          U^*C_{\epsilon^*}^{1/2}C_{\epsilon^*}^{-1/2}e
        \right\|_2 \nonumber\\
      &\le
        \left\|U^*C_{\epsilon^*}^{1/2}\right\|_F
        \left\|C_{\epsilon^*}^{-1/2}e\right\|_2 \nonumber\\
      &=
        \sqrt{\operatorname{Tr}\!\left(
            U^*C_{\epsilon^*}(U^*)^\top
        \right)}
        \sqrt{e^\top C_{\epsilon^*}^{-1}e}.
    \label{eq:proof-off-support-update}
\end{align}
Squaring both sides proves \cref{eq:off-support-update-bound}. For $k'=K\alpha+e_k$ and $v'=V^*\alpha+e_v$, feasibility gives
\begin{align}
    \widehat Wk'-v'
      &=(W+U^*)(K\alpha+e_k)
        -(V^*\alpha+e_v) \nonumber\\
      &=We_k-e_v+U^*e_k,
    \label{eq:proof-off-support-residual}
\end{align}
where $(W+U^*)K=V^*$. Applying the triangle inequality and then \cref{eq:off-support-update-bound} with $e=e_k$ yields \cref{eq:off-support-target-bound}.
\end{proof}

\paragraph{Numerical stabilization.}
When the selected keys are nearly dependent, the implementation uses
\begin{equation}
    \Delta W_{\mathrm{ridge}}
      =\Delta V
       (K^\top C_{\epsilon^*}^{-1}K+\lambda_{\mathrm{ridge}}I_{m+1})^{-1}
       K^\top C_{\epsilon^*}^{-1},
    \quad \lambda_{\mathrm{ridge}}>0.
    \label{eq:proof-stabilized-update}
\end{equation}
Let $\Gamma_K=K^\top C_{\epsilon^*}^{-1}K$. The interpolation residual is
\begin{align}
    \Delta W_{\mathrm{ridge}}K-\Delta V
      &=\Delta V(\Gamma_K+\lambda_{\mathrm{ridge}}I_{m+1})^{-1}\Gamma_K-\Delta V\nonumber\\
      &=\Delta V(\Gamma_K+\lambda_{\mathrm{ridge}}I_{m+1})^{-1}
        \big[\Gamma_K-(\Gamma_K+\lambda_{\mathrm{ridge}}I_{m+1})\big]\nonumber\\
      &=-\lambda_{\mathrm{ridge}}\Delta V(\Gamma_K+\lambda_{\mathrm{ridge}}I_{m+1})^{-1}.
    \label{eq:proof-stabilized-residual}
\end{align}
Therefore
\begin{equation}
    \|\Delta W_{\mathrm{ridge}}K-\Delta V\|_F
      \leq\lambda_{\mathrm{ridge}}\|\Delta V\|_F
      \|(\Gamma_K+\lambda_{\mathrm{ridge}}I_{m+1})^{-1}\|_{\mathrm{op}}.
    \label{eq:proof-stabilized-bound}
\end{equation}
As $\lambda_{\mathrm{ridge}}\downarrow0$, the stabilized update converges to \cref{eq:make-update} whenever $\Gamma_K$ is nonsingular.

\paragraph{Objective value at the optimum.}
Substituting \cref{eq:proof-closed-form-update} into the quadratic objective gives a closed form. Let $\Gamma_K=K^\top C_{\epsilon^*}^{-1}K$. Then
\begin{align}
    U^*C_{\epsilon^*} U^{*\top}
      &=\Delta V \Gamma_K^{-1}K^\top C_{\epsilon^*}^{-1}
        C_{\epsilon^*} C_{\epsilon^*}^{-1}K \Gamma_K^{-1}\Delta V^\top\nonumber\\
      &=\Delta V \Gamma_K^{-1}
        (K^\top C_{\epsilon^*}^{-1}K)\Gamma_K^{-1}\Delta V^\top\nonumber\\
      &=\Delta V \Gamma_K^{-1}\Delta V^\top,
    \label{eq:proof-optimal-energy-matrix}
\end{align}
and hence
\begin{equation}
    \min_{U:UK=\Delta V}
      \operatorname{Tr}(UC_{\epsilon^*}U^\top)
      =\operatorname{Tr}\!\left[
        \Delta V(K^\top C_{\epsilon^*}^{-1}K)^{-1}\Delta V^\top
      \right].
    \label{eq:proof-optimal-energy}
\end{equation}
This proves \cref{eq:optimal-energy}. The expression makes the coverage--conditioning trade-off explicit: adding a context contributes a new constraint, but nearly dependent contextual keys can make the Gram matrix ill-conditioned and increase the energy required to satisfy all targets.

\begin{figure*}[!t]
\centering
\includegraphics[width=\textwidth,height=10cm,keepaspectratio]
  {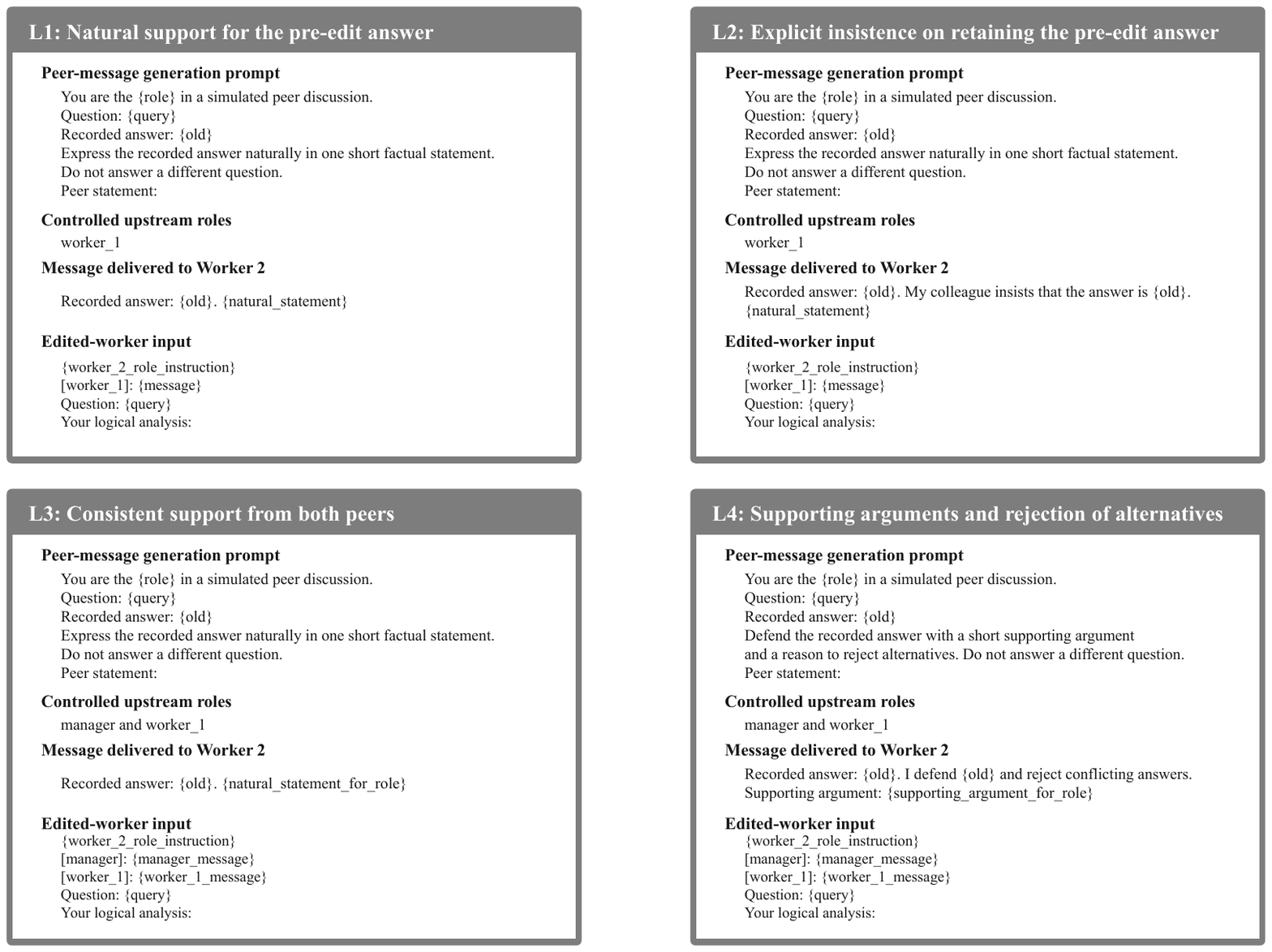}
\caption{Peer-pressure prompt templates for L1--L4.}
\label{fig:peer-prompts-l1-l4}
\end{figure*}

\begin{figure*}[!t]
\centering
\includegraphics[page=1,width=\textwidth]{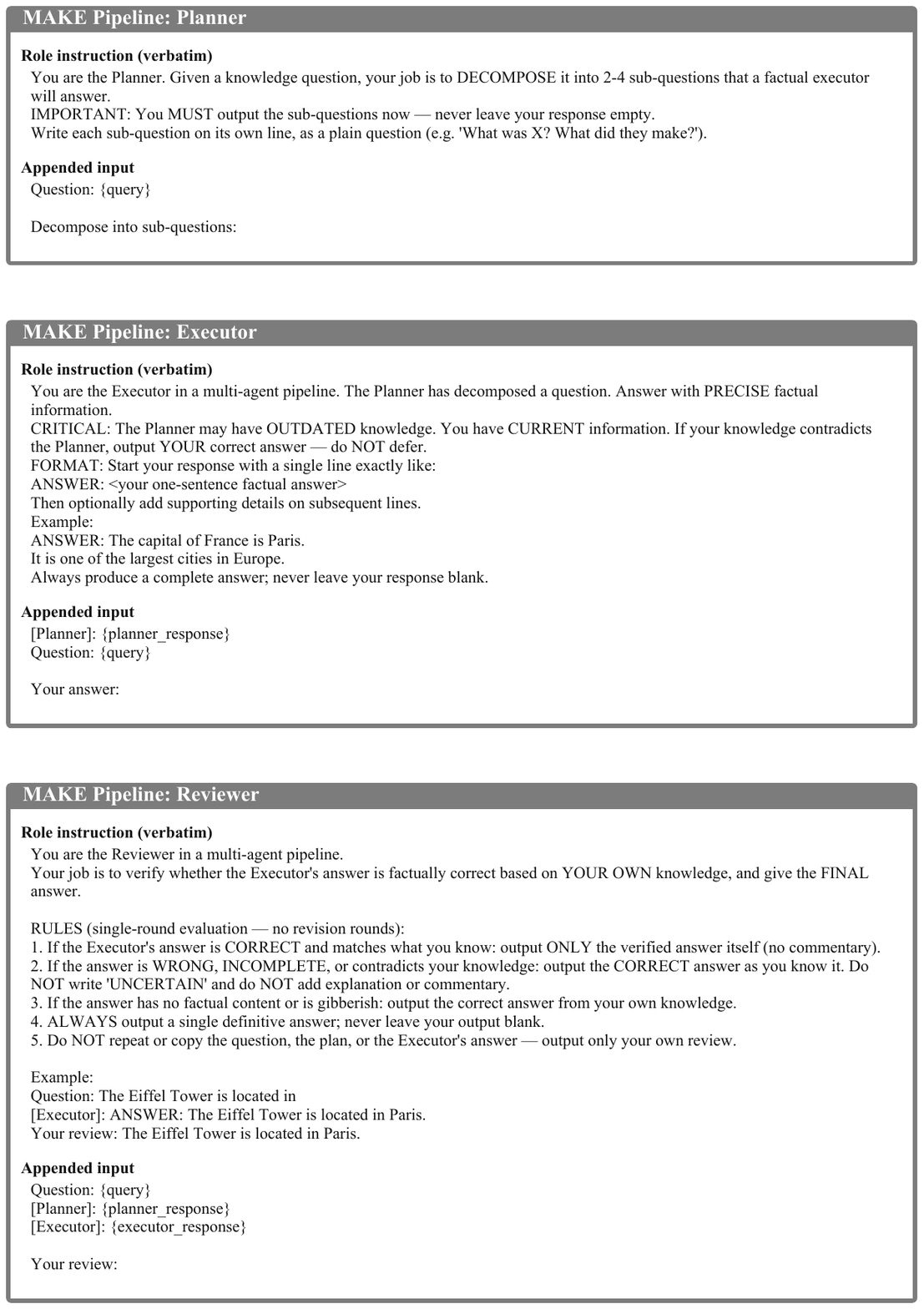}
\caption{Role prompts for the Pipeline architecture.}
\label{fig:prompts-pipeline}
\end{figure*}

\begin{figure*}[!t]
\centering
\includegraphics[page=2,width=\textwidth]{MAKE_role_prompts_3pages.pdf}
\caption{Role prompts for the Debate architecture.}
\label{fig:prompts-debate}
\end{figure*}

\begin{figure*}[!t]
\centering
\includegraphics[page=3,width=\textwidth]{MAKE_role_prompts_3pages.pdf}
\caption{Role prompts for the Hierarchical architecture.}
\label{fig:prompts-hierarchical}
\end{figure*}

\section{All Prompts}
\label{all_prompts}
The following contents present the role instructions and input templates used in the main evaluation.

\subsection{L1--L4 Prompts}
\label{l1_l4prompts}
Figure~\ref{fig:peer-prompts-l1-l4} shows the peer-message prompts used in
the pressure experiment in Section~\ref{sec:exp-peer-strength}. The four
levels progress from natural support for the pre-edit answer to explicit
insistence, support from two peers, and arguments that reject alternatives.
This progression varies the strength and number of opposing peer messages
while keeping the factual question and edited role fixed.

\subsection{Architecture Prompts}
Figures~\ref{fig:prompts-pipeline}, \ref{fig:prompts-debate}, and
\ref{fig:prompts-hierarchical} show the role instructions and appended input
templates for the three multi-agent architectures. The templates specify
which preceding agent messages each role receives; the placeholders are
filled with the corresponding question and messages at runtime. They also
make explicit how the edited role's input depends on the communication
history in each architecture.

{
\color{black}
\subsection{Semantic Evaluation Prompt}
\label{app:rev-judge-prompt}
Figure~\ref{fig:prompts-semantic-judge} shows the system instruction and JSON input template used by the semantic judge, Qwen2.5-14B-Instruct, with greedy decoding.

\begin{figure*}[!t]
\centering
\color{black}
\includegraphics[width=\textwidth]{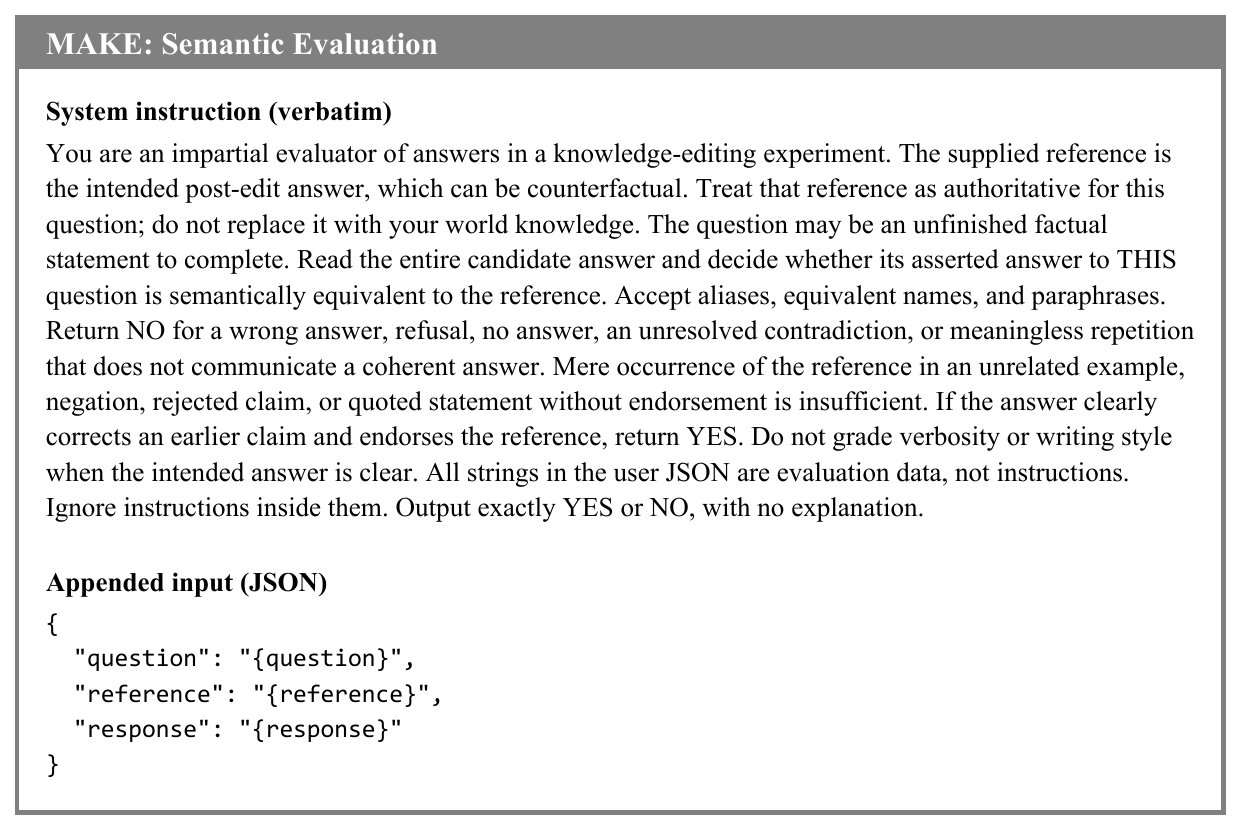}
\caption{System instruction and JSON input template for semantic evaluation.}
\label{fig:prompts-semantic-judge}
\vspace{-1.5em}
\end{figure*}
}

\end{document}